\documentclass{article}
\usepackage{microtype,graphicx,booktabs}
\usepackage{amsmath,amssymb,amsthm}
\usepackage[hyperfootnotes=false]{hyperref}

\usepackage[preprint]{icml2027}
\newif\ifLivePlots
\LivePlotsfalse
\ifLivePlots
  \usepackage{tikz}
  \usetikzlibrary{arrows.meta,calc,plotmarks}
\fi
\newsavebox{\panelbox}
\newcommand{\panelroi}[7]{%
  \sbox{\panelbox}{#1}%
  \begingroup
  \setlength{\unitlength}{\wd\panelbox}%
  \usebox{\panelbox}\llap{\begin{picture}(1,0)%
    \linethickness{#6pt}\color{black!85}\put(#2,#3){\framebox(#4,#5){}}%
    \linethickness{#7pt}\color{yellow!70!white}\put(#2,#3){\framebox(#4,#5){}}%
  \end{picture}}%
  \endgroup}
\definecolor{sea}{HTML}{006C70}
\definecolor{rust}{HTML}{B34B22}
\definecolor{ink}{HTML}{20374D}
\definecolor{mist}{HTML}{CFD8DC}
\newtheorem{theorem}{Theorem}
\newtheorem{proposition}[theorem]{Proposition}

\newcommand{\norm}[1]{\lVert #1\rVert}
\newcommand{\one}{\mathbf{1}}
\newcommand{\Q}{\mathcal Q}
\newcommand{\obs}{\mathcal O}
\newcommand{\f}{\mathsf F}
\newcommand{\cc}{\mathsf C}
\newcommand{\e}{\mathsf E}

\newcommand{\best}[1]{\textbf{#1}}
\icmltitlerunning{JOEP: Joint Observation--Extrapolation Planning for Diffusion Caching}
\makeatletter\let\readrows\@@input\makeatother
\begin{document}\hypersetup{pdfsubject={Preprint}}
\twocolumn[
\icmltitle{JOEP: Joint Observation--Extrapolation Planning\\
for Diffusion Caching}
\icmlsetsymbol{equal}{*}
\begin{icmlauthorlist}
\icmlauthor{Yixin Wang}{equal,math,center}
\icmlauthor{Wenjie Chen}{equal,sysu,science}
\icmlauthor{Dewei Zuo}{equal,nus}
\icmlauthor{Evgeny Burnaev}{skoltech}
\icmlauthor{Jie Sun}{huawei}
\icmlauthor{Jinqiao Duan}{gbu,lab}
\icmlauthor{Ting Gao}{math,center,steklov}
\end{icmlauthorlist}
\gdef\hustplace{Huazhong University of Science and Technology, Wuhan, China}
\icmlaffiliation{math}{School of Mathematics and Statistics, \hustplace}
\icmlaffiliation{center}{Center for Mathematical Sciences, \hustplace}
\icmlaffiliation{sysu}{School of Mathematics, Sun Yat-sen University, Guangzhou, China}
\icmlaffiliation{science}{School of Sciences, Great Bay University, Dongguan, China}
\icmlaffiliation{nus}{National University of Singapore, Singapore}
\icmlaffiliation{huawei}{Huawei Technologies Ltd.}
\icmlaffiliation{gbu}{Department of Mathematics and Department of Physics, Great Bay University, Dongguan, China}
\icmlaffiliation{lab}{Guangdong Provincial Key Laboratory of Mathematical and Neural Dynamical Systems, Dongguan, China}
\icmlaffiliation{skoltech}{Skolkovo Institute of Science and Technology, Moscow, Russia}
\icmlaffiliation{steklov}{Steklov-Wuhan Institute for Mathematical Exploration, \hustplace}
\makeatletter
\gdef\icmlcorrespondingauthor@text{Ting Gao, tgao0716@hust.edu.cn}
\makeatother

\icmlkeywords{diffusion sampling, classifier-free guidance, extrapolation, caching}
\vskip .07in\begin{minipage}{\textwidth}
\centering\footnotesize\sffamily\captionsetup{hypcap=false}
\newcommand{\batpic}[1]{\includegraphics[trim=85bp 106bp 102bp 10bp,clip,width=.195\linewidth]{panels/bat-#1.jpg}}
\newcommand{\scoreOurs}{.0557 $\cdot$ 1.96$\times$}
\newcommand{\scoreMag}{.0966 $\cdot$ 1.96$\times$}
\newcommand{\scoreDP}{.1667 $\cdot$ 1.96$\times$}
\newcommand{\scoreTea}{.2278 $\cdot$ 2.22$\times$}

\newcommand{\waitpic}[1]{\rule{.195\linewidth}{#1\linewidth}}
% All coordinates are fixed in original 832-by-480 pixels, from the upper left.
\newcommand{\wanframe}[1]{%
\panelroi{\includegraphics[width=.195\linewidth]{panels/ornament-#1.jpg}}{0.4278846}{0.1646635}{0.2932692}{0.1754808}{1}{0.55}}
\newcommand{\ornament}[1]{\includegraphics[trim=356bp 137bp 232bp 197bp,clip,width=.195\linewidth]{panels/ornament-#1.jpg}}
\makebox[\linewidth][c]{\begin{minipage}{.81\linewidth}\centering
\begin{tabular}{@{}c@{\hspace{.005\linewidth}}c@{\hspace{.005\linewidth}}c@{\hspace{.005\linewidth}}c@{\hspace{.005\linewidth}}c@{}}
Full50 reference & \textcolor{sea}{\bfseries JOEP (Ours)} & MagCache & DPCache & TeaCache\\[2pt]
\batpic{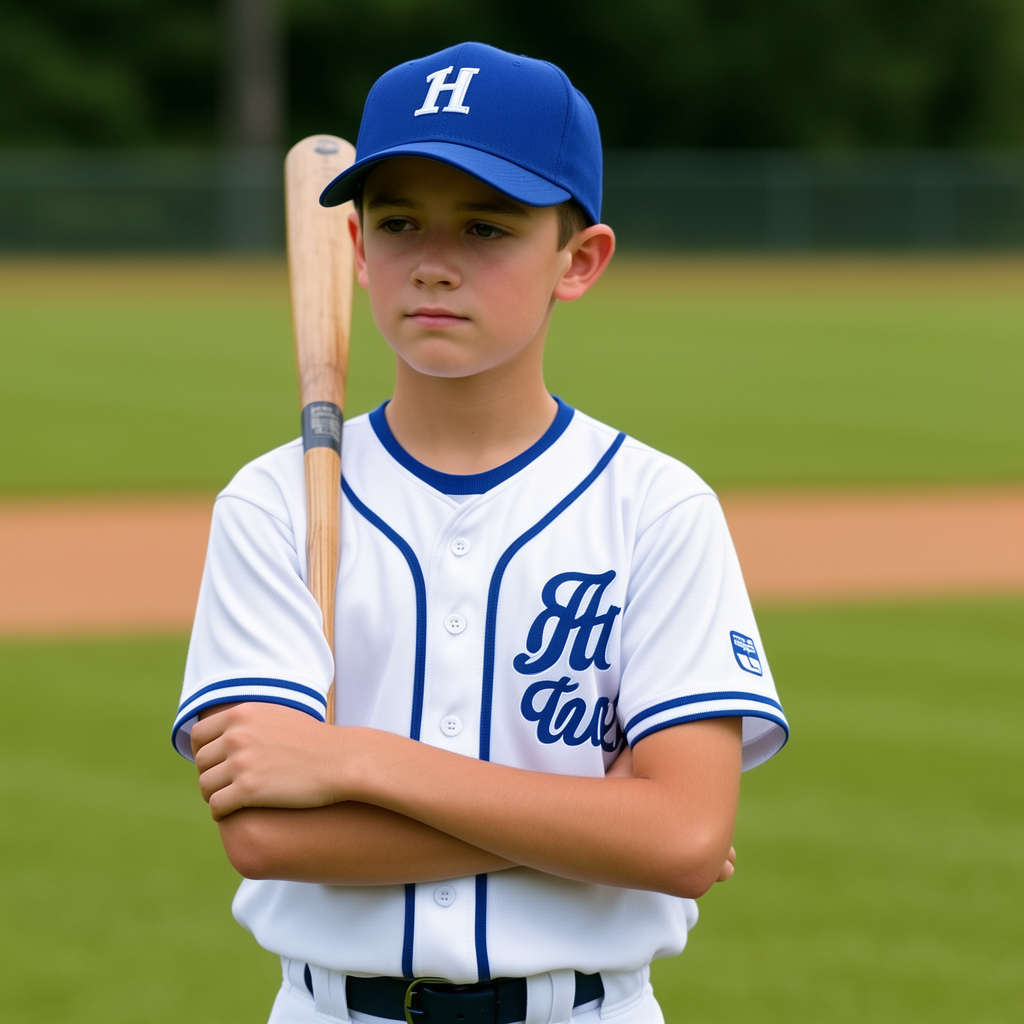}&\batpic{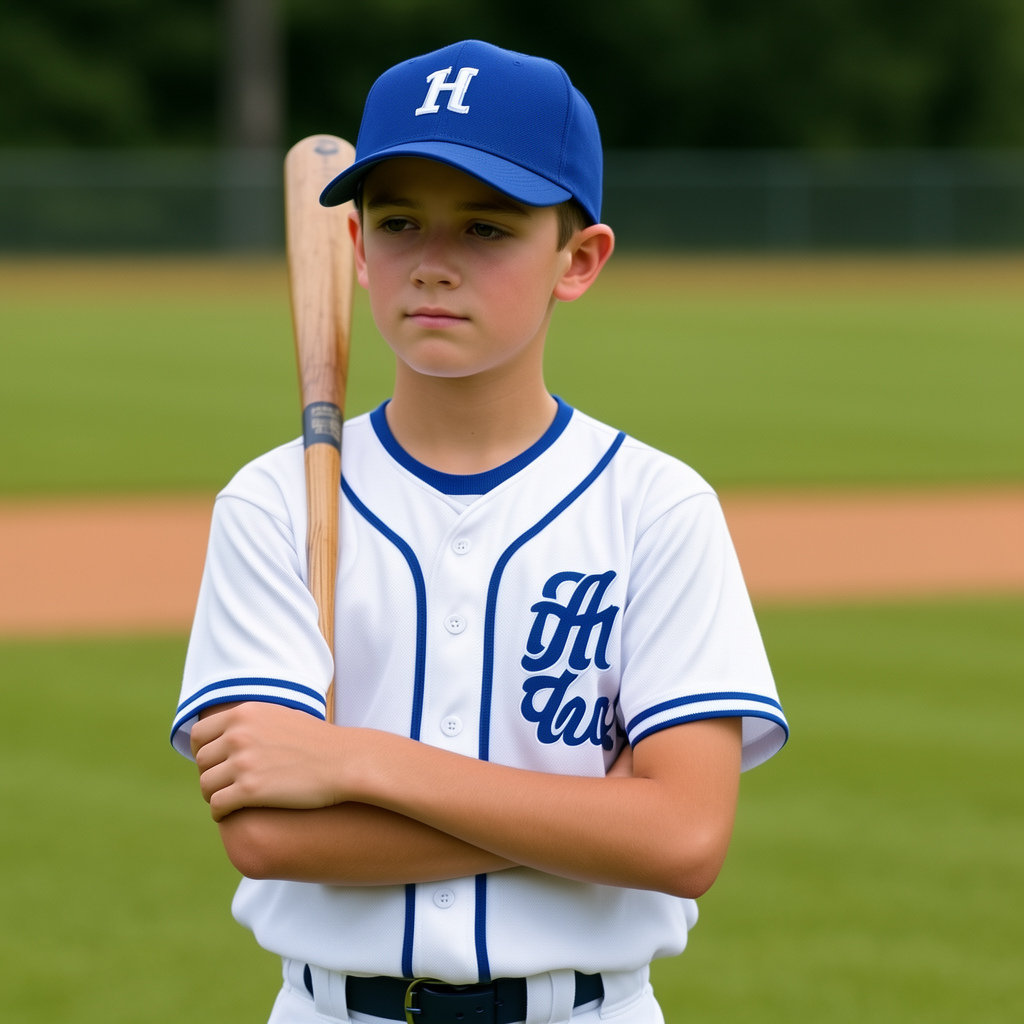}&\batpic{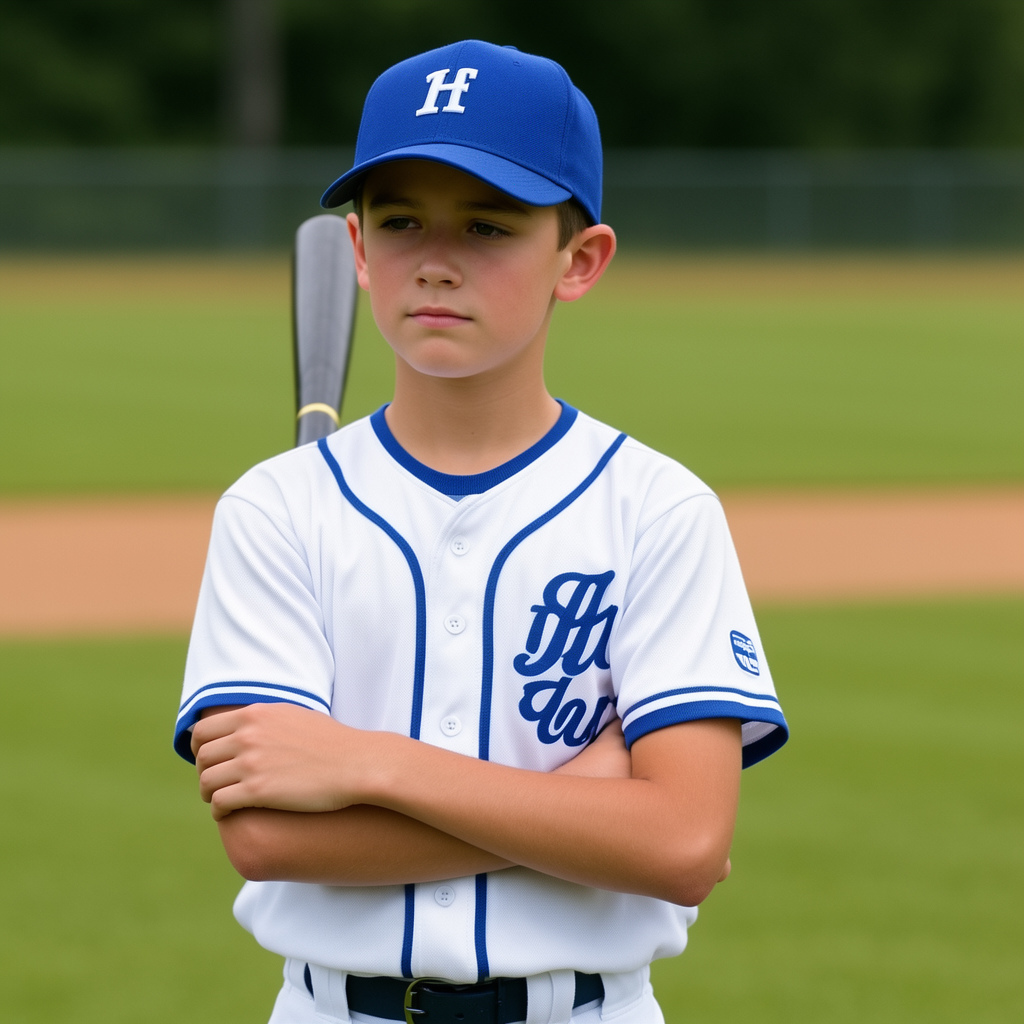}&\batpic{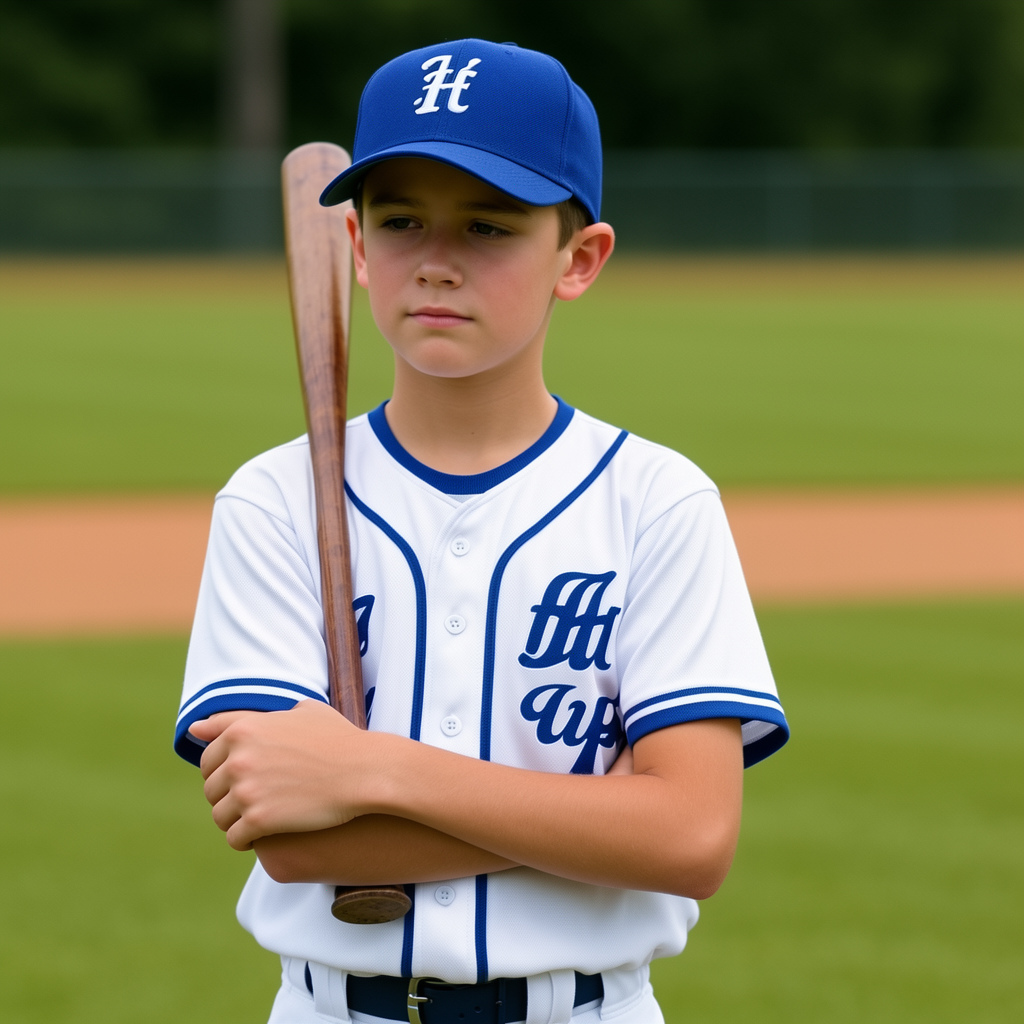}&\batpic{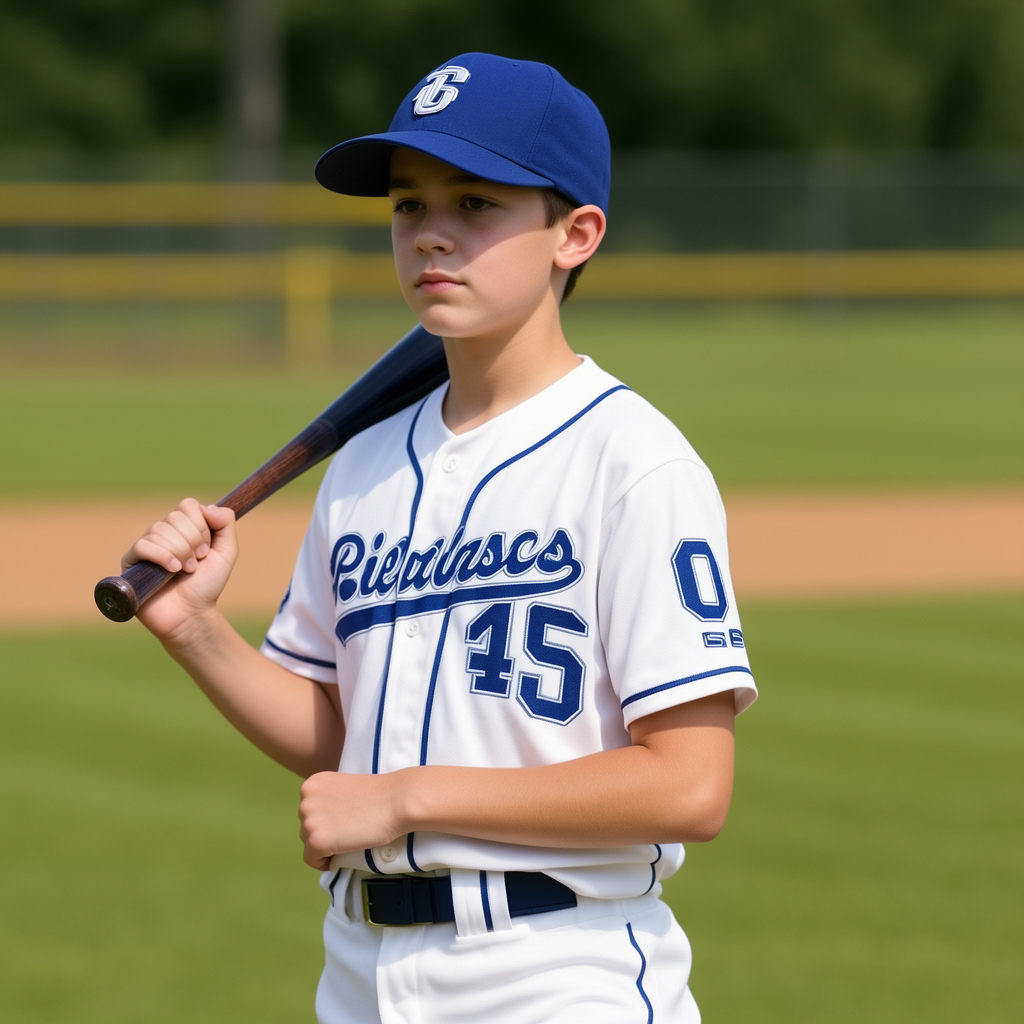}\\
Klein $\cdot$ image & \textcolor{sea}{\bfseries .0320} $\cdot$ 1.99$\times$ & .0759 $\cdot$ 1.97$\times$ & .0778 $\cdot$ 1.98$\times$ & .3718 $\cdot$ 1.96$\times$\\[2pt]
\wanframe{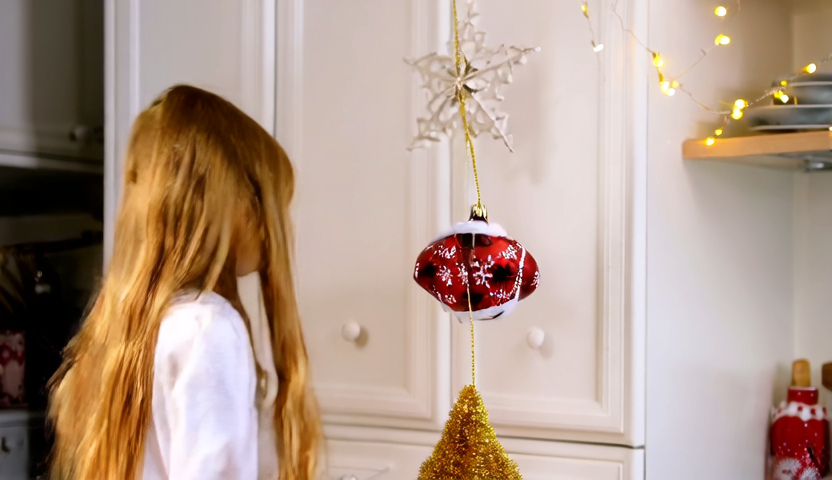}&\IfFileExists{panels/ornament-ours.jpg}{\wanframe{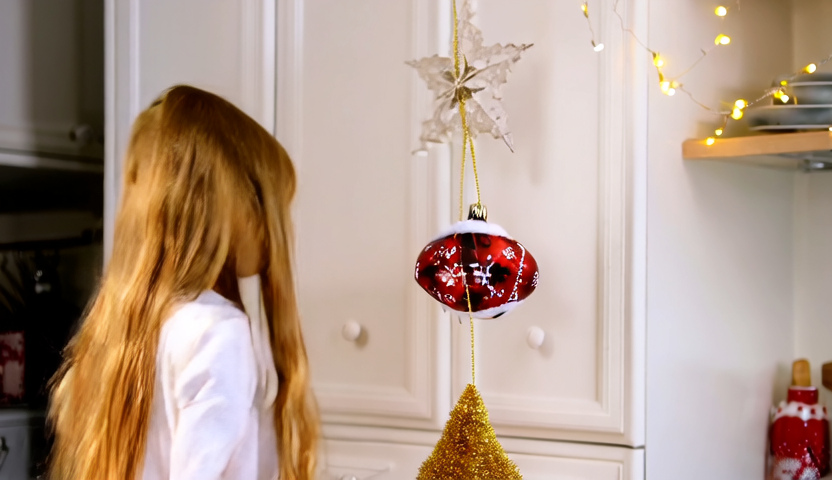}}{\waitpic{.1125}}&\wanframe{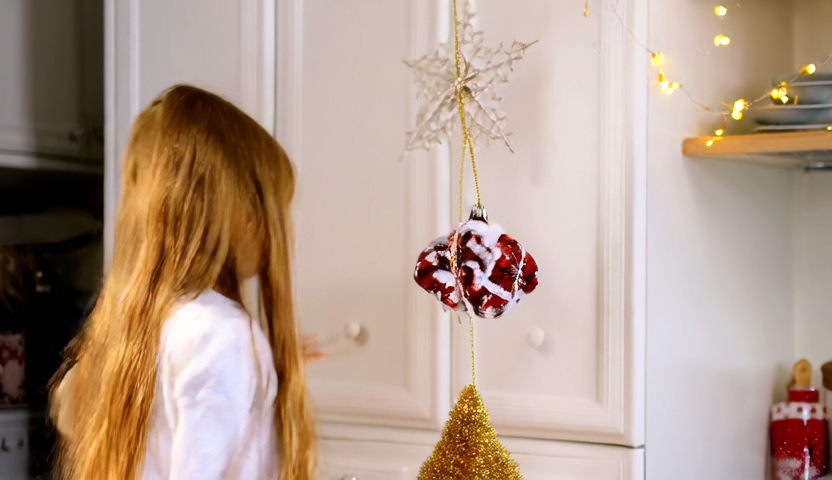}&\wanframe{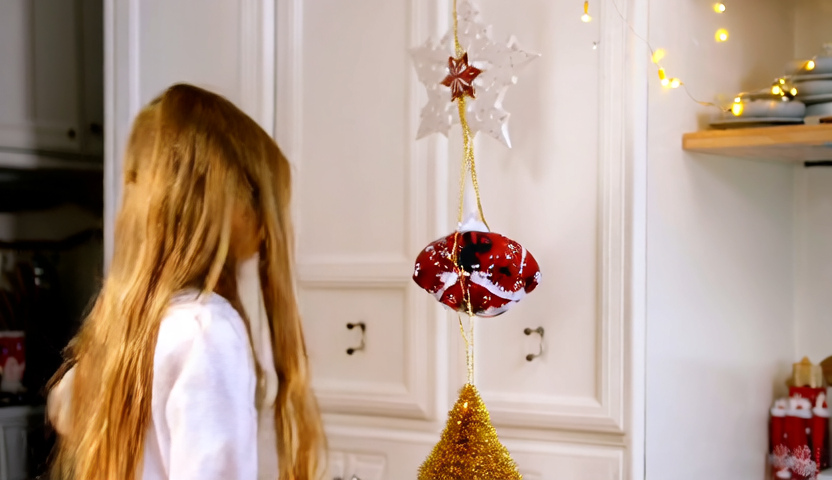}&\wanframe{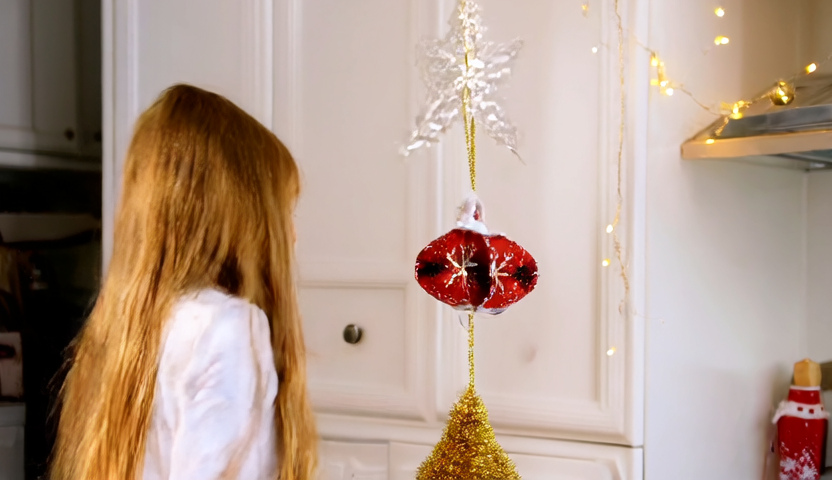}\\[1pt]
\ornament{full}&\IfFileExists{panels/ornament-ours.jpg}{\ornament{ours}}{\waitpic{.11668}}&\ornament{mag}&\ornament{dp}&\ornament{tea}\\
Wan $\cdot$ frame 75 & \textcolor{sea}{\scoreOurs} & \scoreMag & \scoreDP & \scoreTea
\end{tabular}\end{minipage}}\par
\captionof{figure}{\textbf{Fidelity near $2\times$ speedup.} Compare the bat and ornament at matched prompt and noise. Labels give perceptual distance (LPIPS, $\downarrow$) to 50 full steps (Full50) and speedup. Video scores average 81 frames.}\label{fig:teaser}
\end{minipage}
\vskip .10in
]
\printAffiliationsAndNotice{\textsuperscript{*}Joint first authors.\space}
\begin{abstract}
Diffusion caching lets one denoiser evaluation guide several later steps. Forecasts can carry an outdated guidance correction beyond the next refresh. We introduce \emph{Joint Observation--Extrapolation Planning} (JOEP) to allocate a call budget between observations and guidance refreshes. Over a reuse interval, the difference between two endpoint responses captures the cumulative effect of a shared guidance error. JOEP uses this identity to minimize a propagation bound by exact dynamic programming across error scales. We compare candidates on shared inputs and deploy one fixed schedule. JOEP achieves the lowest mean LPIPS to full sampling in nine matched-latency comparisons across Wan, Klein and SANA. Near $2\times$ speedup, it reduces mean LPIPS by 50.3\% on Wan and 52.9\% on Klein relative to DPCache adaptations.

\end{abstract}
\begin{figure*}[t]
\centering
\includegraphics[width=.94\linewidth]{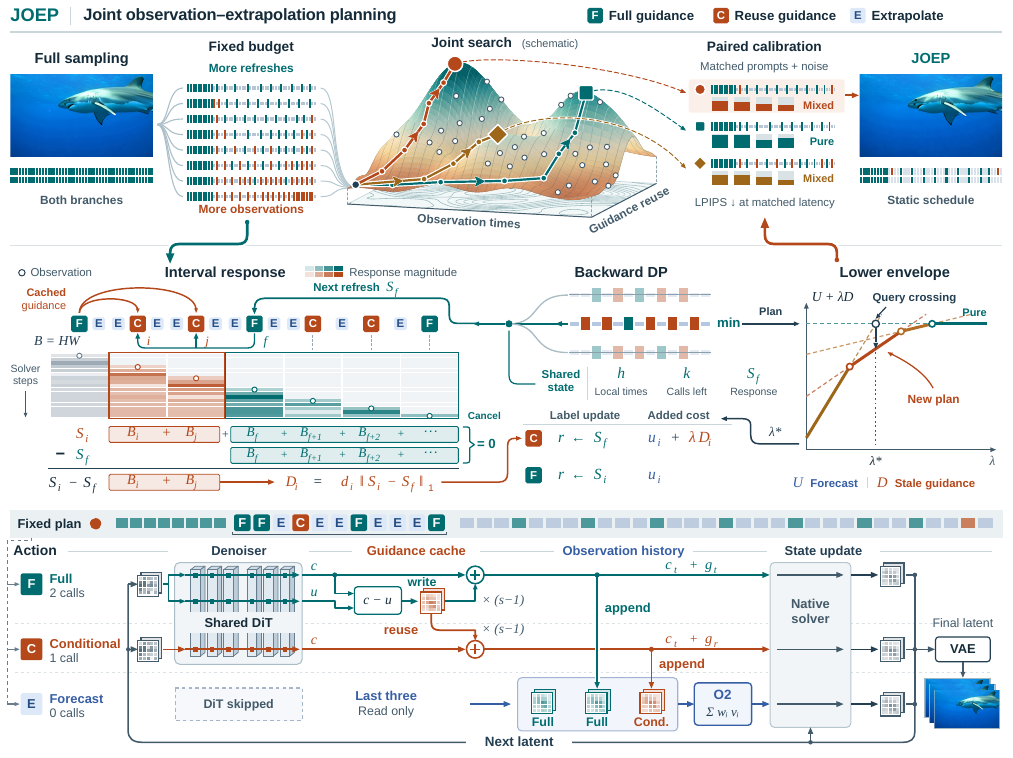}
\caption{\textbf{Joint observation and extrapolation planning.} Reusing guidance frees calls for more observations. The planner traces each shared error through the observations that inherit it and the forecasts they support. Calibration on the same prompts and noise selects one plan. Below, full observations update both caches, conditional observations update only the history, and forecasts read it.}
\label{fig:method}
\end{figure*}

\section{Introduction}
Diffusion models generate images and videos by gradually refining a noisy sample \citep{ddpm,dit,wan}. At each step, a denoiser predicts how the sample should change. A numerical solver then updates the sample, producing the input to the next denoiser call. This sequential dependence makes inference expensive. In video generation, each pass through a diffusion transformer processes tokens spanning many frames, and sampling repeats that work at every noise level.

Fast solvers visit fewer noise levels. They exploit the structure of the probability flow ODE \citep{sde} to take larger steps \citep{ddim,dpms}. Choosing those levels carefully improves accuracy \citep{ays}. \emph{Diffusion caching} can reduce the work per step while retaining the original sampling grid.

Caching works because neighboring steps often produce similar features. Storing those features lets a later pass skip the layers that produced them. DeepCache reuses high-level features while updating shallower layers \citep{deepcache}. In a diffusion transformer, reuse can span entire blocks \citep{learncache} or individual tokens \citep{token}. The solver still advances at every step.

A cache entry becomes less reliable as the current features drift away from it. TeaCache and MagCache use inexpensive estimates of this drift to decide when to recompute \citep{tea,mag}. Even when features change substantially, their evolution can be predictable. TaylorSeer estimates derivatives from recent evaluations to forecast future features \citep{taylor}. Forecasting the final block output can bypass most of the denoiser \citep{guan}.

\textbf{Extrapolation changes the value of a call.} A fresh prediction, or \emph{observation}, advances the sample and anchors future forecasts. Moving a later observation changes the spacing between anchors and hence the weights assigned to earlier ones. On Wan, two schedules make the same calls in the same order. Advancing five observations by one step lowers LPIPS to full sampling on all 40 held-out videos (Section~\ref{sec:contrast}).

Classifier-free guidance (CFG) \citep{ho} offers another choice. A second, unconditional call lets us correct the conditional prediction. Reusing the last correction saves a call for an extra observation.

\textbf{Which observations should share a correction?} On the SANA image model, we keep all eleven observation times fixed and reuse guidance twice. Moving a single refresh between the two reuses lets the second observation draw on a newer correction. This lowers LPIPS to full sampling on 198 of 200 images (Table~\ref{tab:decisions}).

\textbf{A guidance correction can outlive its place in the cache.} Earlier observations carry the old correction into later forecasts. The next observation changes the weights in those forecasts and hence the value of an earlier refresh.

\textbf{Contributions.} We introduce \textbf{Joint Observation--Extrapolation Planning (JOEP)} to allocate a fixed call budget between observations and guidance refreshes.
\begin{itemize}
\setlength{\itemsep}{3pt}\setlength{\parskip}{0pt}
\item \textbf{A theory of cache error propagation.} We show how extrapolation and solver updates jointly amplify or cancel a shared guidance error. We recover its direct influence over a reuse interval from the solver response at each endpoint.
\item \textbf{Exact joint planning at scale.} We turn this identity into a compact state for backward dynamic programming. We minimize the bound across all relative scales of forecast and guidance error. At 40 calls on Wan, 13 candidates suffice to attain this minimum over 32.1 billion schedules. We select one on matched prompts and noise.
\item \textbf{Fidelity at matched latency.} JOEP achieves the lowest mean LPIPS to full sampling at all nine operating points across Wan, Klein and SANA. Near $2\times$ speedup, it reduces LPIPS by 50.3\% on Wan and 52.9\% on Klein relative to DPCache adaptations.
\end{itemize}

\section{Related Work}
\textbf{Scheduling computation.}
Caches track velocity \citep{duo} or model feature dynamics \citep{foca}. Plans can transfer across prompts \citep{golden}, enforce budgets \citep{budget} or decouple evaluation and reuse times \citep{dualtime}. DPCache conditions skip costs on the preceding key step \citep{dp}. JOEP also accounts for the next observation. Its timing changes the spacing of the anchors used for extrapolation, which in turn changes the weight of an earlier observation in later forecasts.

\textbf{Guidance and propagation.}
Guidance can be restricted to selected steps \citep{adaptivecfg,intervalcfg}, cached \citep{fastercache} or allocated by time block \citep{batmos}. Prior work studies solver-aware cache targets \citep{target}, step amplification \citep{erta} and downstream risk \citep{price}. RA-CFGCache combines branch errors \citep{ra}. JOEP tracks how the effects of a shared guidance error reinforce or cancel across observations.

\section{Observation--Extrapolation Coupling}\label{sec:mechanism}
At each observation, we can reuse the cached guidance correction or spend an extra call to update it. If we can refresh at step 19 or 49, where is that call worth more?

\begin{table}[t]
\centering\footnotesize
\caption{\textbf{The value of an early refresh on Wan.} Influence is the endpoint in Figure~\ref{fig:future}. Gain is the reduction in video LPIPS from refreshing early (19) instead of late (49).}\label{tab:exchange}
\setlength{\tabcolsep}{1.2pt}
\begin{tabular*}{\linewidth}{@{\extracolsep{\fill}}crrrrr@{}}
\toprule
Observe & Forecasts & Influence & \multicolumn{2}{c}{Video LPIPS $\downarrow$} & Early\\
\cmidrule(lr){4-5}
at & using 19 & of 19 & Early & Late & gain $\uparrow$\\
\midrule
27 & 9 & 1.497 & \best{0.08526} & 0.10410 & 0.01884\\
28 & 9 & 0.525 & \best{0.08630} & 0.10346 & 0.01716\\
\bottomrule
\end{tabular*}
\end{table}

\begin{figure}[!t]
\centering
% Generated by coupling.py in the numerical supplement.
\begingroup\setlength{\unitlength}{1bp}\footnotesize
\begin{picture}(230,156)
\put(22.00,26.00){\makebox(0,0)[r]{\color{black}0}}
\put(0.00,0.00){\color{black!65}\pdfliteral{q 0.36 w 26 26 m 202.64 26 l S Q}}
\put(22.00,66.50){\makebox(0,0)[r]{\color{black}0.5}}
\put(0.00,0.00){\color{black!18}\pdfliteral{q 0.36 w 26 66.5 m 202.64 66.5 l S Q}}
\put(22.00,107.00){\makebox(0,0)[r]{\color{black}1}}
\put(0.00,0.00){\color{black!18}\pdfliteral{q 0.36 w 26 107 m 202.64 107 l S Q}}
\put(22.00,147.50){\makebox(0,0)[r]{\color{black}1.5}}
\put(0.00,0.00){\color{black!18}\pdfliteral{q 0.36 w 26 147.5 m 202.64 147.5 l S Q}}
\put(31.52,17.00){\makebox(0,0)[]{\color{black}19}}
\put(0.00,0.00){\color{black!65}\pdfliteral{q 0.36 w 31.52 26 m 31.52 23 l S Q}}
\put(64.64,17.00){\makebox(0,0)[]{\color{black}25}}
\put(0.00,0.00){\color{black!65}\pdfliteral{q 0.36 w 64.64 26 m 64.64 23 l S Q}}
\put(92.24,17.00){\makebox(0,0)[]{\color{black}30}}
\put(0.00,0.00){\color{black!65}\pdfliteral{q 0.36 w 92.24 26 m 92.24 23 l S Q}}
\put(119.84,17.00){\makebox(0,0)[]{\color{black}35}}
\put(0.00,0.00){\color{black!65}\pdfliteral{q 0.36 w 119.83999999999999 26 m 119.83999999999999 23 l S Q}}
\put(147.44,17.00){\makebox(0,0)[]{\color{black}40}}
\put(0.00,0.00){\color{black!65}\pdfliteral{q 0.36 w 147.44 26 m 147.44 23 l S Q}}
\put(175.04,17.00){\makebox(0,0)[]{\color{black}45}}
\put(0.00,0.00){\color{black!65}\pdfliteral{q 0.36 w 175.04 26 m 175.04 23 l S Q}}
\put(202.64,17.00){\makebox(0,0)[]{\color{black}50}}
\put(0.00,0.00){\color{black!65}\pdfliteral{q 0.36 w 202.64 26 m 202.64 23 l S Q}}
\put(115.00,5.00){\makebox(0,0)[]{\color{black}Solver step}}
\put(4.00,87.00){\makebox(0,0)[]{\color{black}\rotatebox{90}{Cumulative influence of step 19}}}
\put(0.00,0.00){\color{black}\pdfliteral{q 1.25 w 1 J 1 j 26.000 26.000 m 31.520 27.793 l 37.040 30.775 l 42.560 35.734 l 48.080 43.338 l 53.600 48.573 l 59.120 53.985 l 64.640 57.954 l 70.160 59.320 l S Q}}
\put(0.00,0.00){\color{sea}\pdfliteral{q 1.25 w 1 J 1 j 70.160 59.320 m 75.680 62.939 l 81.200 65.858 l 86.720 69.150 l 92.240 73.333 l 97.760 76.779 l 103.280 80.474 l 108.800 84.186 l 114.320 87.896 l 119.840 91.604 l 125.360 95.313 l 130.880 99.022 l 136.400 102.731 l 141.920 106.440 l 147.440 110.149 l 152.960 113.858 l 158.480 117.567 l 164.000 121.275 l 169.520 124.984 l 175.040 128.693 l 180.560 132.402 l 186.080 136.111 l 191.600 139.820 l 197.120 143.529 l 202.640 147.238 l S Q}}
\put(202.64,147.24){\color{sea}\circle*{3.4}}
\put(209.00,147.24){\makebox(0,0)[l]{\color{sea}1.497}}
\put(0.00,0.00){\color{black}\pdfliteral{q 1.25 w 1 J 1 j [3.4 2.6] 0 d 70.160 59.320 m 75.680 62.081 l 81.200 62.958 l 86.720 63.331 l 92.240 63.406 l 97.760 63.753 l 103.280 64.008 l 108.800 64.258 l 114.320 64.509 l 119.840 64.759 l 125.360 65.010 l 130.880 65.261 l 136.400 65.511 l 141.920 65.762 l 147.440 66.013 l 152.960 66.264 l 158.480 66.514 l 164.000 66.765 l 169.520 67.016 l 175.040 67.266 l 180.560 67.517 l 186.080 67.768 l 191.600 68.019 l 197.120 68.269 l 202.640 68.520 l S Q}}
\put(202.64,68.52){\color{black}\circle*{3.4}}
\put(209.00,68.52){\makebox(0,0)[l]{\color{black}0.525}}
\put(119.84,121.60){\makebox(0,0)[]{\color{sea}Observe at step 27}}
\put(141.92,55.76){\makebox(0,0)[]{\color{black}Observe at step 28}}
\end{picture}\endgroup
\caption{\textbf{Nine forecasts, different influence.} The curves coincide through step 26, when both schedules have used step 19 in six forecasts. We sum the absolute latent responses to a unit perturbation at step 19, holding later denoiser outputs fixed.}\label{fig:future}
\end{figure}
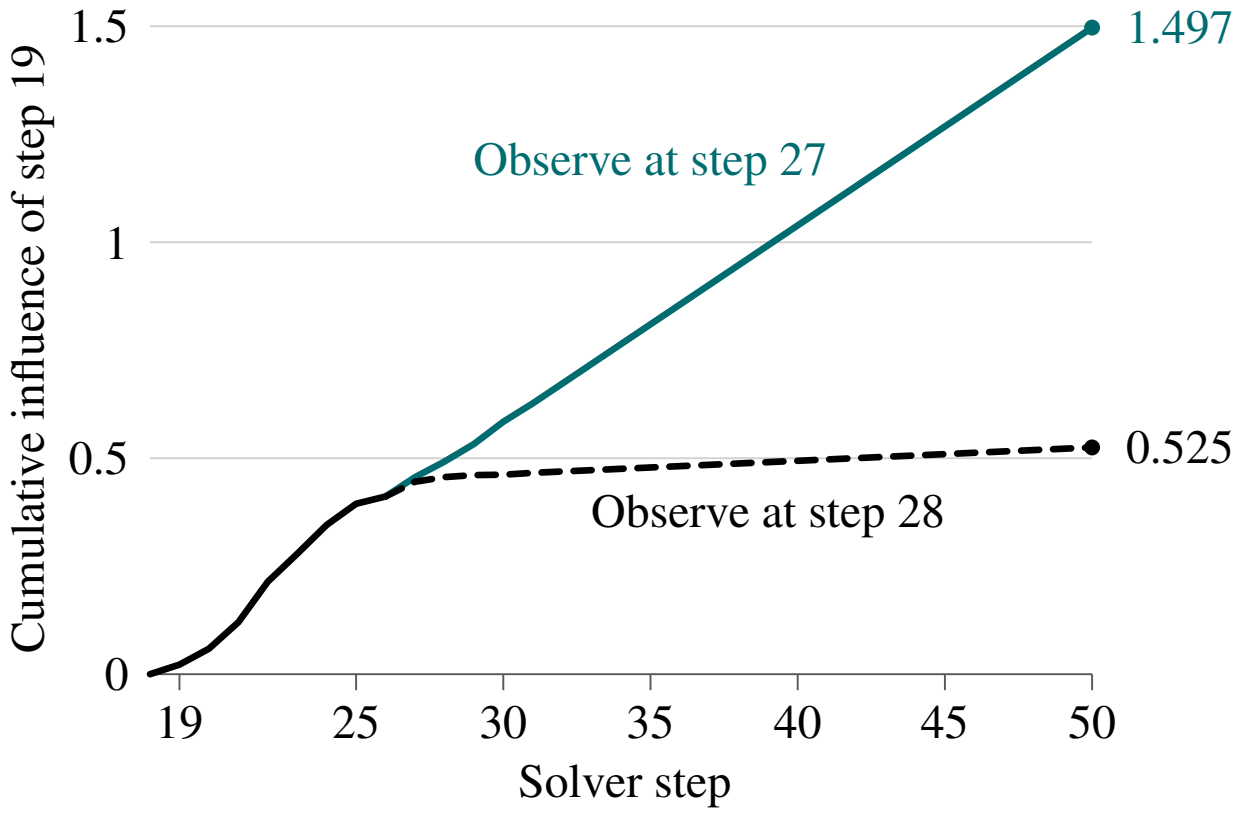
Consider a 40-call schedule on Wan. At step 23, the sampler refreshes the guidance correction in its cache. The older correction still enters the forecasts at steps 24--26 through the observation at step 19. The next observation determines how strongly that earlier correction affects subsequent forecasts.

If the sampler observes at step 27, it uses the new observation to forecast step 28. Delaying that observation by one step turns step 27 into a forecast instead. We keep every other action fixed. In both schedules, the observation at step 19 contributes to exactly nine forecasts.

The seventh forecast explains why the two curves in Figure~\ref{fig:future} diverge. Moving the forecast from step 28 to 27 changes this weight from a small positive value to a large negative one. The resulting update partly cancels earlier contributions from step 19. By the end of sampling, its cumulative influence falls from 1.497 to 0.525.

To measure the benefit of an early refresh, we compare each video with a fully guided reference generated from the same prompt and initial noise. Spending the extra call at step 19 instead of 49 improves fidelity on all 40 videos under both schedules (Table~\ref{tab:exchange}). Delaying the observation by one step reduces the mean LPIPS gain from 0.01884 to 0.01716, an 8.9\% drop. The value of an earlier refresh thus depends on where we place later observations.

\section{Joint Observation--Extrapolation Planning}\label{sec:method}
JOEP chooses observation and refresh times jointly by tracing their effects through the solver (Figure~\ref{fig:method}).

\subsection{Observation and guidance allocation}
We count steps from one in examples and from zero in formulas. Let $\Delta_t=\sigma_t-\sigma_{t+1}$ for decreasing noise levels $\sigma_0>\cdots>\sigma_n=0$. With conditional and unconditional outputs $c_t,c_t^{\varnothing}$ and guidance scale $\omega$, the guided field is
\begin{equation}
 v_t=c_t+g_t,\qquad g_t=(\omega-1)(c_t-c_t^{\varnothing}).
\end{equation}
The sampler maintains a cache of the latest correction $g$ and a history of observed guided estimates. A schedule $\pi$ assigns one action to each solver step.

\textbf{Full observation ($\f$, two calls).} Evaluate both branches, refresh $g$, and append $v_t$ to history.

\textbf{Conditional observation ($\cc$, one call).} Evaluate $c_t$ at the current latent. Append $c_t+g_\tau$ using the correction stored at the latest full step $\tau$.

\textbf{Extrapolation ($\e$, zero calls).} Forecast from the last three observations with a second-order finite-difference rule (O2). Leave both caches untouched.

Each action submits its estimate to the native solver. For $n_\f$ full and $n_\cc$ conditional observations, branch budget $b$ and observation count $m$ satisfy
\begin{equation}
 2n_\f+n_\cc=b,\qquad m=n_\f+n_\cc=(b+n_\cc)/2.
\end{equation}
Exchanging one $\f$ and one $\e$ for two $\cc$ adds one observation at fixed budget. We keep the longest full prefix admitting a pure ($\f/\e$) completion with at most three consecutive forecasts. The feasible set $\Omega_b$ permits up to four thereafter under a local weight bound (Appendix~\ref{app:implementation}).

\subsection{Solver-aware observation propagation}
A multistep solver carries past predictions into its next update \citep{deis,unipc}. Stack the latent $x_t$ with this solver memory $s_t$ in an augmented state. For a submitted estimate $y_t$, the solver advances this state with affine coefficients $A_t,L_t,b_t$,
\begin{equation}
 z_t=\begin{bmatrix}x_t\\s_t\end{bmatrix},\qquad
 z_{t+1}=A_tz_t+L_ty_t+b_t .
\end{equation}
Let $P_x=[I\;\;0]$ extract $x_t$. Holding all other submissions fixed, a unit change in $y_t$ reaches $x_q$ through
\[
 H_{qt}=\begin{cases}
 P_x A_{q-1}\cdots A_{t+1}L_t,&t<q,\\
 0,&t\ge q.
 \end{cases}
\]
The empty product is the identity. Coefficients fixed across trajectories and shared across coordinates give a scalar response at each boundary $q\in\Q=\{1,\ldots,n\}$. Euler has no memory and carries the same displacement forward. UniPC reweights past predictions, so their influence evolves.

Let $P$ sample the field at observation times $\obs=(p_0,\ldots,p_{m-1})$. The matrix $W\in\mathbb R^{n\times m}$ copies observations and fills forecast rows with O2 weights. Thus column $i$ of $B=HW$ traces every use of observation $i$,
\begin{equation}\label{eq:column}
 B_{:i}=\underbrace{H_{:p_i}}_{\text{current update}}
       +\underbrace{\sum_{t:\pi_t=\e}H_{:t}W_{ti}}_{\text{future forecasts}}.
\end{equation}
Figure~\ref{fig:future} accumulates $|B_{qi}|$ over $q$ for the observation at step 19. Its endpoint is $\norm{B_{:i}}_1$.

\paragraph{Closed-loop feedback.}
Let the matrix $T$ replace each observation's correction by its latest full source and set $C=B(T-I)$. Write $v,g$ for fields on the full trajectory and $e_v,e_g$ for their changes at the scheduled input states relative to the same times on that trajectory. The observation history equals $Pv+e_v+(T-I)(Pg+e_g)$. Multiplying by $B$ and subtracting $Hv$ gives the latent difference $\delta_\Q$ from full sampling
\begin{equation}\label{eq:decomp}
 \delta_{\Q}=\underbrace{(BP-H)v+CPg}_{\text{direct discrepancy}}
        +\underbrace{Be_v+Ce_g}_{\text{model feedback}}.
\end{equation}
On Wan, changing only a history entry shifts the next input by 0.305 and the returned field by 0.625 in root mean square (Appendix~\ref{app:uses}). Causality limits the feedback expansion to $m$ observations (Proposition~\ref{pr:feedback}). JOEP computes the direct response from the schedule and evaluates the resulting trajectories during calibration.

\subsection{Joint propagation of forecast and guidance errors}\label{sec:joint-cost}
Let $L$ bound field variation per unit noise change and $\lambda\ge0$ scale the corresponding guidance bound. Assume
\begin{equation}\label{eq:increments}
 \norm{v_{\ell+1}-v_\ell}\le L\Delta_\ell,\quad
 \norm{g_{\ell+1}-g_\ell}\le\lambda L\Delta_\ell .
\end{equation}
Each increment shifts all later values. Let $X_{t\ell}=\one\{t>\ell\}$ for $0\le\ell<n-1$. Both direct operators cancel constants. For either operator $M$, sum absolute responses at boundary $q$ and then over the trajectory,
\begin{equation}
 a_q(M)=\sum_\ell\Delta_\ell|(MX)_{q\ell}|,\quad
 d(M)=\sum_{q\in\Q}a_q(M).
\end{equation}
\begin{proposition}[Boundarywise risk]\label{pr:direct}
Under \eqref{eq:increments}, summing the worst direct error at each boundary gives $L\mathcal R_\lambda(\pi)$ with forecast cost $U$ and guidance cost $D$,
\begin{equation}\label{eq:line}
 \mathcal R_\lambda(\pi)=
 \underbrace{d(BP-H)}_{U\ \text{(forecast)}}+
 \lambda\underbrace{d(CP)}_{D\ \text{(stale guidance)}} .
\end{equation}
This bounds the worst simultaneous sum of norms.
\end{proposition}
Aligned increments attain each boundary bound separately (Appendix~\ref{app:response}). At fixed observation times, $U$ is constant and every $\lambda>0$ favors the same minimum-$D$ allocations. Moving an observation can change both costs through $B$.

\paragraph{Shared guidance errors.}
Consider two conditional observations after the same full refresh. Both miss the change in guidance preceding the first read. If their responses at a boundary are $\alpha$ and $\beta$, that change contributes in proportion to $|\alpha+\beta|$. Charging $|\alpha|+|\beta|$ would allow the same increment to take opposite directions at its two uses.

\begin{proposition}[Isolated reuse]\label{pr:isolated}
Let $d_i=\sigma_{p_{i-1}}-\sigma_{p_i}$ and $q_i=d_i\norm{B_{:i}}_1$. If every conditional observation follows a full one in the observation list, then $D$ is the sum of their $q_i$. Replacing an isolated reuse at $i$ by an isolated reuse at $j$ reduces $D$ exactly when $d_j\norm{B_{:j}}_1<d_i\norm{B_{:i}}_1$.
\end{proposition}
\paragraph{The joint choice in Table~\ref{tab:exchange}.}
Moving the observation to 28 makes reuse at 19 cheaper. On that grid, $D$ favors saving the refresh for 49. This saves 0.01862 in $D$ over the best allocation on grid 27 but adds 0.06567 to $U$. The extra forecast cost outweighs the saving for $0<\lambda<\lambda_\star$, where $\lambda_\star\approx3.53$ (Appendix~\ref{app:exchange}). Among the four schedules, refreshing at 19 and observing at 27 minimizes \eqref{eq:line} throughout this range and gives the lowest mean video LPIPS.

\begin{theorem}[Shared guidance source]\label{th:run}
Each maximal run $a,\ldots,j_*$ of conditional observations in $\obs$ contributes
\begin{equation}\label{eq:run}
 \sum_{r=a}^{j_*} d_r\left\lVert\sum_{i=r}^{j_*}B_{:i}\right\rVert_1
\end{equation}
to $D$. Distinct runs add. With only two conditional observations $i<j$,
\begin{equation}\label{eq:two}
 D(i,j)=\begin{cases}
 q_i+q_j & j>i+1,\\
 d_i\norm{B_{:i}+B_{:j}}_1+q_j & j=i+1.
 \end{cases}
\end{equation}
\end{theorem}
Equation~\eqref{eq:column} combines forecasts that use one observation. Theorem~\ref{th:run} combines observations that inherit one guidance error. The two SANA schedules in the introduction realize the two cases of~\eqref{eq:two}. A refresh between reuses separates their errors.
\subsection{Exact planning via interval responses}
We can evaluate a run of any length using two endpoints. A unit shift of all observations from $i$ onward has response $S_i=\sum_{j=i}^{m-1}B_{:j}$. Set $p_m=n$ and $S_m=0$. For a conditional read $i$, let $f(i)$ index the next full observation, or $m$ if none follows. The inner sum in \eqref{eq:run} telescopes,
\[
 \sum_{j=i}^{f(i)-1}B_{:j}=S_i-S_{f(i)}.
\]
Working backward, the planner already knows $S_{f(i)}$. This single response serves every read in the run. For the forecast term, group field increments by their next observation and set
\begin{equation}
 u_i=\sum_{\substack{p_{i-1}\le\ell<p_i\\ \ell<n-1}}
 \Delta_\ell\norm{S_i-(HX)_{:\ell}}_1 .
\end{equation}

\begin{theorem}[Sufficient response state]\label{th:dp}
Suppose forecasts use the last $r\ge2$ observations with weights determined by their times and the query time, summing to one. Start with at least $r$ full reads and enforce gap constraints locally. Then
\begin{equation}\label{eq:short}
 U=\sum_{i=1}^m u_i,\qquad
 D=\sum_{i:\pi_{p_i}=\cc}d_i\norm{S_i-S_{f(i)}}_1.
\end{equation}
For interior $i$, $S_i$ depends only on $p_{i-r+1:i+r-1}$. A window of $2r-2$ times, the remaining budget and the first future refresh response suffice for exact minimization of $U+\lambda D$.
\end{theorem}

\paragraph{Locality.}
Assign zero to observations before $i$ and one to the rest. Only $r-1$ gaps can mix the two values. Once all $r$ anchors equal one, every forecast equals one. Applying $H$ propagates this local transition through the solver.

\paragraph{Planning backward for O2 ($r=3$).}
A transition appends $p_{i+2}$ to $h=(p_{i-2},p_{i-1},p_i,p_{i+1})$ and shifts the window to $h'$. Gaps specify the forecasts. Write $V(h,k,\rho)$ for the minimum suffix cost with $k$ remaining calls and first full response $\rho$. For each legal transition minimize over the following alternatives for the indicated label,
\begin{align}
 \f:\ \rho&=S_i,\quad u_i+\min_{\rho'}V(h',k-2,\rho'),\\
 \cc:\ \rho&=\rho',\quad u_i+V(h',k-1,\rho')\nonumber\\
 &\hspace{51pt}+\lambda d_i\norm{S_i-\rho'}_1 .
\end{align}
The terminal state has zero calls, label zero and cost $u_m$. A full read resets the label and a conditional read passes it backward. Every compatible prefix adds the same cost to suffixes with identical $(h,k,\rho)$. By Bellman's principle of optimality \citep{bellman}, we keep the cheapest suffix.

\subsection{Adaptive envelope search and calibration}
Write $R_\pi(\lambda)=U_\pi+\lambda D_\pi$ for schedule $\pi$ and $\mathrm{DP}(\lambda)$ for a minimizer. The lowest of these lines at each scale defines the lower envelope. We seek schedules $\mathcal P$ that preserve it,
\begin{equation}\label{eq:coverage}
 \min_{\pi\in\mathcal P}R_\pi(\lambda)
 =\min_{\pi\in\Omega_b}R_\pi(\lambda)\quad\forall\lambda\ge0.
\end{equation}
Start with the lowest intercept and the best pure plan (zero slope). If they differ, solving at their crossing certifies the interval or splits it at a better plan \citep{aneja,dicho}.

The gap is the left side minus the right side of \eqref{eq:coverage}.

\begin{theorem}[Coverage across scales]\label{th:certificate}
Suppose $\Omega_b$ is finite and contains a pure plan. With exact arithmetic and a minimum-slope tie break, Algorithm~\ref{alg:planner} at $\epsilon=0$ achieves \eqref{eq:coverage} in $2K-1$ solves for $K>1$ positive-width segments. If the gaps at zero and all retained crossings are at most $\epsilon$, the gap is at most $\epsilon$ uniformly on $[0,\infty)$.
\end{theorem}
The gap is convex along each retained segment and nonincreasing along the final horizontal ray. Thus an entire interval can be certified at its endpoints. Isolated ties require no additional model runs.

\paragraph{Selecting under feedback.}
JOEP compares candidates to full sampling on four shared prompt--noise pairs. A mixed plan (one using $\cc$) must beat the pure plan on at least three inputs and meet the quality and latency criteria in Appendix~\ref{app:implementation}. The pure plan stays eligible. JOEP deploys the eligible plan with lowest mean LPIPS.

\begin{algorithm}[t]
\caption{Joint Observation--Extrapolation Planning}\label{alg:planner}
\begin{algorithmic}[1]
\REQUIRE Grid, $H$, $b$, calibration inputs, tolerance $\epsilon\ge0$
\STATE Compile legal gaps, $S_i$, $u_i$ and the full prefix
\STATE Break ties by lower $D$, then by schedule order
\STATE $a\gets\mathrm{DP}(0)$, $p\gets\arg\min_\pi^{\rm lex}(D_\pi,U_\pi)$
\STATE $\mathcal P\gets\{a,p\}$. Queue $(a,p)$ only if $D_a>D_p$
\WHILE{there is a queued pair $(l,r)$}
\STATE Pop it and set $w\gets (U_r-U_l)/(D_l-D_r)$
\STATE $c\gets\mathrm{DP}(w)$
\IF{$R_l(w)-R_c(w)>\epsilon$}
\STATE Insert $c$ and queue $(l,c)$ and $(c,r)$
\ENDIF
\ENDWHILE
\STATE Retain $p$ and screen $\mathcal P\setminus\{p\}$ against $p$ on paired inputs
\STATE \textbf{return} Eligible schedule with lowest mean LPIPS
\end{algorithmic}
\end{algorithm}

\section{Experiments}
\begin{table*}[!t]
\centering\scriptsize
\renewcommand{\arraystretch}{0.91}
\caption{\textbf{Fidelity at representative operating points.} Each budget counts denoiser branches. For each baseline we show the closest mean latency within 5\% of JOEP. Speedups include decoding and use 50 full steps for Wan and Klein, 20 for SANA. Bold marks the best quality per group. The last column gives motion error for video ($\downarrow$) and ImageReward for images ($\uparrow$). TS denotes TaylorSeer.}
\label{tab:deployment}
\setlength{\tabcolsep}{2pt}
\begin{tabular*}{\linewidth}{@{\extracolsep{\fill}}lllrrrrrrr@{}}
\toprule
Model & Target & Method & Sec. & Speed & LPIPS $\downarrow$ & PSNR $\uparrow$ & SSIM $\uparrow$ & CLIP $\uparrow$ & Motion/IR\\
\midrule
Wan & 58 & Short 29 & 138.32 & 1.66$\times$ & 0.40689 & 15.69 & 0.5718 & 0.2928 & 1.2813\\
 &  & TeaCache 0.075 & 130.51 & 1.76$\times$ & 0.14885 & 24.49 & 0.8427 & 0.2943 & 0.8382\\
 &  & MagCache .06/k2 & 130.92 & 1.76$\times$ & 0.07353 & 29.29 & 0.9279 & 0.2948 & 0.6158\\
 &  & BudCache 29 & 135.15 & 1.70$\times$ & 0.09849 & 27.49 & 0.9019 & 0.2942 & 0.7087\\
 &  & RA-CFGCache 0.20 & 140.20 & 1.64$\times$ & 0.04271 & \best{34.47} & 0.9680 & \best{0.2955} & \best{0.4517}\\
 &  & DPCache 58 & 135.44 & 1.70$\times$ & 0.05321 & 31.30 & 0.9467 & 0.2951 & 0.5360\\
 &  & JOEP (Ours) & 137.04 & 1.68$\times$ & \best{0.03368} & 34.27 & \best{0.9681} & 0.2950 & 0.4576\\
\midrule
 & 50 & Short 25 & 116.82 & 1.97$\times$ & 0.43501 & 15.19 & 0.5483 & 0.2934 & 1.2941\\
 &  & MagCache .10/k2 & 117.57 & 1.95$\times$ & 0.07834 & 29.09 & 0.9252 & 0.2948 & 0.6305\\
 &  & AlignCache 0.0325 & 112.94 & 2.03$\times$ & 0.07159 & 29.03 & 0.9252 & \best{0.2951} & 0.6231\\
 &  & RA-CFGCache 0.25 & 117.33 & 1.96$\times$ & 0.06452 & 31.83 & 0.9470 & \best{0.2951} & 0.5727\\
 &  & DPCache 50 & 117.48 & 1.96$\times$ & 0.08620 & 28.33 & 0.9083 & 0.2948 & 0.6703\\
 &  & JOEP (Ours) & 118.55 & 1.94$\times$ & \best{0.04287} & \best{32.64} & \best{0.9581} & 0.2950 & \best{0.5106}\\
\midrule
 & 40 & Short 20 & 95.60 & 2.40$\times$ & 0.47252 & 14.52 & 0.5149 & 0.2919 & 1.3242\\
 &  & TeaCache 0.12 & 96.79 & 2.37$\times$ & 0.17192 & 23.63 & 0.8223 & 0.2941 & 0.8862\\
 &  & MagCache .30/k3 & 95.25 & 2.41$\times$ & 0.10728 & 27.37 & 0.8982 & 0.2946 & 0.7457\\
 &  & BudCache 20 & 94.67 & 2.43$\times$ & 0.19153 & 23.14 & 0.8067 & 0.2940 & 0.9283\\
 &  & DPCache 40 & 95.01 & 2.42$\times$ & 0.09865 & 27.44 & 0.8950 & \best{0.2950} & 0.7313\\
 &  & JOEP (Ours) & 95.94 & 2.39$\times$ & \best{0.08805} & \best{27.91} & \best{0.9065} & 0.2946 & \best{0.7296}\\
\midrule
Klein & 58 & Short 29 & 15.73 & 1.71$\times$ & 0.20050 & 19.83 & 0.8150 & 0.3135 & \best{0.9902}\\
 &  & DPCache 58 & 15.76 & 1.71$\times$ & 0.08253 & 25.95 & 0.9202 & 0.3139 & 0.9689\\
 &  & JOEP (Ours) & 15.74 & 1.71$\times$ & \best{0.03412} & \best{31.11} & \best{0.9673} & \best{0.3141} & 0.9594\\
\midrule
 & 50 & Short 25 & 13.61 & 1.98$\times$ & 0.21367 & 19.39 & 0.8047 & 0.3132 & \best{0.9748}\\
 &  & TeaCache .30 & 13.74 & 1.96$\times$ & 0.16872 & 20.88 & 0.8410 & 0.3136 & 0.9431\\
 &  & MagCache .12/k2 & 13.67 & 1.97$\times$ & 0.08339 & 25.44 & 0.9197 & 0.3133 & 0.9545\\
 &  & DBCache 0.08 & 13.54 & 1.99$\times$ & 0.16187 & 21.83 & 0.8515 & 0.3136 & 0.9261\\
 &  & DBCache + TS 0.08 & 13.84 & 1.95$\times$ & 0.10419 & 24.00 & 0.9001 & 0.3133 & 0.9718\\
 &  & TS Lite 2 & 14.16 & 1.90$\times$ & 0.10505 & 24.28 & 0.8995 & 0.3140 & 0.9678\\
 &  & DPCache 50 & 13.64 & 1.98$\times$ & 0.07948 & 26.07 & 0.9236 & 0.3140 & 0.9655\\
 &  & JOEP (Ours) & 13.60 & 1.98$\times$ & \best{0.03740} & \best{30.62} & \best{0.9635} & \best{0.3141} & 0.9666\\
\midrule
 & 42 & Short 21 & 11.47 & 2.35$\times$ & 0.22292 & 19.26 & 0.7980 & 0.3133 & \best{0.9758}\\
 &  & MagCache .24/k3 & 11.54 & 2.34$\times$ & 0.11106 & 23.88 & 0.8931 & 0.3135 & 0.9504\\
 &  & DBCache 0.24 & 11.48 & 2.35$\times$ & 0.15419 & 21.99 & 0.8551 & 0.3134 & 0.9144\\
 &  & DBCache + TS 0.24 & 11.48 & 2.35$\times$ & 0.12390 & 22.81 & 0.8826 & 0.3137 & 0.9553\\
 &  & DPCache 42 & 11.50 & 2.34$\times$ & 0.09427 & 25.25 & 0.9089 & 0.3139 & 0.9680\\
 &  & JOEP (Ours) & 11.46 & 2.35$\times$ & \best{0.06027} & \best{27.42} & \best{0.9398} & \best{0.3145} & 0.9708\\
\midrule
SANA & 24 & Short 12 & 0.813 & 1.52$\times$ & 0.27576 & 16.83 & 0.7035 & 0.3172 & 0.9262\\
 &  & TeaCache 0.152 & 0.818 & 1.51$\times$ & 0.32576 & 15.80 & 0.6571 & \best{0.3175} & 0.9320\\
 &  & DPCache 24 & 0.818 & 1.51$\times$ & 0.27300 & 16.81 & 0.6951 & 0.3160 & \best{0.9708}\\
 &  & JOEP (Ours) & 0.819 & 1.51$\times$ & \best{0.12568} & \best{22.10} & \best{0.8469} & 0.3153 & 0.9512\\
\midrule
 & 20 & Short 10 & 0.710 & 1.74$\times$ & 0.33013 & 15.56 & 0.6495 & \best{0.3178} & 0.9257\\
 &  & TeaCache 0.2 & 0.692 & 1.78$\times$ & 0.37718 & 14.74 & 0.6109 & 0.3165 & 0.9111\\
 &  & DBCache + TS 0.24 & 0.697 & 1.77$\times$ & 0.29752 & 16.25 & 0.6760 & 0.3156 & 0.9180\\
 &  & DPCache 20 & 0.714 & 1.73$\times$ & 0.28310 & 16.70 & 0.6835 & 0.3152 & \best{0.9636}\\
 &  & JOEP (Ours) & 0.712 & 1.73$\times$ & \best{0.22373} & \best{18.12} & \best{0.7431} & 0.3139 & 0.9229\\
\midrule
 & 18 & Short 9 & 0.661 & 1.87$\times$ & 0.36727 & 14.81 & 0.6113 & \best{0.3183} & 0.9060\\
 &  & TeaCache 0.2 & 0.692 & 1.78$\times$ & 0.37718 & 14.74 & 0.6109 & 0.3165 & 0.9111\\
 &  & MagCache 0.061 & 0.661 & 1.87$\times$ & 0.29229 & \best{17.25} & \best{0.6853} & 0.3162 & \best{0.9208}\\
 &  & DBCache 0.24 & 0.676 & 1.83$\times$ & 0.31669 & 16.43 & 0.6642 & 0.3169 & 0.8920\\
 &  & DBCache + TS 0.24 & 0.697 & 1.77$\times$ & 0.29752 & 16.25 & 0.6760 & 0.3156 & 0.9180\\
 &  & TS Lite 3 & 0.660 & 1.87$\times$ & 0.34201 & 15.13 & 0.6257 & 0.3157 & 0.8539\\
 &  & DPCache 18 & 0.661 & 1.87$\times$ & 0.30035 & 16.25 & 0.6648 & 0.3149 & 0.9134\\
 &  & JOEP (Ours) & 0.664 & 1.86$\times$ & \best{0.28438} & 16.62 & 0.6840 & 0.3139 & 0.8649\\
\bottomrule
\end{tabular*}
\end{table*}

\paragraph{Setup.}
We evaluate Wan2.1-T2V-1.3B \citep{wan} with UniPC \citep{unipc}, FLUX.2 Klein Base 4B \citep{klein} with Euler and SANA 1.5 1.6B \citep{sana15} with DPM-Solver++ \citep{dpmplus}. We match prompts and initial noise to full sampling on 100 VBench videos \citep{vbench} and 200 COCO prompts each for Klein and SANA \citep{coco}. We calibrate on four separate inputs per model and measure LPIPS \citep{lpips}, PSNR, SSIM, CLIP \citep{clip}, motion error or ImageReward \citep{reward}, and end-to-end latency on an RTX 6000D. Video LPIPS averages all 81 frames (Appendix~\ref{app:implementation}).

\subsection{Fidelity at matched latency}
\begin{figure*}[!t]
\centering
\begin{minipage}[t]{.653\linewidth}
\centering\includegraphics[width=\linewidth]{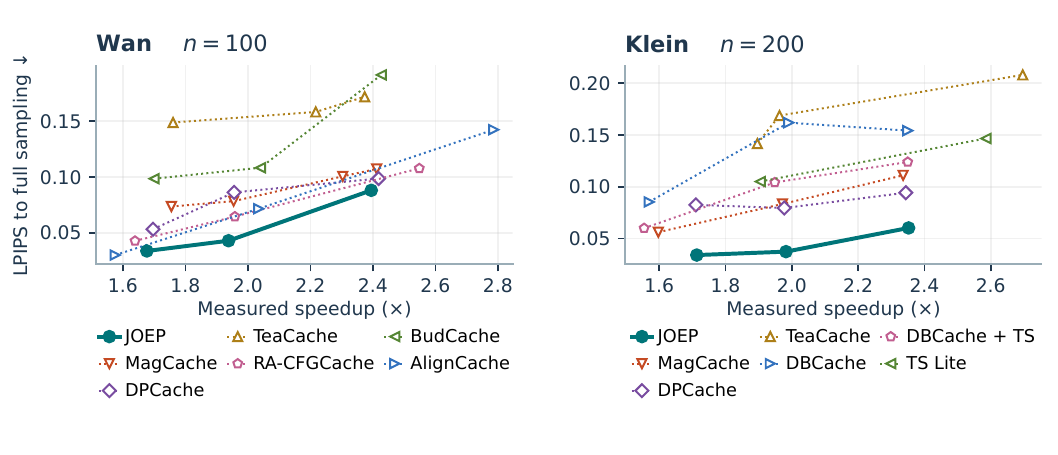}
\caption{\textbf{Wan and Klein speed--fidelity curves.} Lines connect settings of each method. Lower and farther right is better.}\label{fig:speed}
\end{minipage}\hfill
\begin{minipage}[t]{.326\linewidth}
\centering\includegraphics[width=\linewidth]{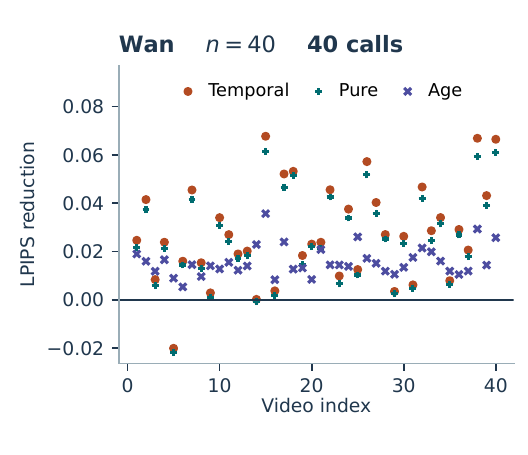}
\caption{\textbf{Paired gains.} Each point shows a control's LPIPS minus JOEP's (Table~\ref{tab:fixed}).}\label{fig:paired}
\end{minipage}
\par\medskip
{\small\sffamily
\newcommand{\sport}[2]{\includegraphics[width=.194\linewidth,trim=#1,clip]{panels/#2.jpg}}
\newcommand{\sportsrow}[2]{\sport{#2}{#1-0}&\sport{#2}{#1-1}&\sport{#2}{#1-2}&\sport{#2}{#1-3}&\sport{#2}{#1-4}}
\begin{tabular}{@{}c@{\hskip.006\linewidth}c@{\hskip.006\linewidth}c@{\hskip.006\linewidth}c@{\hskip.006\linewidth}c@{}}
Full50 & \textcolor{sea}{\bfseries JOEP (Ours)} & MagCache & DPCache & TeaCache\\[2pt]
\sportsrow{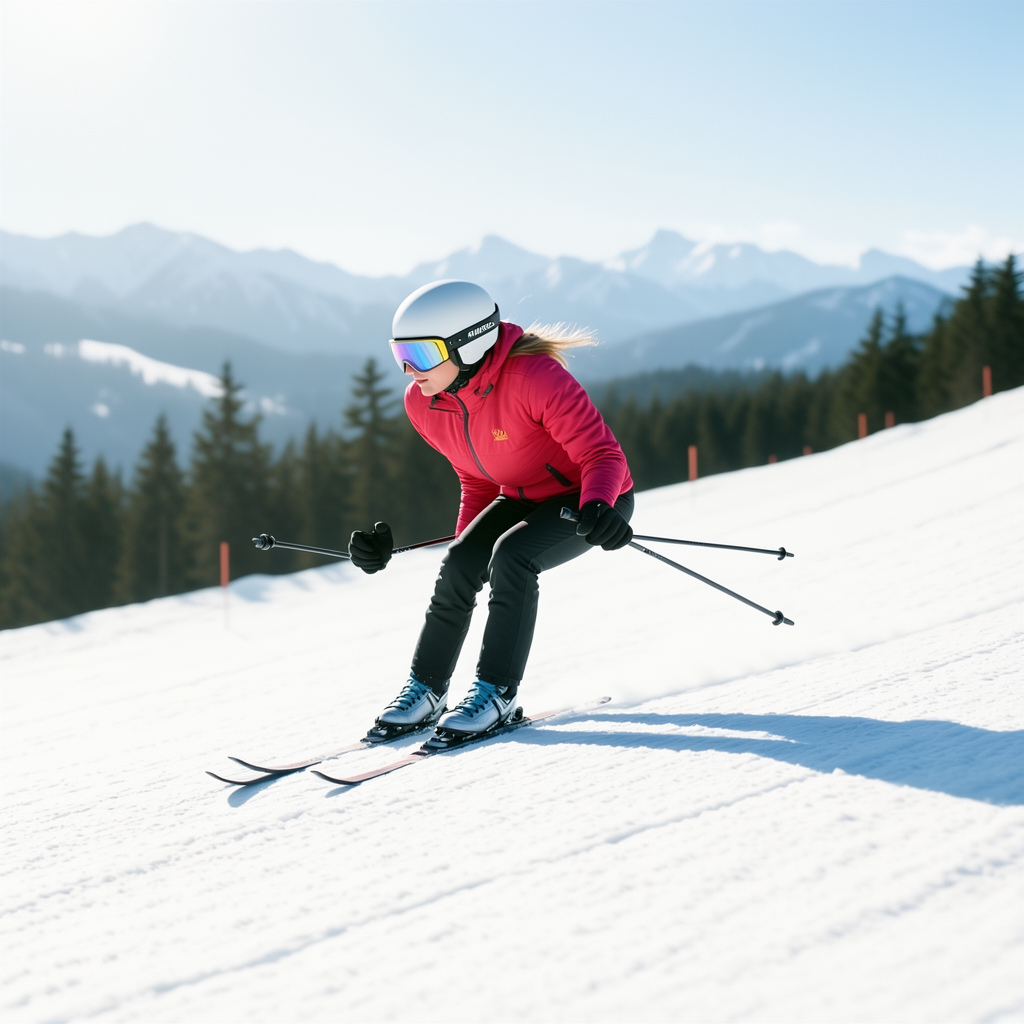}{0bp 72bp 0bp 85bp}\\[1pt]
\sportsrow{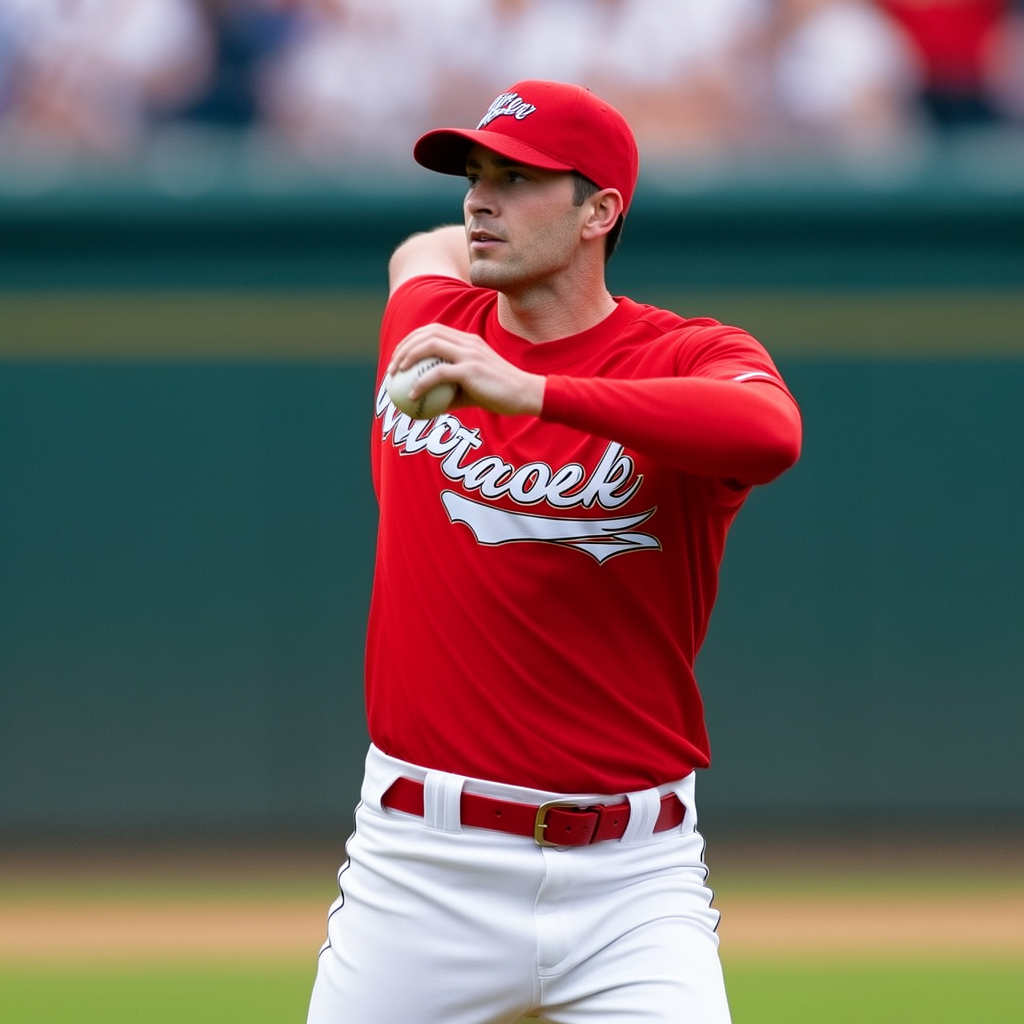}{0bp 145bp 0bp 10bp}
\end{tabular}\par}
\caption{\textbf{Klein at $1.94$--$1.98\times$ speedup.} JOEP preserves the skier's orange jacket and pole positions and the pitcher's arm across his chest. Each row highlights a visible difference at matched prompt, noise and crop.}\label{fig:sports}
\end{figure*}

JOEP leads all nine groups in LPIPS (Table~\ref{tab:deployment}). At 50 calls, 28 observations on Wan and 25 on Klein reduce LPIPS by 50.3\% and 52.9\% relative to DPCache and by 45.3\% and 55.2\% relative to MagCache (Figure~\ref{fig:speed}). Figures~\ref{fig:teaser} and~\ref{fig:sports} illustrate the gains in appearance and pose.

SANA trades one refresh for one extra observation at each budget. Relative to DPCache, JOEP lowers LPIPS by 21.0\% at 20 calls and 5.3\% at 18. At 18 calls DPCache scores higher on prompt alignment and predicted preference.

\subsection{Effect of propagation-aware planning}\label{sec:contrast}
Temporal scores squared noise gaps since the last observation and refresh under the same search and calibration.

\paragraph{Observation timing.}
At 58 calls on Wan, both plans make 26 full and six conditional observations in the same order. Advancing five observations by one step lowers LPIPS from 0.03726 to 0.03431 (7.9\%, 40/40 held-out videos, Figure~\ref{fig:five} and Tables~\ref{tab:timing}--\ref{tab:interactions}).

\begin{table}[!ht]
\centering\footnotesize
\caption{\textbf{Wan, 40 calls ($2.42\times$), 40 videos.} Age minimizes squared refresh gaps at JOEP's observation times.}\label{tab:fixed}
\setlength{\tabcolsep}{1.5pt}
\begin{tabular*}{\linewidth}{@{\extracolsep{\fill}}lcrrrr@{}}
\toprule
Planner & F/C & Sec. & LPIPS $\downarrow$ & SSIM $\uparrow$ & Motion $\downarrow$\\
\midrule
Temporal & 20/0 & 94.78 & 0.10619 & 0.8884 & 0.8164\\
Pure & 20/0 & 94.76 & 0.10318 & 0.8902 & 0.8063\\
Age & 19/2 & 94.75 & 0.09425 & 0.8986 & 0.7637\\
JOEP (Ours) & 19/2 & 94.79 & \best{0.07844} & \best{0.9145} & \best{0.6928}\\
\bottomrule
\end{tabular*}
\end{table}

\begin{table}[!ht]
\centering\footnotesize\renewcommand{\arraystretch}{.89}
\caption{\textbf{Joint planning at fixed call counts.} LPIPS and JOEP wins where schedules differ (Appendix~\ref{app:allocation}).}\label{tab:decisions}
\setlength{\tabcolsep}{1pt}
\begin{tabular*}{\linewidth}{@{\extracolsep{\fill}}lrrrr@{}}
\toprule
Setting & Control & JOEP (Ours) & Gain & Wins\\
\midrule
\multicolumn{5}{@{}l}{\emph{Fixed times, local vs. cumulative}}\\
SANA 20 & 0.27130 & \best{0.22373} & 17.53\% & 198/200\\
SANA 18 & 0.32493 & \best{0.28438} & 12.48\% & 196/200\\
Wan 50 & 0.06874 & \best{0.04263} & 37.98\% & 40/40\\
Wan 58 & 0.04547 & \best{0.03431} & 24.54\% & 40/40\\
\addlinespace[1pt]
\multicolumn{5}{@{}l}{\emph{Fixed counts, staged vs. joint}}\\
Wan 40 & 0.11937 & \best{0.07844} & 34.29\% & 40/40\\
Klein 58 & 0.04127 & \best{0.03616} & 12.39\% & 39/40\\
\bottomrule
\end{tabular*}
\end{table}

\paragraph{Shared guidance.}
For fixed observation times, a local rule reuses guidance where the individual costs $q_i$ are lowest. JOEP counts every observation affected by each missed change in guidance (Theorem~\ref{th:run}). On SANA at 20 calls, the local rule reuses one correction at steps 8 and 11. Moving a refresh from 19 to 11 lets steps 8 and 19 draw on different corrections. At fixed $U$, $D$ falls from 0.234 to 0.192 and LPIPS by 17.53\%. JOEP improves fidelity on all four grids where the rules differ (Table~\ref{tab:decisions}).

\paragraph{Joint planning.}
Given JOEP's action counts, a staged planner first minimizes $U$ over observation times, then $D$ over refreshes. The two plans differ at two of nine budgets. In both, JOEP accepts a small increase in $U$ to reduce $D$. On Klein, both plans reuse guidance at steps 24 and 27. Moving four later observations one step earlier nearly halves $D$ and lowers LPIPS by 12.39\%. On Wan the LPIPS reduction reaches 34.29\%.

\paragraph{Observation density.}
At 50 calls on Wan, JOEP takes three more observations than Temporal, cutting LPIPS by 26.32\% when CFG branches run separately and 25.65\% when batched (Appendix~\ref{app:execution}). At 40 calls one extra observation lowers LPIPS by 26.1\% (39/40 wins, Table~\ref{tab:fixed} and Figure~\ref{fig:paired}). At 18 calls on SANA, changing placement alone lowers LPIPS by 10.06\% (Appendix~\ref{app:sana}).

\subsection{Adaptive search across error scales}
At 40 calls on Wan, 25 solves reduce 32.1 billion schedules to 13. The selected plan improves on the best pure schedule by 24.0\% (38/40 wins).

At 50 and 58 calls, a log grid misses both deployed plans. With the same 15 solves per budget, adaptive search lowers LPIPS by 3.2\% and 7.3\%, respectively.

Adaptive search uses 28 and 32 calibration runs, compared with 20 per grid. At the same 20-run budget, minimizing the worst gap over subsets of the envelope (Proposition~\ref{pr:gap}) recovers both plans retrospectively (Appendix~\ref{app:ranking}).

\noindent\begin{minipage}{\linewidth}\textbf{Offline cost.}
Planning takes 0.17--5.15 CPU seconds on Wan and Klein. At 40 calls Wan saves 133.83 seconds per video, recovering the 5,099-second setup cost on video 39 (Table~\ref{tab:stability}).
\end{minipage}

\section{Discussion}
\paragraph{The solver shapes the candidate set.}
Replacing UniPC with Euler in the planner removes four of eight Wan candidates at 50 calls, including the deployed plan (Appendix~\ref{app:solver}). The solver also determines how differences in the sampled states reach later denoiser calls. Across 13 UniPC candidates at 40 calls, direct and closed-loop errors rank schedules similarly (Kendall $\tau=0.82$--$0.95$), yet feedback changes the top choice on three of four inputs (Appendix~\ref{app:ranking}).

\paragraph{From calibration to deployment.}
Online methods update thresholds \citep{align} or revise past forecasts \citep{postcache}. During calibration, JOEP runs each candidate on the same inputs so that later predictions reflect the states its earlier decisions produce. The selected schedule fixes every read and refresh before inference.

\paragraph{Trajectory and terminal fidelity.}
On Wan with Euler, three fully guided 40-call schedules differ only in timing. JOEP achieves the lowest cumulative bound because gains at earlier steps outweigh a larger error bound at the final step. Temporal has a lower terminal bound and lower video LPIPS (Appendix~\ref{app:execution}). Future work could weight each solver step by its influence on the decoded sample through denoiser feedback.

A correction can influence forecasts long after its replacement. Tracing that influence lets JOEP choose between fresher guidance and an extra observation.

\clearpage
\section*{Impact Statement}
Static schedules can reduce the cost of generating images and videos repeatedly on a fixed configuration. Increased throughput can also make misleading synthetic media cheaper to produce. Matching the full sampler can preserve its biases. Deployment studies should assess demographic performance and energy use as generation volume changes.

\section*{AI Disclosure Statement}
AI tools assisted with experimental design and evaluation, coding, and manuscript preparation. We checked AI-assisted derivations on small cases and recomputed propagation costs and paired statistics.
\bibliography{references}
\bibliographystyle{icml2027}
\clearpage
\onecolumn
\appendix
\section{Proofs and assumptions}\label{app:proofs}
\subsection{From a solver impulse to a sharp boundary cost}\label{app:response}
We use the state transition representation of a discrete linear system \citep{systems}. Augmenting the latent with solver memory lets us trace one perturbation through all subsequent updates.

\paragraph{The native response.}
Use arrival index $q$ for the latent after $q$ submissions. All schedules share an initial state and the same affine solver coefficients. For two submitted sequences with difference $\delta y$, subtract the recurrences to obtain
$\delta z_{t+1}=A_t\delta z_t+L_t\delta y_t$ with $\delta z_0=0$.
Induction gives $\delta x_q=\sum_t H_{qt}\delta y_t$, where
\begin{equation}
 H_{qt}=\begin{cases}
 P_x A_{q-1}\cdots A_{t+1} L_t & t<q,\\
 0 & t\ge q .
 \end{cases}
\end{equation}
The empty product is identity. Each operator acts identically on latent coordinates, so we suppress the corresponding identity factor. For example, if a solver uses
$x_{t+1}=\alpha_t x_t+\beta_t y_t+\eta_t y_{t-1}+b_t$, take $z_t=(x_t,y_{t-1})^\top$. Its transition and injection are
\[
 A_t=\begin{pmatrix}\alpha_t&\eta_t\\0&0\end{pmatrix},
 \qquad L_t=\begin{pmatrix}\beta_t\\1\end{pmatrix}.
\]
A unit submission changes $x_{t+1}$ by $\beta_t$ and $x_{t+2}$ by $\alpha_{t+1}\beta_t+\eta_{t+1}$. Propagating the latent alone would lose the second summand. The same impulse construction handles a longer memory by augmenting the state. The argument assumes fixed coefficients and exact arithmetic.

\paragraph{Two distinct histories.}
Let $x^\star$ and $x^\pi$ denote the full and scheduled trajectories. Write $v_t=v_t(x_t^\star)$ and
$e_{v,i}=v_{p_i}(x^\pi_{p_i})-v_{p_i}(x^\star_{p_i})$, with the analogous convention for $g$.
At observation $i$, let $s(i)$ index the latest full observation, including $i$ itself if full. Thus $T_{ij}=\mathbf1\{j=s(i)\}$. The conditional branch returns $(Pv+e_v)_i-(Pg+e_g)_i$. Adding the stored guidance gives the vector of history entries
\begin{equation}
 h^\pi=(Pv+e_v)-(Pg+e_g)+T(Pg+e_g).
\end{equation}
On an $\f$ row the last two terms cancel. On a $\cc$ row the conditional field is current while the correction comes from $p_{s(i)}$. The full-field terms cancel on a $\cc$ row, which requires only the conditional branch.

Each observation writes one entry of $h^\pi$ and each $\e$ reads previous entries without appending a prediction. Hence $y^\pi=Wh^\pi$. On any fixed set of arrival rows, restrict $H$ to those rows and put $B=HW$, $C=B(T-I)$. Substitution gives
\begin{align}
 H(y^\pi-v)
 &= HW\{Pv+(T-I)Pg\}-Hv + HW\{e_v+(T-I)e_g\}\nonumber\\
 &= (BP-H)v+CPg + Be_v+Ce_g .\label{eq:all-rows}
\end{align}
Setting the rows to $\Q$ recovers \eqref{eq:decomp}. Even at a full refresh, the field can change by $e_{v,i}$. This is the feedback term that reappears in Appendix~\ref{app:feedback}.

\paragraph{Why variation controls the error.}
For a sequence $v$ of vectors let $\nabla v_\ell=v_{\ell+1}-v_\ell$. Then $v=\one v_0^\top+X\nabla v$, where $X_{t\ell}=\mathbf1\{t>\ell\}$. For every $M$ with zero row sums,
\begin{equation}\label{eq:tails}
 (Mv)_q=\sum_{\ell=0}^{n-2}\underbrace{\left(\sum_{t=\ell+1}^{n-1}M_{qt}\right)}_{(MX)_{q\ell}}\nabla v_\ell .
\end{equation}
A change across gap $\ell$ shifts the entire suffix. Its coefficient therefore collects all later uses with their signs before taking a norm. Since $P$, $W$ and $T$ preserve constants, both $M=BP-H$ and $N=CP$ have zero row sums. The potentially large offsets $v_0$ and $g_0$ drop out exactly.

\begin{proof}[Proof of Proposition~\ref{pr:direct}]
Let $r_q=(Mv+Ng)_q$. Applying \eqref{eq:tails} separately to the two fields gives
\begin{align}
 \norm{r_q}
 &\le \sum_\ell |(MX)_{q\ell}|\norm{\nabla v_\ell}
       +\sum_\ell |(NX)_{q\ell}|\norm{\nabla g_\ell}\nonumber\\
 &\le L\sum_\ell\Delta_\ell\big(|(MX)_{q\ell}|+\lambda|(NX)_{q\ell}|\big)
 = L\big(a_q(M)+\lambda a_q(N)\big).
\end{align}
For a fixed row $q$, choose any unit vector $e$ and set
\[
 \nabla v_\ell=L\Delta_\ell\operatorname{sgn}((MX)_{q\ell})e,\qquad
 \nabla g_\ell=\lambda L\Delta_\ell\operatorname{sgn}((NX)_{q\ell})e .
\]
These increments can be integrated starting from arbitrary offsets. Independence of the two increment balls makes the joint choice feasible. Every nonzero summand now points along $e$, attaining equality. Denoting the admissible fields by $\mathcal V$, we obtain
\begin{equation}
 \sup_{(v,g)\in\mathcal V}\sum_{q\in\Q}\norm{r_q}
 \ \le\ \sum_{q\in\Q}\sup_{(v,g)\in\mathcal V}\norm{r_q}
 =L\big[d(M)+\lambda d(N)\big].
\end{equation}
The construction on the right may use a different field at each boundary.
\end{proof}

\paragraph{Where conservatism enters.}
Consider two scalar increments $a,b\in[-1,1]$ and two boundary responses $a+b$ and $a-b$. Each can reach magnitude two. Together they satisfy $|a+b|+|a-b|=2\max(|a|,|b|)\le2$. The sum of the two maxima is four and the largest attainable sum is two. The forecast operator $M$ depends only on the observation times. Changing full reads to conditional reads at those times modifies only $N$. For any two such assignments the difference in the normalized objective is exactly $\lambda(D_1-D_2)$. This is why a single minimization of $D$ works for every positive scale, with all assignments tied at zero.

\subsection{How a stale correction is shared}\label{app:shared}
For Proposition~\ref{pr:isolated}, the missed guidance increment at each conditional observation occupies only its preceding gap. These gaps are disjoint and the coefficient of every increment within gap $i$ is $-B_{:i}$. Applying \eqref{eq:line} gives $\sum_i q_i$ over conditional observations. Subtracting the two costs gives the exchange criterion.

\begin{proof}[Proof of Theorem~\ref{th:run}]
Fix a maximal run $a,\ldots,j_*$ of conditional observations in the ordered observation list. Its preceding observation is full. Predictions between reads leave the source and the run intact. Define the gap increment
\[
 G_r=g_{p_r}-g_{p_{r-1}}=\sum_{\ell=p_{r-1}}^{p_r-1}\nabla g_\ell,\qquad
 \sum_{\ell=p_{r-1}}^{p_r-1}\Delta_\ell=d_r .
\]
At observation $i$ in the run, the correction error on the reference trajectory is $-\sum_{r=a}^{i}G_r$. Thus the run contributes to $CPg$ the array
\begin{equation}\label{eq:run-reorder}
 -\sum_{i=a}^{j_*} B_{:i}\sum_{r=a}^{i}G_r
 =-\sum_{r=a}^{j_*}\left(\sum_{i=r}^{j_*}B_{:i}\right)G_r .
\end{equation}
Here a response column multiplies a row of latent coordinates. Fix a native increment $\ell$ in the gap $[p_{r-1},p_r)$. Comparing coefficients in \eqref{eq:tails} and \eqref{eq:run-reorder} gives
\[
 (CPX)_{:\ell}=-\sum_{i=r}^{j_*}B_{:i}.
\]
Every observation that inherits this increment carries the same direction. Its signed responses therefore add before we take a norm. Distinct runs use disjoint sets of native increments because the intervening full read resets the source. Increments outside all run gaps have zero coefficient. Summing their absolute coefficients over the common boundaries yields
\[
 D=\sum_{\text{runs }[a,j_*]}\sum_{r=a}^{j_*}
 \sum_{\ell=p_{r-1}}^{p_r-1}\Delta_\ell
 \sum_{q\in\Q}\left|\sum_{i=r}^{j_*}B_{qi}\right|
 =\sum_{\text{runs }[a,j_*]}\sum_{r=a}^{j_*}d_r\left\|\sum_{i=r}^{j_*}B_{:i}\right\|_1 .
\]
For two nonadjacent omissions each run is a singleton. For adjacent $j=i+1$, the error is $-(B_{:i}+B_{:j})G_i-B_{:j}G_j$. The first gap is shared and the second belongs only to $j$, yielding \eqref{eq:two}.
\end{proof}

\subsection{Controlled exchange of guidance refreshes}\label{app:exchange}
The four choices in Table~\ref{tab:exchange} share a 40-call budget. Let $i(19)$ index the observation at step 19.

\begin{table}[!ht]
\caption{Four schedules on the same 40 videos. Only the actions shown vary. All schedules reuse guidance at step 12.}
\centering\small
\begin{tabular}{@{}ccccrrrr@{}}
\toprule
19 & 27 & 28 & 49 & $U$ & $D$ & $\sum_q|B_{q,i(19)}|$ & LPIPS\\
\midrule
F & F & E & C & .303051 & .051127 & 1.49676 & \best{.085257}\\
C & F & E & F & .303051 & .074366 & 1.49676 & .104098\\
\midrule
F & E & F & C & .368721 & .051127 & .52494 & \best{.086296}\\
C & E & F & F & .368721 & .032506 & .52494 & .103456\\
\bottomrule
\end{tabular}
\end{table}

\noindent\begin{minipage}[c]{.53\linewidth}
\textbf{From signed response to influence.}
The curves show the latent response to a unit perturbation at 19 with later denoiser returns fixed. The first six forecasts that use step 19 occur at 20--22 and 24--26. The last three occur at $(28,29,30)$ or $(27,29,30)$ with weights $(.0443,.1848,.4340)$ or $(-2.6176,.0377,.1575)$. Adding the absolute responses through each step gives Figure~\ref{fig:future}.
\end{minipage}\hfill
\begin{minipage}[c]{.45\linewidth}
\centering
\ifLivePlots
\begin{tikzpicture}[x=.184cm,y=12cm,font=\sffamily\scriptsize]
\fill[ink!5] (18,-.1) rectangle (26,.043);
\draw[black!15] (18,-.10) -- (50,-.10) (18,-.05) -- (50,-.05);
\draw[black!42] (18,0) -- (50,0);
\node[anchor=west,font=\sffamily\bfseries\footnotesize] at (16,.063) {Response to a unit error at step 19};
\node[ink] at (22,.025) {Shared};
\foreach \v/\w in {0/0,-.05/-.05,-.1/-.10}
 \node[anchor=east,inner sep=1pt] at (18,\v) {$\w$};
\foreach \x in {19,27,35,43,50}
 \node at (\x,-.114) {\x};
\draw[line width=1.15pt,ink] plot coordinates {(18,0.000000000) (19,-0.022136737) (20,-0.036815642) (21,-0.061221438) (22,-0.093881190) (23,-0.064624369) (24,-0.066811125) (25,-0.049000320) (26,-0.016866450)};
\draw[line width=1.15pt,sea] plot coordinates {(26,-0.016866450) (27,-0.044676713) (28,-0.036044553) (29,-0.040641792) (30,-0.051633982) (31,-0.042544421) (32,-0.045623512) (33,-0.045827646) (34,-0.045792481) (35,-0.045788266) (36,-0.045788667) (37,-0.045788754) (38,-0.045788750) (39,-0.045788744) (40,-0.045788744) (41,-0.045788747) (42,-0.045788745) (43,-0.045788746) (44,-0.045788746) (45,-0.045788749) (46,-0.045788749) (47,-0.045788749) (48,-0.045788749) (49,-0.045788751) (50,-0.045788751)};
\draw[line width=1.15pt,rust] plot coordinates {(26,-0.016866450) (27,0.034081728) (28,-0.010827635) (29,0.004610114) (30,0.000930947) (31,0.004275788) (32,0.003155864) (33,0.003081129) (34,0.003093906) (35,0.003095447) (36,0.003095301) (37,0.003095271) (38,0.003095273) (39,0.003095275) (40,0.003095274) (41,0.003095275) (42,0.003095273) (43,0.003095275) (44,0.003095275) (45,0.003095274) (46,0.003095274) (47,0.003095274) (48,0.003095274) (49,0.003095272) (50,0.003095272)};
\node[anchor=west,text=rust] at (33,.024) {Observe at 28};
\node[anchor=west,text=sea] at (33,-.068) {Observe at 27};
\node at (34,-.14) {Solver step};
\end{tikzpicture}
\else
\begingroup
\setlength{\unitlength}{1bp}\sffamily\scriptsize
\begin{picture}(192.834,83.205)
\put(23.98,18.744){\color{ink!5}\rule{41.73bp}{48.64bp}}
\put(23.98,18.744){\color{black!15}\line(1,0){166.91}}
\put(23.98,35.752){\color{black!15}\line(1,0){166.91}}
\put(23.98,52.76){\color{black!42}\line(1,0){166.91}}
\put(11.8,74.7){\footnotesize\bfseries Response to a unit error at step 19}
\put(44.85,61.25){\makebox(0,0){\color{ink}Shared}}
\put(22.8,52.76){\makebox(0,0)[r]{$0$}}
\put(22.8,35.75){\makebox(0,0)[r]{$-.05$}}
\put(22.8,18.74){\makebox(0,0)[r]{$-.10$}}
\put(29.2,14){\makebox(0,0){19}}
\put(70.92,14){\makebox(0,0){27}}
\put(112.65,14){\makebox(0,0){35}}
\put(154.38,14){\makebox(0,0){43}}
\put(190.89,14){\makebox(0,0){50}}
% The three polylines below use the coordinates in traces.tex.
{\color{ink}\put(0,0){\pdfliteral{q 1.146 w 23.980 52.760 m 29.196 45.230 l 34.412 40.237 l 39.628 31.935 l 44.844 20.826 l 50.060 30.778 l 55.276 30.034 l 60.492 36.092 l 65.708 47.023 l S Q}}}%
{\color{sea}\put(0,0){\pdfliteral{q 1.146 w 65.708 47.023 m 70.924 37.563 l 76.140 40.499 l 81.356 38.935 l 86.572 35.196 l 91.788 38.288 l 97.004 37.241 l 102.220 37.171 l 107.436 37.183 l 112.652 37.185 l 117.868 37.185 l 123.084 37.185 l 128.300 37.185 l 133.516 37.185 l 138.732 37.185 l 143.948 37.185 l 149.164 37.185 l 154.380 37.185 l 159.596 37.185 l 164.812 37.185 l 170.028 37.185 l 175.244 37.185 l 180.460 37.185 l 185.676 37.185 l 190.892 37.185 l S Q}}}%
{\color{rust}\put(0,0){\pdfliteral{q 1.146 w 65.708 47.023 m 70.924 64.353 l 76.140 49.077 l 81.356 54.328 l 86.572 53.077 l 91.788 54.214 l 97.004 53.833 l 102.220 53.808 l 107.436 53.812 l 112.652 53.813 l 117.868 53.813 l 123.084 53.813 l 128.300 53.813 l 133.516 53.813 l 138.732 53.813 l 143.948 53.813 l 149.164 53.813 l 154.380 53.813 l 159.596 53.813 l 164.812 53.813 l 170.028 53.813 l 175.244 53.813 l 180.460 53.813 l 185.676 53.813 l 190.892 53.813 l S Q}}}%
\put(104.2,61){\makebox(0,0)[l]{\color{rust}Observe at 28}}
\put(104.2,29.6){\makebox(0,0)[l]{\color{sea}Observe at 27}}
\put(107.44,5.1){\makebox(0,0){Solver step}}
\end{picture}\endgroup%
\fi
\end{minipage}

\paragraph{Joint choice.}
Reuse at 12 adds $0.009895$ to every $D$. At 19, the noise gap $0.04307$ times the endpoint in Figure~\ref{fig:future} gives a cost of $0.06447$ or $0.02261$, straddling the fixed cost $0.04123$ at 49. Thus $D$ favors refreshing at 19 on grid 27 and at 49 on grid 28. The latter pair saves $0.018621$ in $D$ but adds $0.065671$ to $U$. The lines cross at $\lambda_\star\simeq0.065671/0.018621\simeq3.5267$. The interval $[0.3504,0.6620]$ for the deployed Wan plan (Table~\ref{tab:calibration}) lies entirely below it.

\paragraph{Interaction.}
Write $D_{g,a}$ for guidance cost on grid $g$ with refresh $a$. Since $U$ is fixed within each grid, the early refresh reduces \eqref{eq:line} by $\lambda(D_{g,49}-D_{g,19})$. The difference across grids is proportional to
\[
 (D_{27,49}-D_{27,19})-(D_{28,49}-D_{28,19})
 =.02323907-(-.01862124)=.04186031.
\]
This contrast rules out an additive grid cost plus a refresh cost. In generated videos, each schedule follows its own trajectory. Early refresh improves both grids. Its mean LPIPS gain falls by $0.001682$ (simultaneous 95\% interval $[0.000825,0.002907]$), or $8.9\%$ of the gain on grid 27 (Table~\ref{tab:interactions}).

\paragraph{Exhaustive check.}
After ten full observations, either grid admits $\binom{11}{2}=55$ refresh allocations. The same minimizers remain unique. On grid 27, reusing at 19 costs at least $0.074366$ in $D$. On grid 28, refreshing at 19 costs at least $0.042668$ (reuse at 12 and 28). Any deterministic choice based on the common history at 19 therefore incurs worst-case excess $D$ of at least $\min(0.023239,0.010162)=0.010162$ even with optimal later refreshes.

\paragraph{Trading a refresh for an observation.}
On another Wan grid at 40 calls, replacing $\f,\e$ with two $\cc$ raises the reuse count from ten to twelve. $U$ falls from 0.250 to 0.182 and $D$ rises from 0.548 to 0.691. The lines cross at $\lambda\simeq0.475$.

\paragraph{Cumulative exposure.}
The local rule (Table~\ref{tab:decisions}) raises $D$ on 36 of 55 mixed grids across the Wan and Klein envelopes. With 12 reuses on Wan, $D$ rises from 0.691 to 1.437. Summing all exposures with unsigned columns $|B_{:i}|$ recovers the minimum signed cost on all 55 grids.

\subsection{Proof of Theorem~\ref{th:dp} and computation}
For a physical increment $\ell$ with $p_{i-1}\le\ell<p_i$, column $\ell$ of $PX$ switches from zero to one at observation $i$. Hence $(BPX)_{:\ell}=S_i$. For increments after the last read take $p_m=n$ and $S_m=0$. Subtracting $(HX)_{:\ell}$ and grouping by $i$ gives $U$. Theorem~\ref{th:run} gives $D$ by summing $B_{:j}=S_j-S_{j+1}$ up to the next full read.

\paragraph{A finite transition for any history length.}
Let $w_{tk}$ multiply observation $k$ at forecast $t$. Put $z^{(i)}=W\one_{\{k\ge i\}}$, so $S_i=Hz^{(i)}$. This sequence is zero before $p_i$ and one at every observation from $p_i$ onward. For a forecast in $(p_{i+j},p_{i+j+1})$ with $j\ge0$,
\[
 z^{(i)}_t=\begin{cases}
 \sum_{k=i}^{i+j}w_{tk},&0\le j<r-1,\\
 1,& j\ge r-1 .
 \end{cases}
\]
The first mixed gap can read back to $p_{i-r+1}$. The last ends at $p_{i+r-1}$. The second case follows from constant preservation, even for signed weights. Pad missing right endpoints with $n$ and stop at $t=n-1$. Consecutive full startup steps have no forecasts, so early transitions use only available anchors.

\paragraph{Optimal substructure.}
At $i$, append $p_{i+r-1}$ to $p_{i-r+1:i+r-2}$ and drop the oldest time. This arc determines $u_i,d_i,S_i$ and the legality of the new gap whenever legality uses its last $r$ anchors and its endpoint. A prefix can depend on later actions only through the next full response for its unfinished run. Two suffixes with the same overlap, call count and response therefore admit the same prefixes with equal incremental costs. A full action supplies $S_i$ to the prefix. A conditional action adds $\lambda d_i\norm{S_i-\rho'}_1$ and passes on $\rho'$. Induction from $(u_m,0)$ proves the recurrence. Start by enumerating compatible windows across the fixed prefix, including all unsettled prefix terms. Padding costs no calls.

\paragraph{Complexity.}
For maximum gap $l$, there are $N=O(nl^{2r-3})$ windows and $E_g=O(nl^{2r-2})$ arcs. A label can store its first full arc, giving at most $R\le E_g+1$ labels including the sentinel. With $q$ solver boundaries, dense response precomputation costs $O(qnE_g)$. Caching each child's minimum gives $O(bE_g R q)$ time and $O(bNR+qE_g)$ working storage per solve. Optional pairwise distances take $O(E_g^2)$ space. We use double precision, a crossing tolerance of $10^{-11}$ and direct matrix checks.

\subsection{Optimality gaps for omitted schedules}
Let $L_A$ denote the minimum of $R_\pi$ over any nonempty retained set $A\subseteq\Omega_b$. Write $\mathcal X_A$ for its positive breakpoints. The following identity also permits testing an arbitrary set of proposals, including a fixed grid of scales.

\begin{proposition}[Exact loss of a finite subset]\label{pr:gap}
If $A$ contains a minimum-slope line, then
\[
 \sup_{\lambda\ge0}\{L_A(\lambda)-L_{\Omega_b}(\lambda)\}
 =\max_{x\in\{0\}\cup\mathcal X_A}\{L_A(x)-L_{\Omega_b}(x)\}.
\]
Otherwise the supremum is infinite. In particular, for a minimum-intercept plan $a$ with positive slope and the best pure plan $p$, the two-plan loss is $U_p-L_{\Omega_b}((U_p-U_a)/D_a)$.
\end{proposition}
\begin{proof}
On any bounded active segment the gap is convex as the pointwise maximum of affine functions \citep[Sec.~3.2.3]{boyd}. Its maximum occurs at an endpoint. On the last ray each difference has nonpositive slope if the retained set contains a minimum-slope line. Otherwise the difference against any omitted minimum-slope line grows without bound. For the two endpoints the gap vanishes at zero and their crossing is the only other candidate.
\end{proof}

\paragraph{Proof of Theorem~\ref{th:certificate}.}
Apply Proposition~\ref{pr:gap} to the retained lines. The pure endpoint has minimum slope zero, establishing the uniform tolerance result. If an endpoint is not known to minimize the intercept, its gap must also be checked. For an approximate scalar solver, a valid lower bound on the true minimum at each queried weight is needed to certify the gap.

For Algorithm~\ref{alg:planner}, if $D_a=D_p$, both endpoints minimize $U$ and $D$. One line covers every scale. Otherwise $D_a>D_p$, and each active pair brackets a range with a known minimizer at each outer end. At their crossing either the minimum equals their common value, certifying both pieces by the preceding argument, or an exact minimizer lies strictly below both. In the latter case its slope lies strictly between the current slopes. Choosing the smallest minimizing slope at a tie selects a line active immediately to the right. Thus queued pairs always have distinct slopes. The two resulting subproblems inherit certified outer ends. There are $K-2$ strict insertions and $K-1$ final crossing checks. Including the first two solves gives $2K-1$. One representative per active segment preserves the minimum value at every scale, including ties. Unsupported Pareto points lie above this envelope. \hfill$\square$

\subsection{Closed-loop feedback}\label{app:feedback}
Global error analysis tracks how local perturbations enter later evaluations \citep{hairer}. In JOEP, a displaced query can change both the observed field and the cached correction. We trace these two paths through the observation times.

\begin{proposition}[Finite propagation of feedback]\label{pr:feedback}
Extend $H,B,C$ to all arrival rows $0,\ldots,n$, including the zero row at the initial state. Assume \eqref{eq:increments} along the full trajectory. Suppose that for each observation $i$ the field changes satisfy
\[
 \norm{e_{v,i}}\le\gamma_v\norm{x_{p_i}^\pi-x_{p_i}^\star},\qquad
 \norm{e_{g,i}}\le\gamma_g\norm{x_{p_i}^\pi-x_{p_i}^\star}
\]
for finite nonnegative sensitivities. Use the same sensitivities across the schedules under comparison. With absolute values taken entrywise, set
\[
 Z_q=\big(a_q(BP-H),a_q(CP)\big),\qquad F=\gamma_v|B|+\gamma_g|C|.
\]
Subscripts on matrices select arrival rows. Then the sum of boundary errors obeys
\begin{equation}\label{eq:closed-bound}
 \sum_{q\in\Q}\norm{x_q^\pi-x_q^\star}\le L(u_\gamma+\lambda d_\gamma),\qquad
 (u_\gamma,d_\gamma)=\one^\top\!\left[Z_\Q+F_\Q(I-F_{\obs})^{-1}Z_{\obs}\right].
\end{equation}
The inverse exists for all such sensitivities. Both coefficients dominate their direct counterparts $U,D$.
\end{proposition}

\begin{proof}
Write $y_q=\norm{x_q^\pi-x_q^\star}$, $w=(1,\lambda)^\top$. From \eqref{eq:all-rows} and the row bound in Proposition~\ref{pr:direct},
\begin{align}
 y_q &\le LZ_qw+\sum_i\big(|B_{qi}|\norm{e_{v,i}}+|C_{qi}|\norm{e_{g,i}}\big)\nonumber\\
 &\le LZ_qw+\sum_i F_{qi}y_{p_i} . \label{eq:feedback-rec}
\end{align}
Every observation arrival is included because we score all updates and append the initial state with zero displacement. The state before a full refresh can therefore carry errors from earlier predictions.

\emph{Causality.} For $q\le p_i$, a nonzero $W_{ti}$ requires $t\ge p_i$ while a nonzero $H_{qt}$ requires $t<q$. Hence $B_{qi}=0$. In $(BT)_{qi}=\sum_j B_{qj}T_{ji}$, a nonzero $T_{ji}$ requires $p_j\ge p_i$. The same zero pattern follows for $BT$ and thus $C$. In particular $\mathsf{J}=F_{\obs}$ is strictly lower triangular. Its diagonal is zero because $x_{p_i}$ is the input to observation $i$.

\emph{Closing the recursion.} Restrict \eqref{eq:feedback-rec} to the observation rows. All inequalities below are componentwise. Since $\mathsf{J}\ge0$, repeated substitution preserves their direction and gives, for any positive integer $j$,
\[
 y_{\obs}\le L\sum_{r=0}^{j-1}\mathsf{J}^r Z_{\obs}w+\mathsf{J}^j y_{\obs}.
\]
There are $m$ observations, so $\mathsf{J}^m=0$. The sum through $m-1$ is the nonnegative inverse of $I-\mathsf{J}$. Substitute at $j=m$ into \eqref{eq:feedback-rec} on $\Q$ and sum the rows to get \eqref{eq:closed-bound}. The term $\one^\top Z_\Q$ equals $(U,D)$, and every additional term is nonnegative.
\end{proof}

\paragraph{Interpreting the powers.}
For an arrival $q$ and $r\ge1$, the contribution with $r$ feedback evaluations has coefficient
\begin{equation}
 (F \mathsf{J}^{r-1} Z_{\obs})_q
 =\sum_{i_1<\cdots<i_r:\,p_{i_r}<q}
 F_{q i_r}\left(\prod_{h=1}^{r-1}F_{p_{i_{h+1}},i_h}\right) Z_{p_{i_1}} .
\end{equation}
A direct error at $p_{i_1}$ changes the field there. Its return propagates to $p_{i_2}$, and so on until the final arrival. Each edge already includes the predictions consuming that observation. The power counts new field evaluations along the chain, irrespective of the number of intervening solver steps. Strict time ordering bounds the length of every feedback chain, including chains with amplifying links.

\paragraph{Evaluating the bound.}
Forward substitution computes $Y_i=Z_{p_i}+\sum_{j<i}F_{p_i j}Y_j$ in chronological order. The two columns of $Y$ propagate the forecast and guidance budgets independently. The cost after constructing the response is $O(m^2+|\Q|m)$ time and $O(m)$ extra storage. A pure schedule has $C=0$, so its second column stays zero and its cost remains horizontal. In a mixed schedule, changing refresh placement can alter the forecast coefficient $u_\gamma$ through the feedback operator $F$.

\subsection{Separating current and historical use}\label{app:uses}
Every deployed observation enters both the solver and the prediction history. To isolate the two paths in \eqref{eq:column}, we switch these uses independently and measure their interaction in generated samples.

\begin{table}[!ht]
\caption{\textbf{History reverses the preferred update.} Compare Neither with Update, then History with Both. Mean LPIPS to full sampling ($\downarrow$) on eight paired inputs per intervention.}
\label{tab:mechanism}
\centering\small
\begin{tabular}{@{}lrrrr@{}}
\toprule
Model & Neither & Update & History & Both\\
\midrule
Wan & .09812 & .10196 & .07451 & \best{.04134}\\
Klein & .12888 & .09106 & \best{.07472} & .09956\\
\bottomrule
\end{tabular}
\end{table}

\paragraph{One observation, two uses.}
At step 9 of a 14-step Wan run, all four arms compute the conditional branch. We independently switch the submitted value and the history entry between the new observation and the prediction it replaces, preserving the history timestamp. Without the new history entry, submitting the observation \emph{increases} mean LPIPS by .00384. With the entry, it \emph{decreases} LPIPS by .03317 (Table~\ref{tab:mechanism}). The preference reverses on six of eight requests. The paired mean interaction is .03701 with 95\% bootstrap interval $[.02860,.04421]$.

\paragraph{Feedback at the next evaluation.}
With the current submission fixed, the first affected forecast starts from the same latent and a different observation history. In a traced Wan trajectory, the history change multiplied by its forecast coefficient reconstructs a velocity change of 1.408 RMS at step 11 to within .00435 RMS. Propagating it through the solver predicts the next query displacement of .30508 RMS to within .00094. At that displaced input the denoiser itself changes its return by .62468 RMS. The first displacement is accessible from the solver coefficients. The subsequent response requires knowledge of the field.

\paragraph{Fresh guidance can interact in the opposite direction.}
On Klein all four conditions include two extra unconditional evaluations. Using the fresh guidance for the current update helps by .03782 under stale history and hurts by .02484 under refreshed history. The two interventions reveal interactions for both conditional predictions and guidance corrections.

\begin{proposition}[Cost of separability]\label{pr:add}
Let $J_{ij}$ be the four mean losses, with $i,j\in\{0,1\}$ switching current and historical use. Write $I=J_{10}+J_{01}-J_{11}-J_{00}$. For $\mathcal A=\{a+bi+cj\}$,
\begin{equation}
 \inf_{\widetilde J\in\mathcal A}\norm{J-\widetilde J}_\infty=|I|/4 .
\end{equation}
If the two update gains $J_{0j}-J_{1j}$ have opposite signs, the least worst-case regret of a fixed deterministic update choice equals the smaller absolute gain.
\end{proposition}
Any additive fit therefore misses at least one mean by .00925 on Wan and .01566 on Klein. When the preferred update reverses, either fixed choice incurs positive regret in one history condition.
\begin{proof}[Proof of Proposition~\ref{pr:add}]
For a two-by-two array $Y$, write $\mathcal I(Y)=Y_{10}+Y_{01}-Y_{11}-Y_{00}$. The kernel of $\mathcal I$ consists exactly of additive tables. Indeed, choose $a=Y_{00}$, $b=Y_{10}-a$ and $c=Y_{01}-a$. The fourth equation holds precisely when $\mathcal I(Y)=0$. For any additive fit the residual $R$ therefore satisfies $|I|=|\mathcal I(R)|\le4\norm R_\infty$. Conversely take $(R_{00},R_{10},R_{01},R_{11})=(-I,I,I,-I)/4$. Then $J-R$ is additive and attains the lower bound. For the decision claim, put $g_j=J_{0j}-J_{1j}$. Always choosing zero incurs maximum regret $\max_j(g_j)_+$ and always choosing one incurs $\max_j(-g_j)_+$. When the signs differ, taking the smaller gives $\min_j |g_j|$.
\end{proof}

Table~\ref{tab:exchange} illustrates how the benefit of refreshing guidance changes with observation timing. In Table~\ref{tab:mechanism}, changing how a value is reused reverses the preferred action itself.

\section{Implementation details}\label{app:implementation}
\paragraph{Extrapolator.}
For three observed noise levels $a>\beta>c$ and a target level $\xi<c$, define $r=(\xi-c)/(c-\beta)$. The O2 weights, in order from oldest to newest, are
\[
 w_1=\frac{(\xi-c)^2}{2(c-\beta)(\beta-a)},\qquad
 w_3=1+r+\frac{r^2}{2},\qquad w_2=1-w_1-w_3.
\]
The O2 stencil preserves constants exactly and generally incurs approximation error on quadratics at nonuniform spacings. To limit amplification, compute the sum of absolute weights for reference anchors at offsets $(3,2,1)$ and, when available, $(5,4,2)$ before each prediction. The local limit is the larger reference sum, capped at 16. The prefix feasibility check and both planners use this test.

\paragraph{Choosing the common prefix.}
Try lengths of the initial full prefix in descending order down to three. For the remaining suffix, the state consists of step $t$, the remaining full count and the three latest observation indices. A full observation decrements the count, advances the history and has zero stage cost. A prediction leaves both unchanged and costs $(\sigma_t-\sigma_{p_{\rm last}})^2$ when the history and maximum run length permit it. A feasible completion spends all remaining calls. We memoize suffix costs, break ties lexicographically and retain the longest feasible prefix. Each planner then optimizes the entire legal suffix from this common starting point.

\paragraph{Sampling configurations.}
We use BF16 on NVIDIA RTX 6000D GPUs. Wan generates 81 frames at $832\times480$ with UniPC and guidance scale 5. Klein uses Euler with scale 4. Both use 50 steps and serial guidance. SANA uses 20 steps and batches the two guidance branches. Both image benchmarks use $1024^2$ outputs. We count a full observation as two branches even when evaluated together and measure latency separately.
 
\paragraph{Matched temporal planning.}
Let $l_t$ and $f_t$ denote the latest observed and fully refreshed steps through $t$. Set $A=\sum_t(\sigma_{l_t}-\sigma_t)^2$ and $A_F=\sum_t(\sigma_{f_t}-\sigma_t)^2$. Age minimizes $A_F$ at JOEP's observation times. Temporal optimizes $A+\mu(A_F-A)$ over the same feasible schedules as JOEP. Here $\mu$ weights guidance age. The slope is nonnegative and the best pure plan minimizes $A$. We sum each gap before adding the next observation. A suffix needs only the last refresh time, three observation times and remaining budget. Both planners use the same envelope search and calibration.

\paragraph{Selection.}
We reuse four calibration inputs across budgets. A mixed plan must improve on the pure plan by at least 5\% and .002 mean LPIPS, win on at least three inputs and retain a positive mean gain after removing the largest gain. The paired 95\% bootstrap interval must lie above zero. We allow declines of at most .1 dB PSNR, .005 SSIM, .005 CLIP and .05 ImageReward on images or an increase of .03 in video motion error. Median latency ratios in two fixed pairs must both lie in $[.98,1.02]$ or both be at most one. We break mean LPIPS ties lexicographically and stop after two initial losses.

\paragraph{Paired comparisons.}
We bootstrap prompts and their initial noise jointly with 20,000 resamples. Each video contributes one observation. We report marginal 95\% intervals for mean paired LPIPS differences unless noted otherwise. Relative reductions divide this difference by the control mean. At 50 and 58 calls we compare JOEP with Temporal on 40 of the 100 Wan benchmark videos (Table~\ref{tab:abl}) and on 40 independent videos (Tables~\ref{tab:timing}--\ref{tab:interactions}). The latter also isolate the refresh interaction in Table~\ref{tab:exchange}. A third, disjoint set of 40 videos isolates allocation at 40 calls (Tables~\ref{tab:fixed} and~\ref{tab:abl}).

\paragraph{Inputs and metrics.}
Speedup divides mean full-sampling time by mean method time, including decoding and excluding evaluation metrics. Each comparison fixes the model, prompt and initial noise. We use eight VBench categories \citep{vbench} for Wan, COCO train2017 captions for Klein and val2017 captions for SANA and Qwen-Image \citep{coco}. We average video LPIPS and SSIM \citep{ssim} over all frames, compute PSNR from mean squared RGB error and measure CLIP every fourth frame. Motion error is the root mean square deviation in frame increments divided by the reference increment RMS. ImageReward estimates human preference.

\paragraph{Adapters.}
At 50 calls, MagCache uses a separately calibrated profile, thresholds .10 on Wan and .12 on Klein, and a two-step skip limit. The other settings appear with their measured latency. On Wan, Klein and SANA, DPCache uses two calibration prompts per model to estimate skip costs at the last transformer block of the conditional stream. We use the authors' cost merging, optimization and second-order feature prediction with separate feature histories for the two streams. The output head, guidance and solver run at every step. We compare end-to-end deployment latency and report method-specific calibration procedures separately. We use Cache-DiT \citep{cachedit} for DBCache with and without TaylorSeer calibration. TaylorSeer Lite runs separately.

\section{Measurement scope}
For each prompt and initial noise, every schedule generates its own trajectory with the native solver.
\subsection{Candidate set size and calibration}
\begin{table}[ht]
\centering\small
\caption{Exact size of the admissible domain and numerical coverage of the structural lower envelope. The two planners have identical feasible sets. The scale grid uses the same number of weighted solves as the adaptive propagation search. Its last column gives the largest excess of its envelope over the full propagation envelope in structural cost units.}
\label{tab:coverage}
\begin{tabular}{@{}lrrr rrr rr@{}}
\toprule
Model & Calls & Prefix & Legal schedules & Temporal & JOEP & Solves & Grid hits & Max. gap\\
\midrule
Wan & 58 & 22 & 10,433,894 & 11 & 8 & 15 & 5 & 0.01546\\
Wan & 50 & 16 & 1,866,292,577 & 13 & 8 & 15 & 6 & 0.00626\\
Wan & 40 & 10 & 32,134,898,050 & 15 & 13 & 25 & 9 & 0.00214\\
Klein & 58 & 22 & 5,173,328 & 10 & 8 & 15 & 6 & 0.02071\\
Klein & 50 & 16 & 1,025,984,424 & 11 & 11 & 21 & 10 & 0.00688\\
Klein & 42 & 11 & 15,008,510,709 & 15 & 13 & 25 & 10 & 0.00307\\
\bottomrule
\end{tabular}
\end{table}
We count legal completions recursively by time, remaining budget and the last three observations. The comparison grid includes zero, the minimum-slope endpoint and logarithmically spaced weights from $10^{-3}$ to $10^3$. Grid hits count distinct supported schedules recovered. Proposition~\ref{pr:gap} gives the maximum gap. We replay calibration on the recovered subset using the same screening rule. 

\section{Costs and paired uncertainty}\label{app:costs}
\begin{table}[!ht]
\centering\scriptsize
\caption{Calibration on four prompts per model. Runs exclude the references. Intervals use each objective's scale. LPIPS compares the pure endpoint with the selected plan. CPU reports planning time. Total includes planning, references, candidate generation and scoring, in seconds.}\label{tab:calibration}
\setlength{\tabcolsep}{3pt}
\begin{tabular*}{\linewidth}{@{\extracolsep{\fill}}lrlrrrrrrrrr@{}}
\toprule
Model & Calls & Objective & Plans & Runs & F & C & Interval & Pure & Pick & CPU & Total\\
\midrule
Wan & 58 & JOEP & 8 & 32 & 26 & 6 & $[0.1147,0.2676]$ & 0.07905 & 0.02325 & 0.37 & 5669.2\\
Wan & 58 & Temporal & 11 & 40 & 26 & 6 & $[0.0557,0.2254]$ & 0.06150 & 0.02576 & 0.91 & 6856.6\\
Wan & 50 & JOEP & 8 & 28 & 22 & 6 & $[0.1780,0.2650]$ & 0.06380 & 0.03007 & 1.97 & 4578.5\\
Wan & 50 & Temporal & 13 & 40 & 25 & 0 & $[0.9119,\infty)$ & 0.04458 & 0.04458 & 3.52 & 6156.1\\
Wan & 40 & JOEP & 13 & 40 & 19 & 2 & $[0.3504,0.6620]$ & 0.08189 & 0.05888 & 5.15 & 5098.9\\
Wan & 40 & Temporal & 15 & 44 & 20 & 0 & $[1.2485,\infty)$ & 0.08458 & 0.08458 & 7.49 & 5518.5\\
\midrule
Klein & 58 & JOEP & 8 & 24 & 28 & 2 & $[0.7591,5.7472]$ & 0.03673 & 0.02789 & 0.17 & 511.0\\
Klein & 58 & Temporal & 10 & 32 & 28 & 2 & $[2.1641,10.0760]$ & 0.03673 & 0.02789 & 0.92 & 645.4\\
Klein & 50 & JOEP & 11 & 30 & 25 & 0 & $[5.9582,\infty)$ & 0.03507 & 0.03507 & 1.13 & 547.6\\
Klein & 50 & Temporal & 11 & 26 & 25 & 0 & $[5.8355,\infty)$ & 0.03507 & 0.03507 & 2.24 & 490.0\\
Klein & 42 & JOEP & 13 & 30 & 21 & 0 & $[8.1561,\infty)$ & 0.04136 & 0.04136 & 2.01 & 483.0\\
Klein & 42 & Temporal & 15 & 34 & 21 & 0 & $[9.1115,\infty)$ & 0.04136 & 0.04136 & 5.43 & 535.7\\
\bottomrule
\end{tabular*}
\end{table}

\paragraph{Single-scale planning.}
At the fastest budget on each model, calibration against the $\lambda=1$ proposal retains the pure schedule. Searching the envelope reveals a different two-reuse schedule on Wan that wins calibration. Klein retains its pure schedule.
The unit-scale proposals attain calibration LPIPS of 0.09327 on Wan and 0.06821 on Klein.

\begin{table}[!ht]
\centering\scriptsize
\caption{Attribution at fixed branch count. $\#\cc$ gives conditional reads for JOEP and its comparator. JOEP and Ref. give mean LPIPS. Relative gains use the comparator mean. Intervals are for absolute differences. Wan at 40 calls uses held-out videos. Other rows use 40 benchmark inputs per model. Table~\ref{tab:timing} reports independent Wan comparisons at 50 and 58 calls. Dashes denote identical schedules.}\label{tab:abl}
\setlength{\tabcolsep}{3pt}
\begin{tabular*}{\linewidth}{@{\extracolsep{\fill}}lrlrrrrrrr@{}}
\toprule
Model & Calls & Comparator & Pairs & $\#\cc$ & JOEP & Ref. & Gain (\%) & 95\% interval & Wins\\
\midrule
Wan & 40 & Age & 40 & 2/2 & 0.07844 & 0.09425 & +16.8 & $[0.0140,0.0177]$ & 40\\
Wan & 40 & Pure & 40 & 2/0 & 0.07844 & 0.10318 & +24.0 & $[0.0189,0.0305]$ & 38\\
Wan & 40 & Temporal & 40 & 2/0 & 0.07844 & 0.10619 & +26.1 & $[0.0216,0.0339]$ & 39\\
\midrule
Wan & 50 & Pure & 40 & 6/0 & 0.04908 & 0.08900 & +44.9 & $[0.0348,0.0453]$ & 40\\
Wan & 50 & Temporal & 40 & 6/0 & 0.04908 & 0.06449 & +23.9 & $[0.0123,0.0186]$ & 38\\
Wan & 58 & Pure & 40 & 6/0 & 0.03737 & 0.10252 & +63.6 & $[0.0580,0.0727]$ & 40\\
Wan & 58 & Temporal & 40 & 6/6 & 0.03737 & 0.04001 & +6.6 & $[0.0021,0.0033]$ & 39\\
\midrule
Klein & 42 & Pure & 40 & 0/0 & 0.05965 & 0.05965 & +0.0 & $[0.0000,0.0000]$ & --\\
Klein & 42 & Temporal & 40 & 0/0 & 0.05965 & 0.05965 & +0.0 & $[0.0000,0.0000]$ & --\\
Klein & 50 & Pure & 40 & 0/0 & 0.03838 & 0.03838 & +0.0 & $[0.0000,0.0000]$ & --\\
Klein & 50 & Temporal & 40 & 0/0 & 0.03838 & 0.03838 & +0.0 & $[0.0000,0.0000]$ & --\\
Klein & 58 & Pure & 40 & 2/0 & 0.03616 & 0.05016 & +27.9 & $[0.0110,0.0171]$ & 37\\
Klein & 58 & Temporal & 40 & 2/2 & 0.03616 & 0.03616 & +0.0 & $[0.0000,0.0000]$ & --\\
\bottomrule
\end{tabular*}
\end{table}

\begin{table}[!ht]
\centering\scriptsize
\caption{Paired LPIPS reductions on Wan and Klein. Positive estimates favor JOEP. Trim excludes the largest paired gain. MagCache rows here include settings outside the 5\% latency window of Table~\ref{tab:deployment}.}\label{tab:checks}
\setlength{\tabcolsep}{3pt}
\begin{tabular*}{\linewidth}{@{\extracolsep{\fill}}lrlrrrrr@{}}
\toprule
Model & Calls & Against & \% & Gain & 95\% interval & Wins & Trim\\
\midrule
Wan & 58 & MagCache .06/k2 & +54.2 & 0.03986 & $[0.03358,0.04656]$ & 99/100 & 0.03855\\
Wan & 58 & DPCache 58 & +36.7 & 0.01953 & $[0.01335,0.02601]$ & 65/100 & 0.01851\\
Wan & 58 & Short 29 & +91.7 & 0.37322 & $[0.35197,0.39430]$ & 100/100 & 0.37094\\
Wan & 50 & MagCache .10/k2 & +45.3 & 0.03547 & $[0.03077,0.04060]$ & 99/100 & 0.03438\\
Wan & 50 & DPCache 50 & +50.3 & 0.04334 & $[0.03453,0.05272]$ & 82/100 & 0.04162\\
Wan & 50 & Short 25 & +90.1 & 0.39215 & $[0.37118,0.41286]$ & 100/100 & 0.39006\\
Wan & 40 & MagCache .30/k3 & +17.9 & 0.01924 & $[0.01549,0.02302]$ & 87/100 & 0.01862\\
Wan & 40 & DPCache 40 & +10.7 & 0.01060 & $[0.00611,0.01529]$ & 64/100 & 0.00963\\
Wan & 40 & Short 20 & +81.4 & 0.38447 & $[0.36469,0.40394]$ & 100/100 & 0.38250\\
\midrule
Klein & 58 & MagCache .06/k2 & +39.3 & 0.02210 & $[0.01804,0.02646]$ & 164/200 & 0.02152\\
Klein & 58 & DPCache 58 & +58.7 & 0.04842 & $[0.03990,0.05756]$ & 163/200 & 0.04668\\
Klein & 58 & Short 29 & +83.0 & 0.16638 & $[0.15138,0.18187]$ & 199/200 & 0.16446\\
Klein & 50 & MagCache .12/k2 & +55.2 & 0.04599 & $[0.04112,0.05107]$ & 199/200 & 0.04525\\
Klein & 50 & DPCache 50 & +52.9 & 0.04208 & $[0.03448,0.05024]$ & 162/200 & 0.04028\\
Klein & 50 & Short 25 & +82.5 & 0.17627 & $[0.16197,0.19105]$ & 200/200 & 0.17432\\
Klein & 42 & MagCache .24/k3 & +45.7 & 0.05079 & $[0.04559,0.05616]$ & 194/200 & 0.05013\\
Klein & 42 & DPCache 42 & +36.1 & 0.03400 & $[0.02735,0.04109]$ & 158/200 & 0.03252\\
Klein & 42 & Short 21 & +73.0 & 0.16265 & $[0.14905,0.17672]$ & 199/200 & 0.16088\\
\bottomrule
\end{tabular*}
\end{table}

\subsection{Observation timing and refresh allocation}\label{app:allocation}
The local control holds observation times fixed and minimizes the sum of individual reuse costs. The staged control holds the counts of all three actions fixed and minimizes forecast cost first, breaking ties in favor of earlier observations. It then optimizes guidance refreshes for those times. Across the nine operating points in Table~\ref{tab:deployment}, the local and staged controls reproduce JOEP's schedule in five and seven cases, respectively. Table~\ref{tab:decisions} compares the remaining schedules.

\begin{center}
\small
\begin{tabular}{@{}llcrrrrr@{}}
\toprule
& & & \multicolumn{2}{c}{Forecast cost $U$} & \multicolumn{2}{c}{Guidance cost $D$} & LPIPS reduction\\
\cmidrule(lr){4-5}\cmidrule(lr){6-7}
Setting & Control & F/C & Control & JOEP & Control & JOEP & 97.5\% interval\\
\midrule
SANA 20 & Local & 9/2 & 0.2542 & 0.2542 & 0.2337 & 0.1915 & $[0.04424,0.05097]$\\
SANA 18 & Local & 8/2 & 0.3121 & 0.3121 & 0.2337 & 0.2078 & $[0.03716,0.04401]$\\
Wan 50 & Local & 22/6 & 0.2013 & 0.2013 & 0.4210 & 0.2762 & $[0.02190,0.03064]$\\
Wan 58 & Local & 26/6 & 0.1842 & 0.1842 & 0.4736 & 0.3285 & $[0.00906,0.01354]$\\
Wan 40 & Staged & 19/2 & 0.2988 & 0.3031 & 0.0744 & 0.0511 & $[0.03590,0.04639]$\\
Klein 58 & Staged & 28/2 & 0.2481 & 0.2625 & 0.0419 & 0.0226 & $[0.00402,0.00621]$\\
\bottomrule
\end{tabular}
\end{center}

Each interval estimates the mean paired difference in LPIPS (control minus JOEP). We resample complete prompt--noise pairs 20,000 times, with a Bonferroni correction within each pair of comparisons (SANA, Wan with fixed times, and fixed counts). The two SANA budgets share 200 images. Wan at 50 and 58 calls uses the 40 videos in Table~\ref{tab:timing}. Wan at 40 calls uses the separate 40 videos in Table~\ref{tab:fixed}. Klein uses the 40 images in Table~\ref{tab:abl}.

\paragraph{What changes in the staged comparison?}
At 58 calls on Klein, JOEP advances observations from steps 31, 35, 39 and 43 to 30, 34, 38 and 42. Both plans reuse the correction from step 22 at steps 24 and 27. The shift changes the weights on both earlier observations in subsequent forecasts. On Wan at 40 calls, the staged plan reuses guidance at 12 and 19, while JOEP reuses at 12 and 49 and shifts three late observations one step later.

\paragraph{Refresh choices across the search space.}
For Wan at 58, 50 and 40 calls, local pricing raises $D$ on 4/7, 5/7 and 8/12 mixed grids. For Klein at 58, 50 and 42 calls, the corresponding counts are 5/7, 5/10 and 9/12. At 40 calls on Wan, moving a refresh from step 49 to 19 reduces LPIPS by 16.8\% relative to Age (Table~\ref{tab:fixed}). On Klein both temporal and joint planning select full guidance at 50 and 42 calls. At 58 calls the mixed plan improves LPIPS by 27.9\% over the pure plan (37/40 wins).

\clearpage
\section{Wan and Klein baseline configurations}\label{app:public}
Short reduces the native step count. DPCache labels give the branch budget. BudCache uses a residual adapter with the indicated number of full-layer refreshes, selected by development LPIPS from sixteen candidates per configuration. We apply the AlignCache policy with a three-step warmup, and the RA-CFGCache rule with a ten-step warmup and its published table. On images the DBCache variants use Cache-DiT. TS denotes TaylorSeer.
The pooled Klein benchmark combines 24 and 176 images. The ablations use 40 images from the latter group. For the matched comparisons and paired gains, see Tables~\ref{tab:deployment} and~\ref{tab:checks}.
\begin{table}[!ht]
\centering\footnotesize
\caption{Wan, VBench prompts ($n=100$). Rows are ordered by measured speed. Thresholds and skip limits identify distinct settings.}\label{tab:pointswan}
\setlength{\tabcolsep}{3pt}
\begin{tabular*}{\linewidth}{@{\extracolsep{\fill}}lrrrrrrr@{}}
\toprule
Method & Sec. & Speed & LPIPS $\downarrow$ & PSNR $\uparrow$ & SSIM $\uparrow$ & CLIP $\uparrow$ & Motion $\downarrow$\\
\midrule
Full (50) & 229.77 & 1.00 & -- & -- & -- & -- & --\\
AlignCache 0.02 & 145.86 & 1.58 & 0.03002 & 36.77 & 0.9718 & 0.2952 & 0.4373\\
RA-CFGCache 0.20 & 140.20 & 1.64 & 0.04271 & 34.47 & 0.9680 & 0.2955 & 0.4517\\
Short 29 & 138.32 & 1.66 & 0.40689 & 15.69 & 0.5718 & 0.2928 & 1.2813\\
JOEP (Ours) 58 & 137.04 & 1.68 & 0.03368 & 34.27 & 0.9681 & 0.2950 & 0.4576\\
DPCache 58 & 135.44 & 1.70 & 0.05321 & 31.30 & 0.9467 & 0.2951 & 0.5360\\
BudCache 29 & 135.15 & 1.70 & 0.09849 & 27.49 & 0.9019 & 0.2942 & 0.7087\\
MagCache .06/k2 & 130.92 & 1.76 & 0.07353 & 29.29 & 0.9279 & 0.2948 & 0.6158\\
TeaCache 0.075 & 130.51 & 1.76 & 0.14885 & 24.49 & 0.8427 & 0.2943 & 0.8382\\
JOEP (Ours) 50 & 118.55 & 1.94 & 0.04287 & 32.64 & 0.9581 & 0.2950 & 0.5106\\
MagCache .10/k2 & 117.57 & 1.95 & 0.07834 & 29.09 & 0.9252 & 0.2948 & 0.6305\\
DPCache 50 & 117.48 & 1.96 & 0.08620 & 28.33 & 0.9083 & 0.2948 & 0.6703\\
RA-CFGCache 0.25 & 117.33 & 1.96 & 0.06452 & 31.83 & 0.9470 & 0.2951 & 0.5727\\
Short 25 & 116.82 & 1.97 & 0.43501 & 15.19 & 0.5483 & 0.2934 & 1.2941\\
AlignCache 0.0325 & 112.94 & 2.03 & 0.07159 & 29.03 & 0.9252 & 0.2951 & 0.6231\\
BudCache 24 & 112.62 & 2.04 & 0.10832 & 27.15 & 0.8945 & 0.2950 & 0.7527\\
TeaCache .10 & 103.62 & 2.22 & 0.15835 & 24.16 & 0.8354 & 0.2943 & 0.8580\\
MagCache .24/k3 & 99.74 & 2.30 & 0.10059 & 27.69 & 0.9062 & 0.2945 & 0.7007\\
TeaCache 0.12 & 96.79 & 2.37 & 0.17192 & 23.63 & 0.8223 & 0.2941 & 0.8862\\
JOEP (Ours) 40 & 95.94 & 2.39 & 0.08805 & 27.91 & 0.9065 & 0.2946 & 0.7296\\
Short 20 & 95.60 & 2.40 & 0.47252 & 14.52 & 0.5149 & 0.2919 & 1.3242\\
MagCache .30/k3 & 95.25 & 2.41 & 0.10728 & 27.37 & 0.8982 & 0.2946 & 0.7457\\
DPCache 40 & 95.01 & 2.42 & 0.09865 & 27.44 & 0.8950 & 0.2950 & 0.7313\\
BudCache 20 & 94.67 & 2.43 & 0.19153 & 23.14 & 0.8067 & 0.2940 & 0.9283\\
RA-CFGCache 0.35 & 90.15 & 2.55 & 0.10773 & 28.31 & 0.9060 & 0.2955 & 0.7258\\
AlignCache 0.065 & 82.44 & 2.79 & 0.14244 & 24.41 & 0.8497 & 0.2941 & 0.8368\\
\bottomrule
\end{tabular*}
\end{table}

\begin{table}[!ht]
\centering\footnotesize
\caption{Klein, pooled COCO cohorts ($n=200$). Rows are ordered by measured speed. Thresholds and skip limits identify distinct settings.}\label{tab:pointscombined}
\setlength{\tabcolsep}{3pt}
\begin{tabular*}{\linewidth}{@{\extracolsep{\fill}}lrrrrrrr@{}}
\toprule
Method & Sec. & Speed & LPIPS $\downarrow$ & PSNR $\uparrow$ & SSIM $\uparrow$ & CLIP $\uparrow$ & IR $\uparrow$\\
\midrule
Full (50) & 26.96 & 1.00 & -- & -- & -- & -- & --\\
DBCache + TS 0.05 & 17.35 & 1.55 & 0.06004 & 27.57 & 0.9419 & 0.3135 & 0.9696\\
DBCache 0.05 & 17.18 & 1.57 & 0.08538 & 25.79 & 0.9207 & 0.3136 & 0.9556\\
MagCache .06/k2 & 16.88 & 1.60 & 0.05622 & 28.10 & 0.9464 & 0.3132 & 0.9550\\
DPCache 58 & 15.76 & 1.71 & 0.08253 & 25.95 & 0.9202 & 0.3139 & 0.9689\\
JOEP (Ours) 58 & 15.74 & 1.71 & 0.03412 & 31.11 & 0.9673 & 0.3141 & 0.9594\\
Short 29 & 15.73 & 1.71 & 0.20050 & 19.83 & 0.8150 & 0.3135 & 0.9902\\
TeaCache 0.25 & 14.22 & 1.90 & 0.14162 & 22.19 & 0.8660 & 0.3129 & 0.9396\\
TS Lite 2 & 14.16 & 1.90 & 0.10505 & 24.28 & 0.8995 & 0.3140 & 0.9678\\
DBCache + TS 0.08 & 13.84 & 1.95 & 0.10419 & 24.00 & 0.9001 & 0.3133 & 0.9718\\
TeaCache .30 & 13.74 & 1.96 & 0.16872 & 20.88 & 0.8410 & 0.3136 & 0.9431\\
MagCache .12/k2 & 13.67 & 1.97 & 0.08339 & 25.44 & 0.9197 & 0.3133 & 0.9545\\
DPCache 50 & 13.64 & 1.98 & 0.07948 & 26.07 & 0.9236 & 0.3140 & 0.9655\\
Short 25 & 13.61 & 1.98 & 0.21367 & 19.39 & 0.8047 & 0.3132 & 0.9748\\
JOEP (Ours) 50 & 13.60 & 1.98 & 0.03740 & 30.62 & 0.9635 & 0.3141 & 0.9666\\
DBCache 0.08 & 13.54 & 1.99 & 0.16187 & 21.83 & 0.8515 & 0.3136 & 0.9261\\
MagCache .24/k3 & 11.54 & 2.34 & 0.11106 & 23.88 & 0.8931 & 0.3135 & 0.9504\\
DPCache 42 & 11.50 & 2.34 & 0.09427 & 25.25 & 0.9089 & 0.3139 & 0.9680\\
DBCache + TS 0.24 & 11.48 & 2.35 & 0.12390 & 22.81 & 0.8826 & 0.3137 & 0.9553\\
DBCache 0.24 & 11.48 & 2.35 & 0.15419 & 21.99 & 0.8551 & 0.3134 & 0.9144\\
Short 21 & 11.47 & 2.35 & 0.22292 & 19.26 & 0.7980 & 0.3133 & 0.9758\\
JOEP (Ours) 42 & 11.46 & 2.35 & 0.06027 & 27.42 & 0.9398 & 0.3145 & 0.9708\\
TS Lite 3 & 10.43 & 2.59 & 0.14664 & 21.85 & 0.8606 & 0.3131 & 0.9677\\
TeaCache 0.40 & 10.00 & 2.70 & 0.20796 & 19.52 & 0.8098 & 0.3125 & 0.9018\\
\bottomrule
\end{tabular*}
\end{table}

\begin{table}[!ht]
\centering\footnotesize
\caption{Klein, additional COCO cohort ($n=176$). Rows are ordered by measured speed. Thresholds and skip limits identify distinct settings.}\label{tab:pointsklein}
\setlength{\tabcolsep}{3pt}
\begin{tabular*}{\linewidth}{@{\extracolsep{\fill}}lrrrrrrr@{}}
\toprule
Method & Sec. & Speed & LPIPS $\downarrow$ & PSNR $\uparrow$ & SSIM $\uparrow$ & CLIP $\uparrow$ & IR $\uparrow$\\
\midrule
Full (50) & 26.96 & 1.00 & -- & -- & -- & -- & --\\
DBCache + TS 0.05 & 17.36 & 1.55 & 0.06066 & 27.52 & 0.9413 & 0.3126 & 0.9590\\
DBCache 0.05 & 17.19 & 1.57 & 0.08577 & 25.81 & 0.9201 & 0.3126 & 0.9458\\
MagCache .06/k2 & 16.88 & 1.60 & 0.05594 & 28.09 & 0.9464 & 0.3122 & 0.9473\\
DPCache 58 & 15.76 & 1.71 & 0.08374 & 25.79 & 0.9191 & 0.3131 & 0.9708\\
JOEP (Ours) 58 & 15.74 & 1.71 & 0.03453 & 31.11 & 0.9672 & 0.3131 & 0.9510\\
Short 29 & 15.73 & 1.71 & 0.19745 & 19.87 & 0.8166 & 0.3125 & 0.9779\\
TeaCache 0.25 & 14.22 & 1.90 & 0.14176 & 22.14 & 0.8656 & 0.3122 & 0.9324\\
TS Lite 2 & 14.16 & 1.90 & 0.10246 & 24.42 & 0.9012 & 0.3131 & 0.9632\\
DBCache + TS 0.08 & 13.85 & 1.95 & 0.10402 & 24.06 & 0.9001 & 0.3124 & 0.9582\\
TeaCache .30 & 13.74 & 1.96 & 0.16865 & 20.88 & 0.8408 & 0.3127 & 0.9346\\
MagCache .12/k2 & 13.67 & 1.97 & 0.08267 & 25.48 & 0.9202 & 0.3123 & 0.9469\\
DPCache 50 & 13.64 & 1.98 & 0.08017 & 26.01 & 0.9232 & 0.3130 & 0.9582\\
Short 25 & 13.61 & 1.98 & 0.21077 & 19.45 & 0.8061 & 0.3124 & 0.9665\\
JOEP (Ours) 50 & 13.60 & 1.98 & 0.03803 & 30.55 & 0.9631 & 0.3131 & 0.9584\\
DBCache 0.08 & 13.55 & 1.99 & 0.16189 & 21.84 & 0.8507 & 0.3126 & 0.9187\\
MagCache .24/k3 & 11.54 & 2.34 & 0.11038 & 23.93 & 0.8935 & 0.3124 & 0.9395\\
DPCache 42 & 11.50 & 2.34 & 0.09489 & 25.21 & 0.9084 & 0.3131 & 0.9605\\
DBCache + TS 0.24 & 11.47 & 2.35 & 0.12537 & 22.76 & 0.8813 & 0.3128 & 0.9454\\
DBCache 0.24 & 11.47 & 2.35 & 0.15392 & 22.04 & 0.8550 & 0.3126 & 0.9078\\
Short 21 & 11.47 & 2.35 & 0.21946 & 19.34 & 0.8002 & 0.3125 & 0.9689\\
JOEP (Ours) 42 & 11.46 & 2.35 & 0.06025 & 27.42 & 0.9400 & 0.3136 & 0.9671\\
TS Lite 3 & 10.43 & 2.59 & 0.14420 & 21.99 & 0.8624 & 0.3121 & 0.9549\\
TeaCache 0.40 & 10.00 & 2.70 & 0.20819 & 19.49 & 0.8092 & 0.3116 & 0.8994\\
\bottomrule
\end{tabular*}
\end{table}

\begin{table}[!ht]
\centering\footnotesize
\caption{Klein, initial COCO cohort ($n=24$). Rows are ordered by measured speed. Thresholds and skip limits identify distinct settings.}\label{tab:pointsprior}
\setlength{\tabcolsep}{3pt}
\begin{tabular*}{\linewidth}{@{\extracolsep{\fill}}lrrrrrrr@{}}
\toprule
Method & Sec. & Speed & LPIPS $\downarrow$ & PSNR $\uparrow$ & SSIM $\uparrow$ & CLIP $\uparrow$ & IR $\uparrow$\\
\midrule
Full (50) & 26.97 & 1.00 & -- & -- & -- & -- & --\\
DBCache + TS 0.05 & 17.23 & 1.56 & 0.05548 & 27.97 & 0.9467 & 0.3206 & 1.0479\\
DBCache 0.05 & 17.12 & 1.57 & 0.08254 & 25.61 & 0.9247 & 0.3207 & 1.0282\\
MagCache .06/k2 & 16.88 & 1.60 & 0.05826 & 28.17 & 0.9461 & 0.3207 & 1.0110\\
DPCache 58 & 15.77 & 1.71 & 0.07366 & 27.06 & 0.9284 & 0.3195 & 0.9550\\
JOEP (Ours) 58 & 15.76 & 1.71 & 0.03108 & 31.12 & 0.9680 & 0.3217 & 1.0212\\
Short 29 & 15.74 & 1.71 & 0.22282 & 19.49 & 0.8028 & 0.3208 & 1.0807\\
TeaCache 0.25 & 14.23 & 1.90 & 0.14065 & 22.50 & 0.8685 & 0.3185 & 0.9925\\
TS Lite 2 & 14.16 & 1.90 & 0.12404 & 23.20 & 0.8876 & 0.3206 & 1.0020\\
DBCache + TS 0.08 & 13.77 & 1.96 & 0.10539 & 23.58 & 0.9000 & 0.3200 & 1.0711\\
TeaCache .30 & 13.69 & 1.97 & 0.16925 & 20.85 & 0.8425 & 0.3202 & 1.0056\\
MagCache .12/k2 & 13.68 & 1.97 & 0.08868 & 25.17 & 0.9163 & 0.3206 & 1.0102\\
DPCache 50 & 13.64 & 1.98 & 0.07444 & 26.54 & 0.9266 & 0.3210 & 1.0189\\
JOEP (Ours) 50 & 13.62 & 1.98 & 0.03278 & 31.09 & 0.9662 & 0.3214 & 1.0268\\
Short 25 & 13.61 & 1.98 & 0.23494 & 18.90 & 0.7943 & 0.3196 & 1.0356\\
DBCache 0.08 & 13.50 & 2.00 & 0.16169 & 21.75 & 0.8573 & 0.3207 & 0.9804\\
MagCache .24/k3 & 11.54 & 2.34 & 0.11605 & 23.52 & 0.8902 & 0.3213 & 1.0301\\
DPCache 42 & 11.51 & 2.34 & 0.08967 & 25.56 & 0.9124 & 0.3202 & 1.0230\\
DBCache + TS 0.24 & 11.49 & 2.35 & 0.11309 & 23.17 & 0.8924 & 0.3201 & 1.0284\\
DBCache 0.24 & 11.49 & 2.35 & 0.15619 & 21.63 & 0.8562 & 0.3199 & 0.9632\\
Short 21 & 11.48 & 2.35 & 0.24827 & 18.72 & 0.7816 & 0.3197 & 1.0261\\
JOEP (Ours) 42 & 11.47 & 2.35 & 0.06045 & 27.41 & 0.9383 & 0.3209 & 0.9975\\
TS Lite 3 & 10.43 & 2.59 & 0.16451 & 20.83 & 0.8479 & 0.3205 & 1.0615\\
TeaCache 0.40 & 10.00 & 2.70 & 0.20629 & 19.79 & 0.8147 & 0.3192 & 0.9191\\
\bottomrule
\end{tabular*}
\end{table}

\clearpage
\section{Sensitivity to the solver response}\label{app:solver}
Substituting Euler's $H_{qt}=-\Delta_t\one\{q>t\}$ on Wan's grid preserves the reversal of the guidance bound in Appendix~\ref{app:exchange}. The reduction in guidance cost from refreshing at 19 instead of 49 changes from $+0.03773$ to $-0.00527$ when we delay the observation by one step.

\begin{table}[!ht]
\centering\small
\caption{\textbf{Planner sensitivity on Wan.} We count schedules on each envelope, their overlap and whether the calibrated UniPC schedule also appears on the Euler envelope.}\label{tab:solver}
\begin{tabular}{@{}rrrrc@{}}
\toprule
Calls & UniPC & Euler & Shared & Selected plan retained\\
\midrule
40 & 13 & 12 & 5 & Yes\\
50 & 8 & 9 & 4 & No\\
58 & 8 & 9 & 6 & Yes\\
\bottomrule
\end{tabular}
\end{table}

At fixed observation times, Euler changes three of 26 mixed allocations, one per budget. At 50 calls the selected UniPC plan lies at least 0.00142 above the Euler envelope across all scales. At 40 calls both envelopes yield the same plan after UniPC calibration. Appendix~\ref{app:execution} also varies the sampler.

\section{Matched generations}\label{app:matched}
\begin{figure}[!ht]\centering\small\sffamily
\newcommand{\eximg}[1]{\includegraphics[width=.194\linewidth]{panels/#1.jpg}}
\newcommand{\exrow}[1]{\eximg{#1-full}&\eximg{#1-ours}&\eximg{#1-mag}&\eximg{#1-dp}&\eximg{#1-tea}}
\begin{tabular}{@{}c@{\hskip.006\linewidth}c@{\hskip.006\linewidth}c@{\hskip.006\linewidth}c@{\hskip.006\linewidth}c@{}}
Full50 & \textcolor{sea}{\bfseries JOEP (Ours)} & MagCache & DPCache & TeaCache\\[3pt]
\exrow{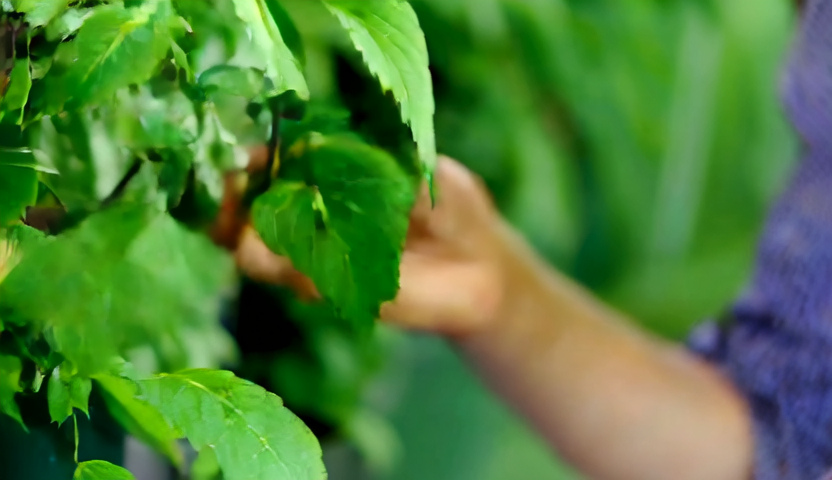}\\[2pt]
\exrow{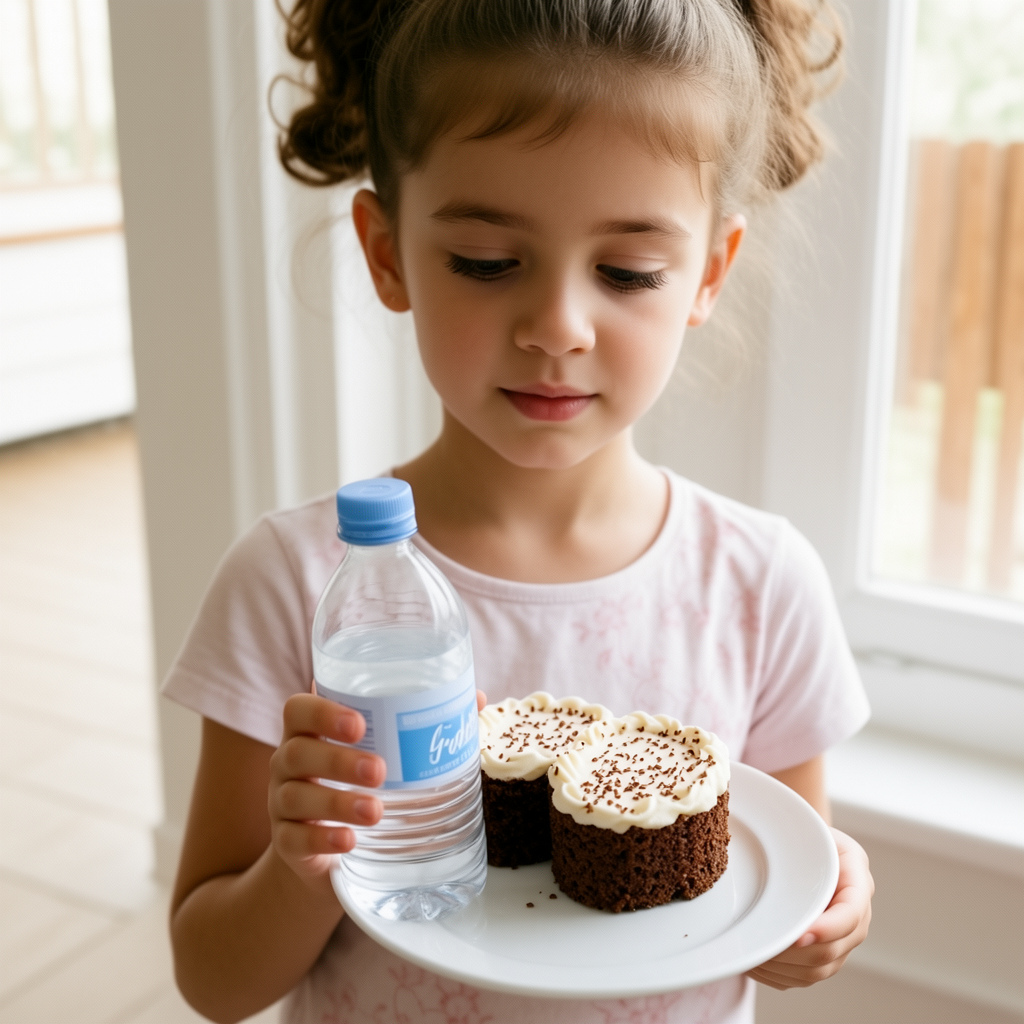}\\[2pt]
\exrow{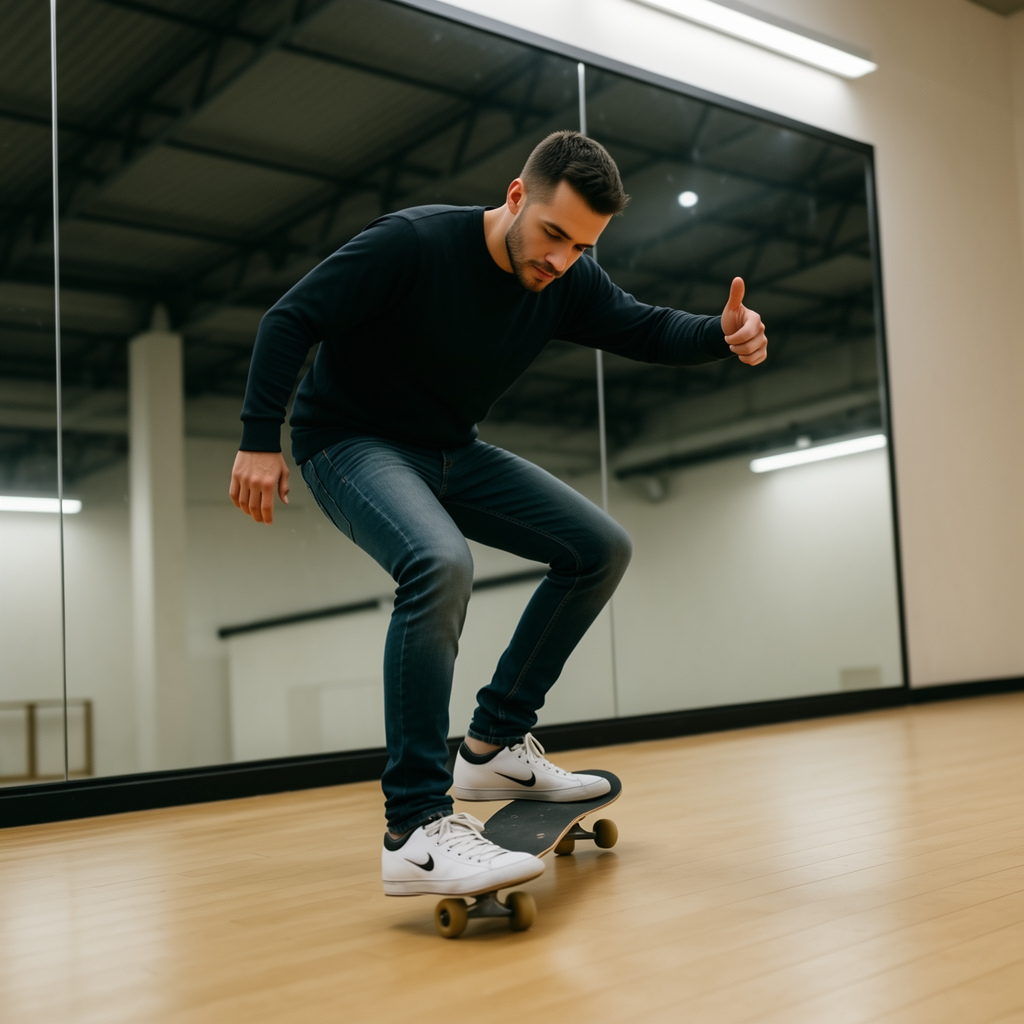}\\[2pt]
\exrow{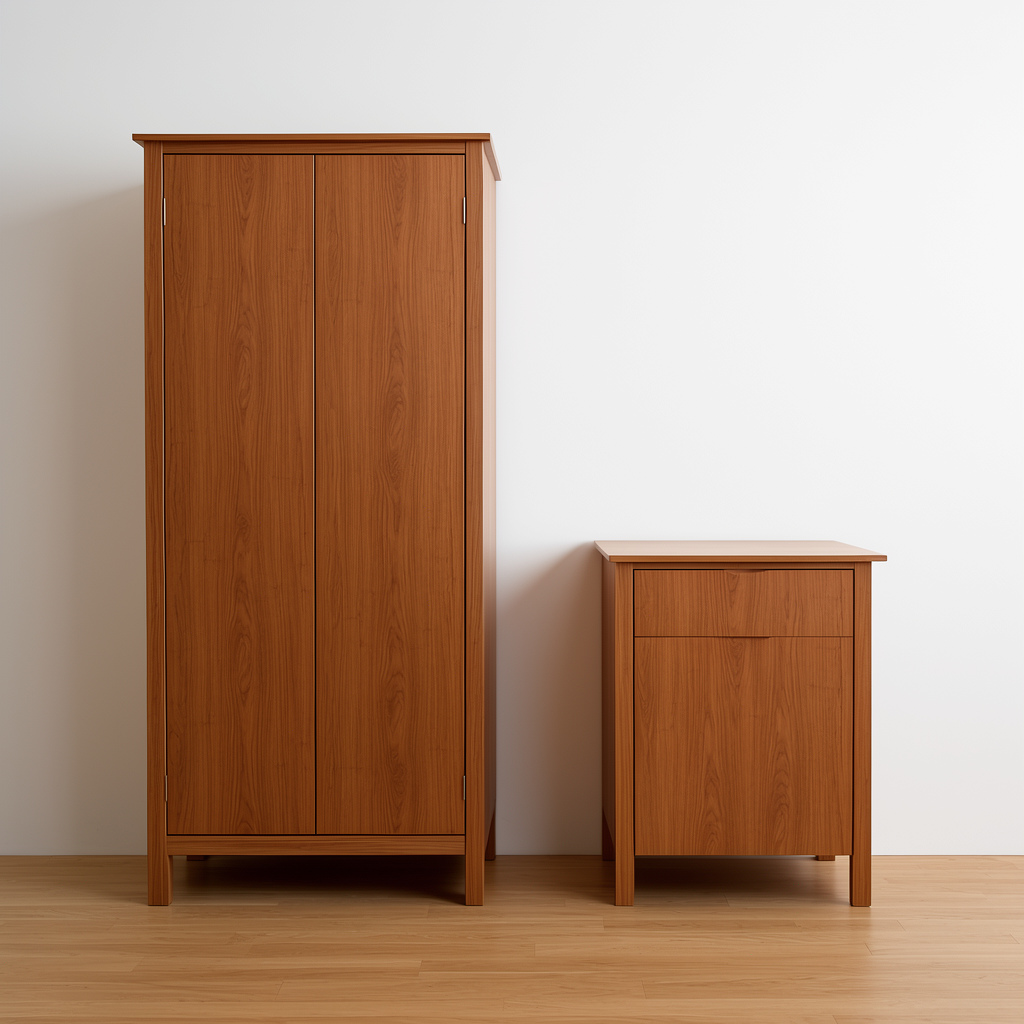}
\end{tabular}
\caption{\textbf{Matched samples at 50 calls.} The leaves, the child's gaze and the wall behind the skater illustrate local changes. The cabinet row contrasts local appearance with whole-image LPIPS (DPCache 0.0429, JOEP 0.0502). We select scenes for visible differences and match prompt and noise within rows.}\label{fig:more}
\end{figure}

\clearpage
\begin{figure}[!ht]\centering\small\sffamily
\newcommand{\showcase}[1]{\includegraphics[width=.157\linewidth]{panels/#1.jpg}}
\newcommand{\matched}[1]{\showcase{#1-0}&\showcase{#1-1}&\showcase{#1-2}&\showcase{#1-3}&\showcase{#1-4}}
\newcommand{\kpanel}[1]{\includegraphics[width=.157\linewidth]{panels/#1.jpg}}
\newcommand{\stovetop}[1]{%
\panelroi{\kpanel{stove-#1}}{0.3261719}{0.6083984}{0.2734375}{0.2187500}{1.3}{0.7}}
\newcommand{\bottle}[1]{\includegraphics[width=.157\linewidth,trim=334bp 623bp 410bp 177bp,clip]{panels/stove-#1.jpg}}
\newcommand{\klabels}[1]{Full50 & \textcolor{sea}{\bfseries JOEP (Ours)} & MagCache & DPCache & #1}
\begin{tabular}{@{}c@{\hskip.006\linewidth}c@{\hskip.006\linewidth}c@{\hskip.006\linewidth}c@{\hskip.006\linewidth}c@{}}
\multicolumn{5}{@{}l}{\bfseries (a) Klein, 50 calls}\\[1pt]
\klabels{TeaCache}\\[.5pt]
\matched{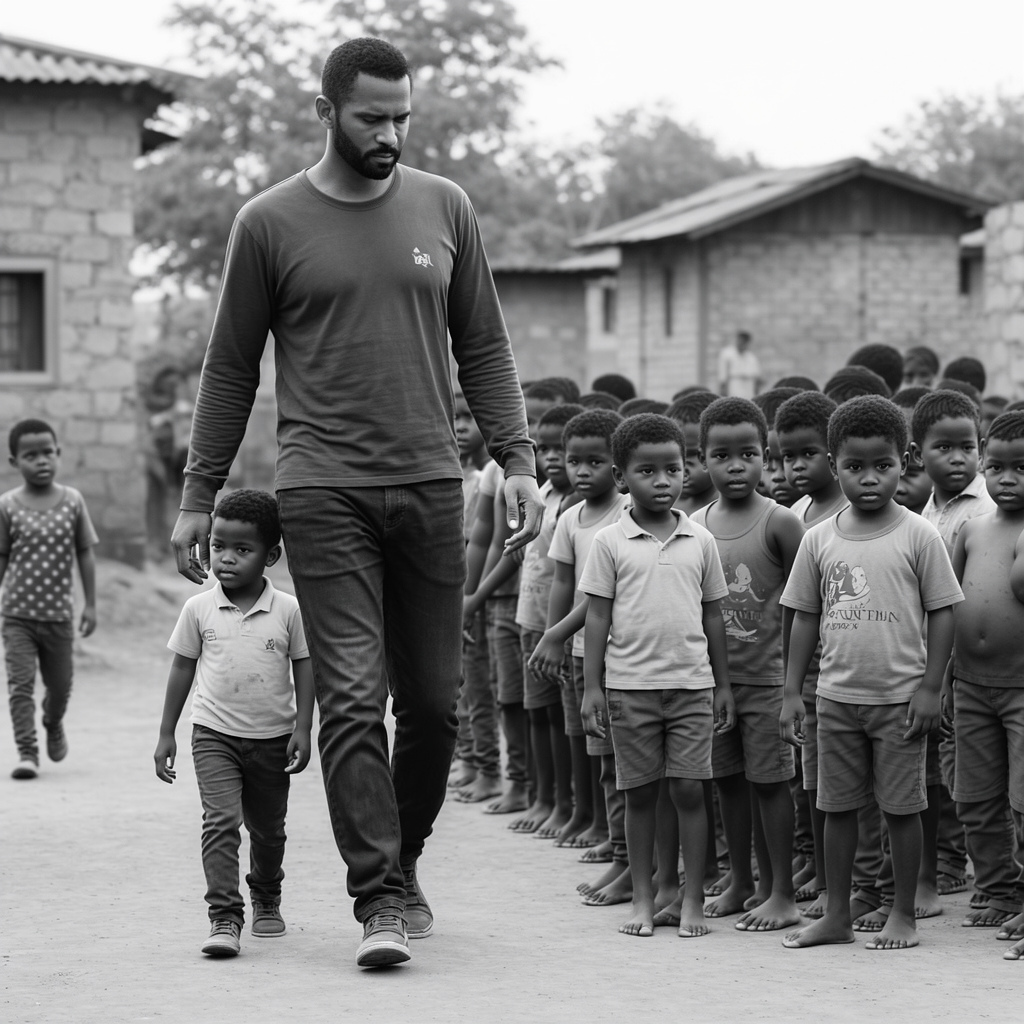}\\[1pt]
\matched{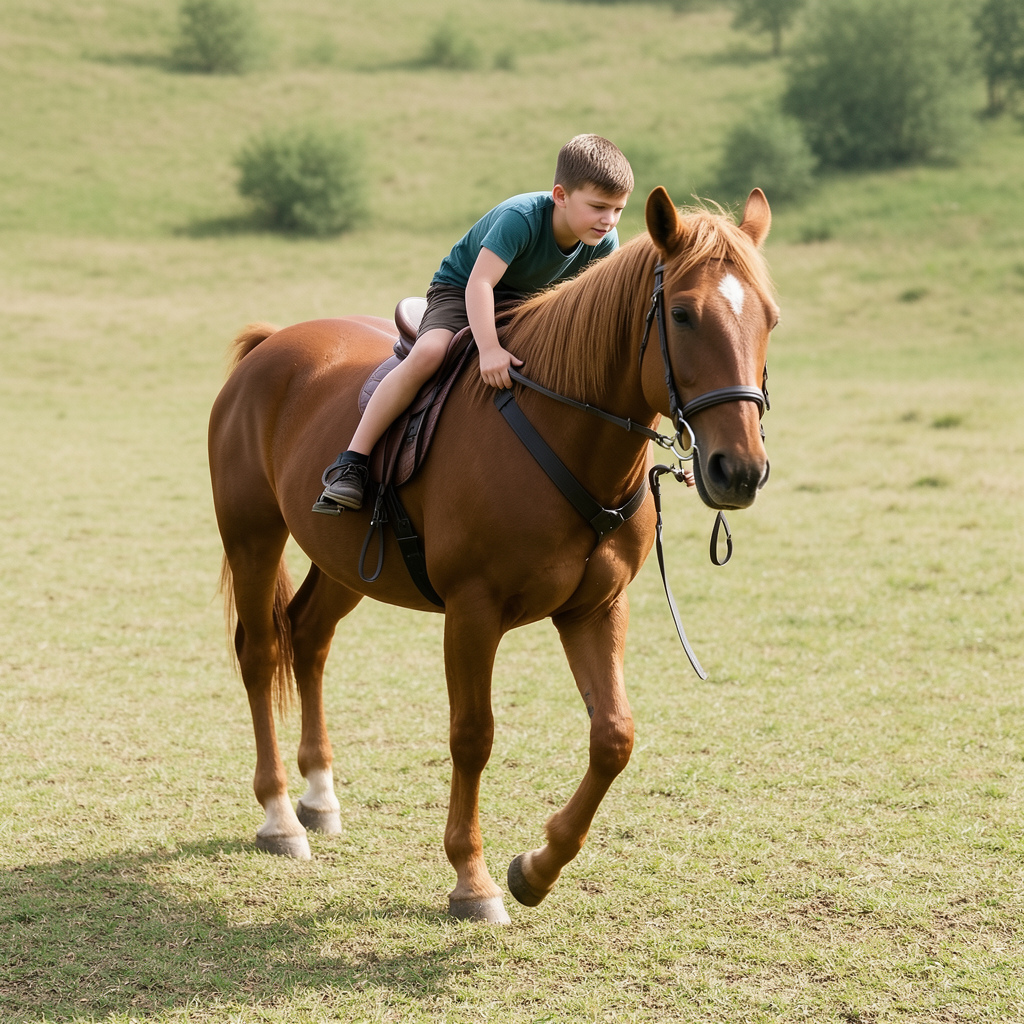}\\[1pt]
\matched{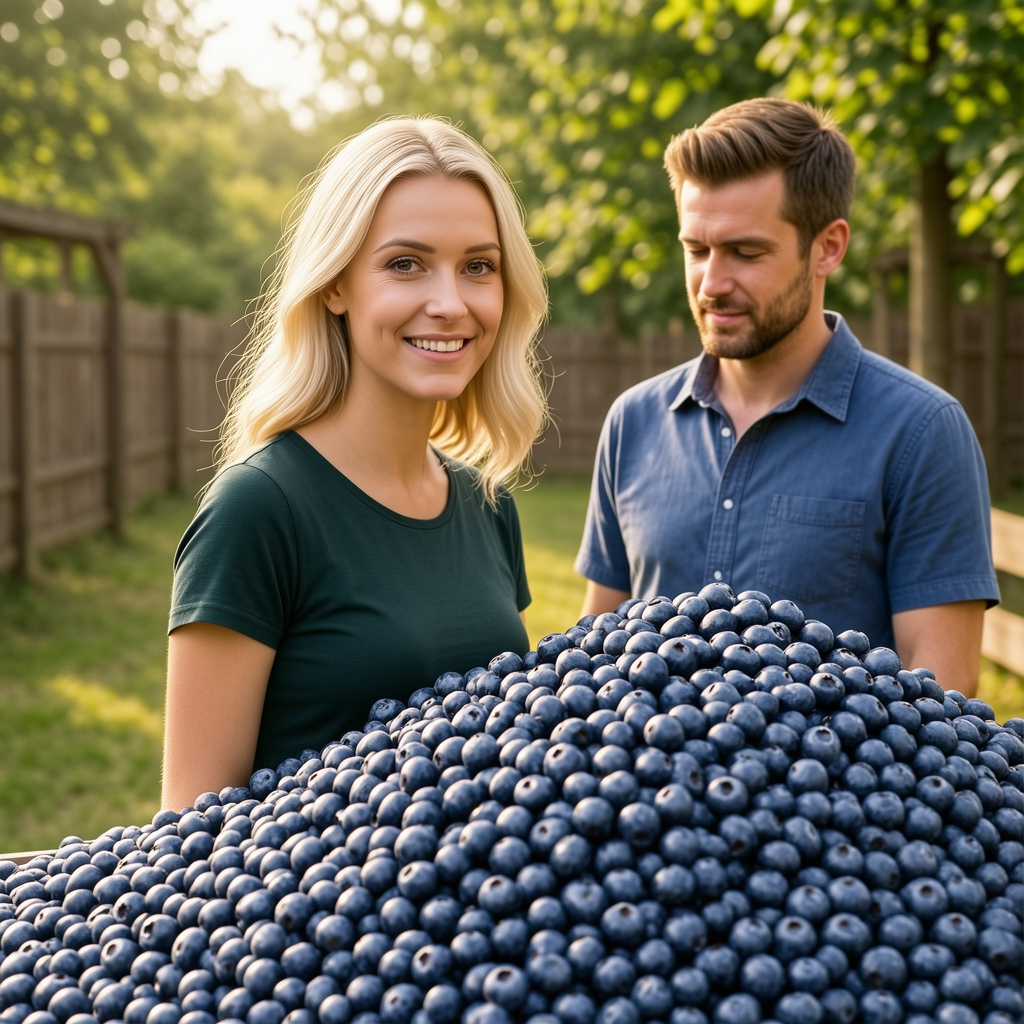}\\[1pt]
\matched{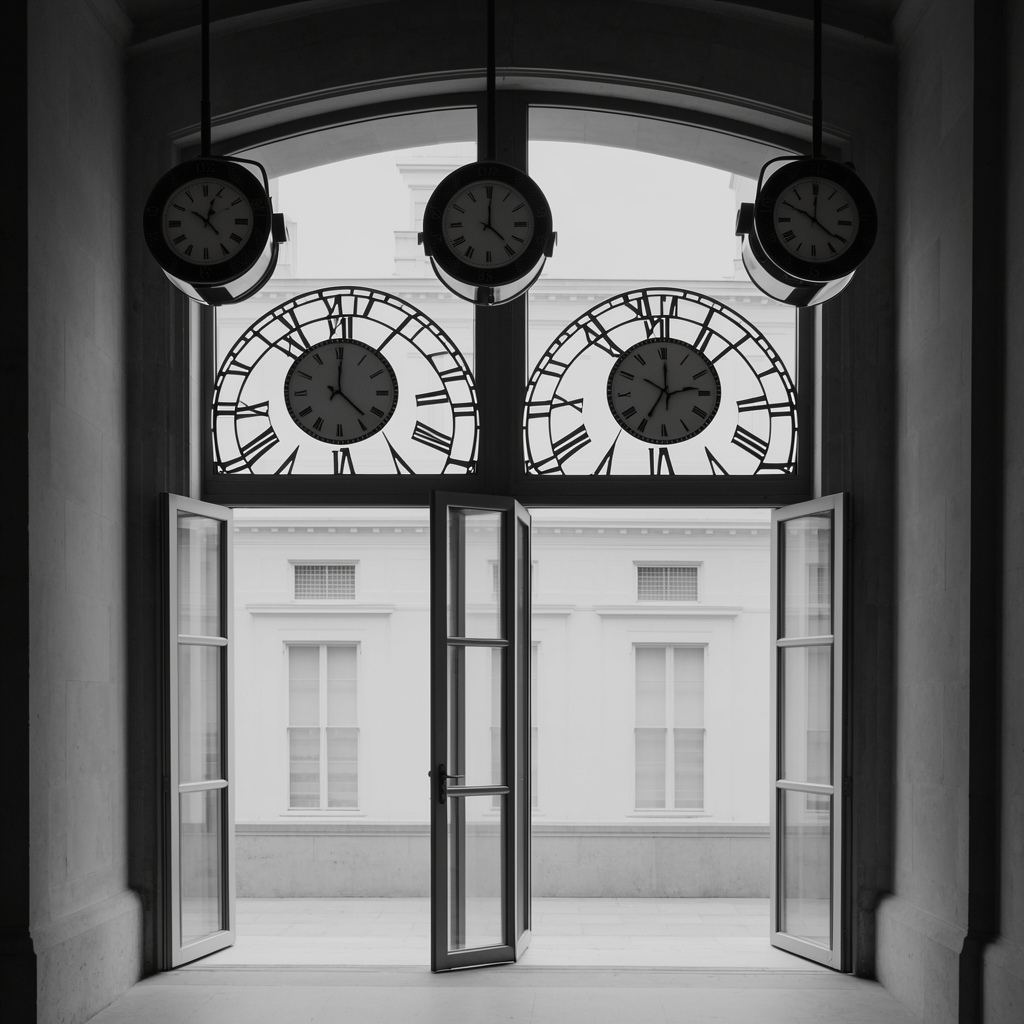}
\\[4pt]
\multicolumn{5}{@{}l}{\bfseries (b) Klein, 42 calls}\\[1pt]
\klabels{DBCache}\\[2pt]
\stovetop{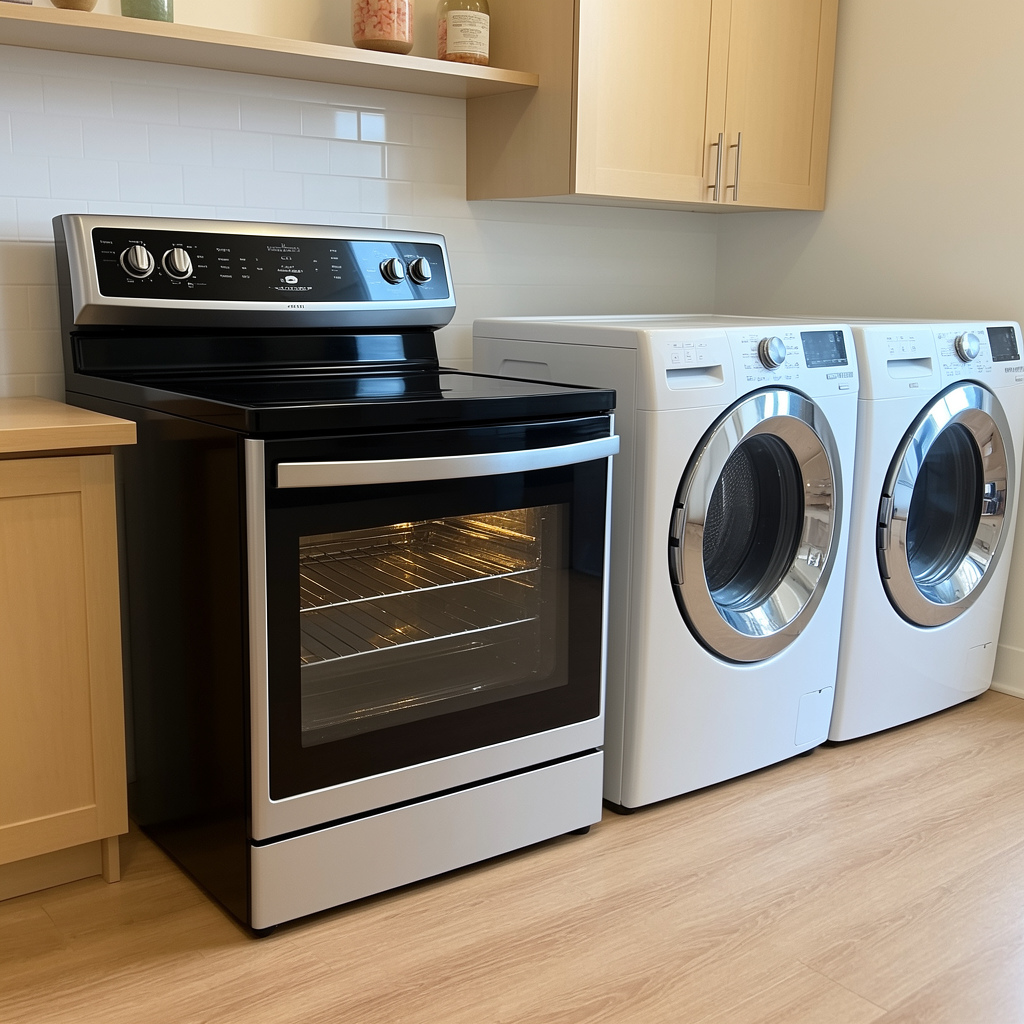}&\stovetop{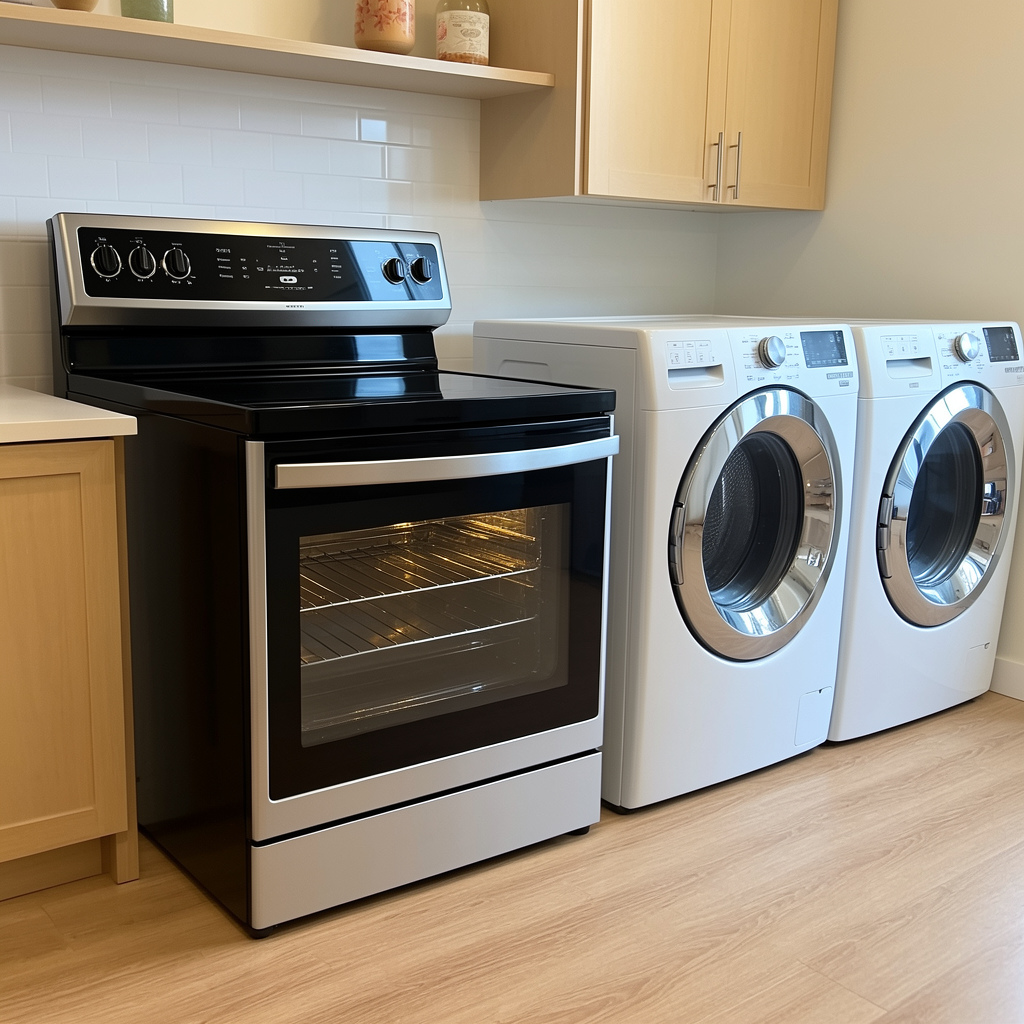}&\stovetop{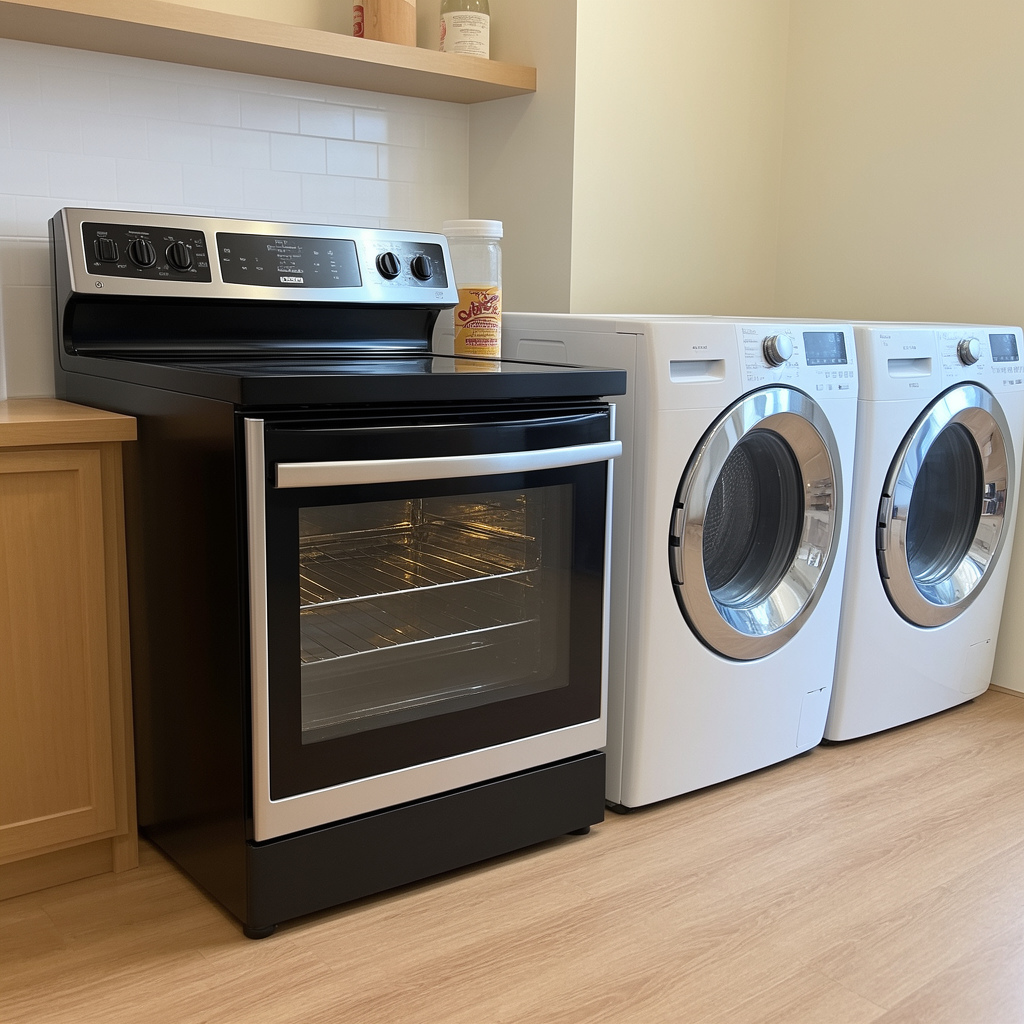}&\stovetop{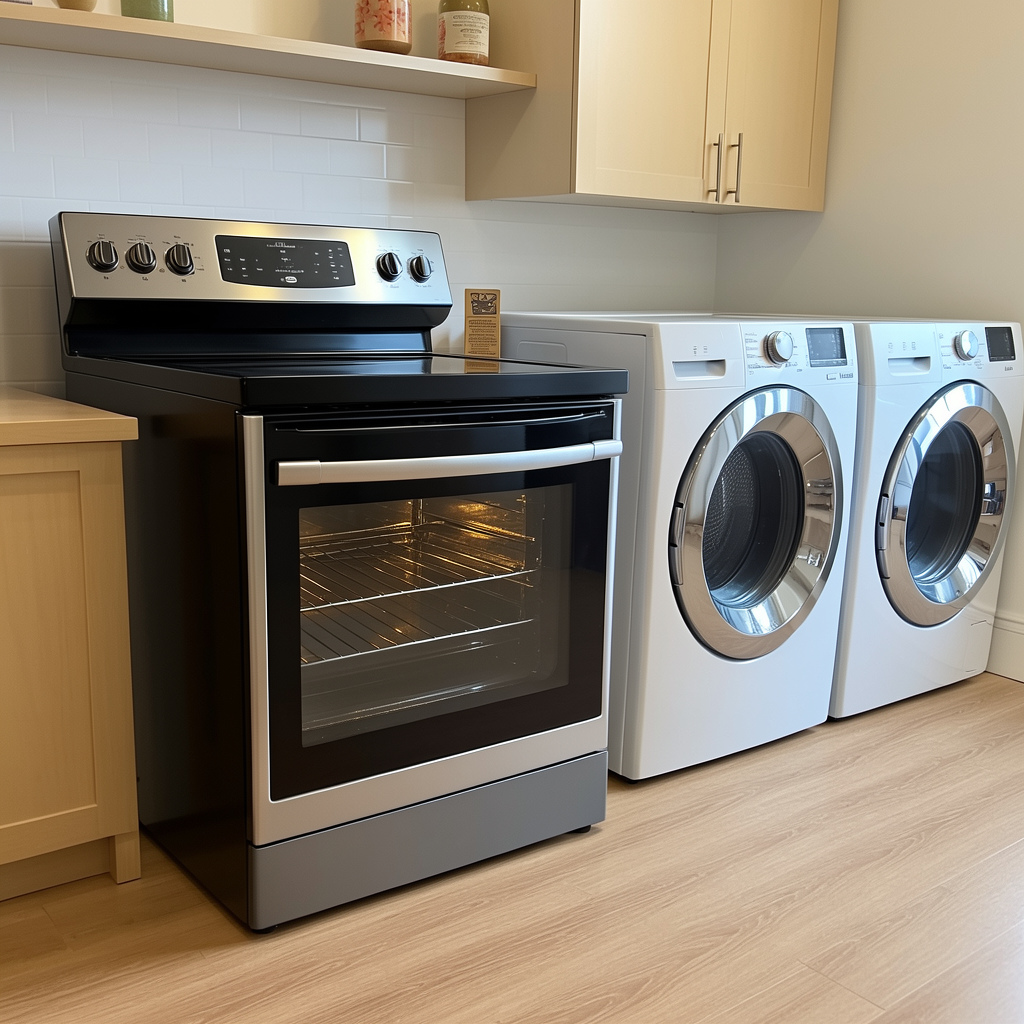}&\stovetop{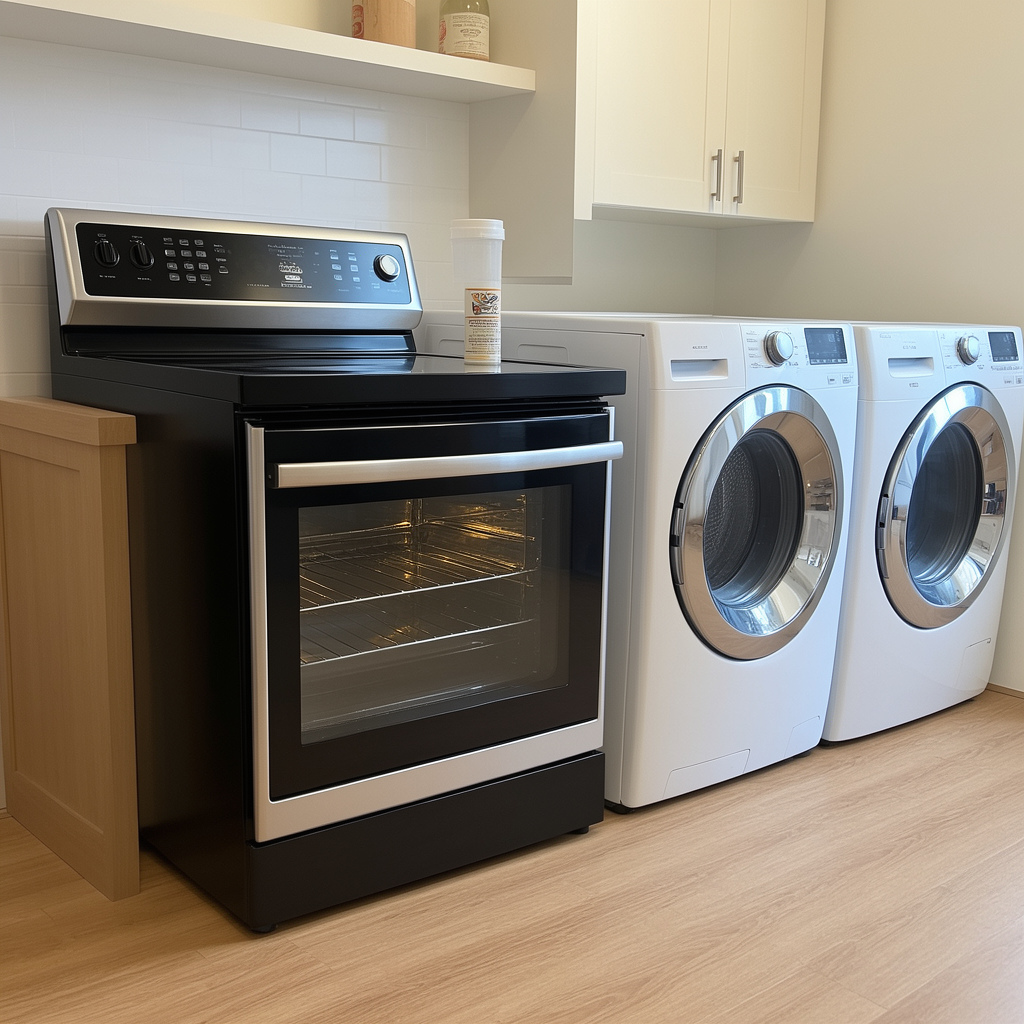}\\[1pt]
\bottle{0}&\bottle{1}&\bottle{2}&\bottle{3}&\bottle{4}\\[4pt]
\kpanel{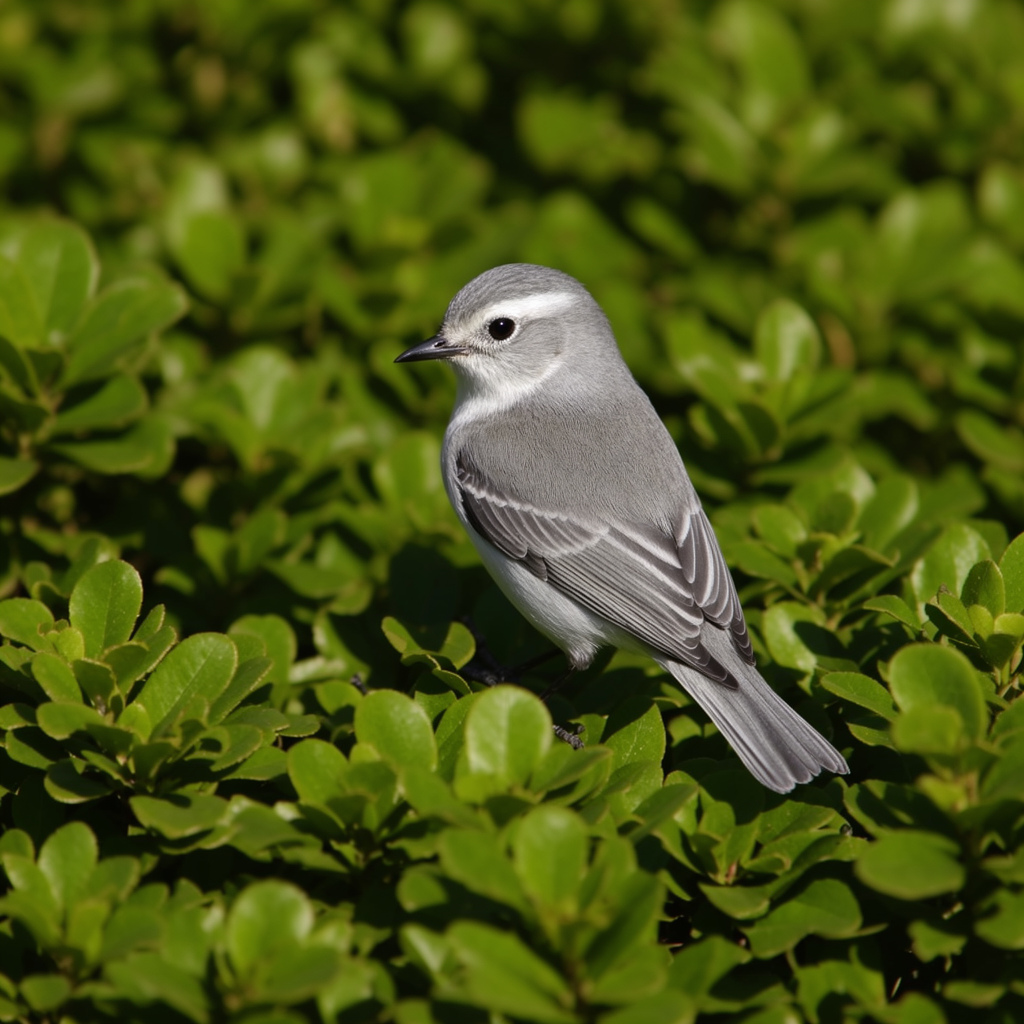}&\kpanel{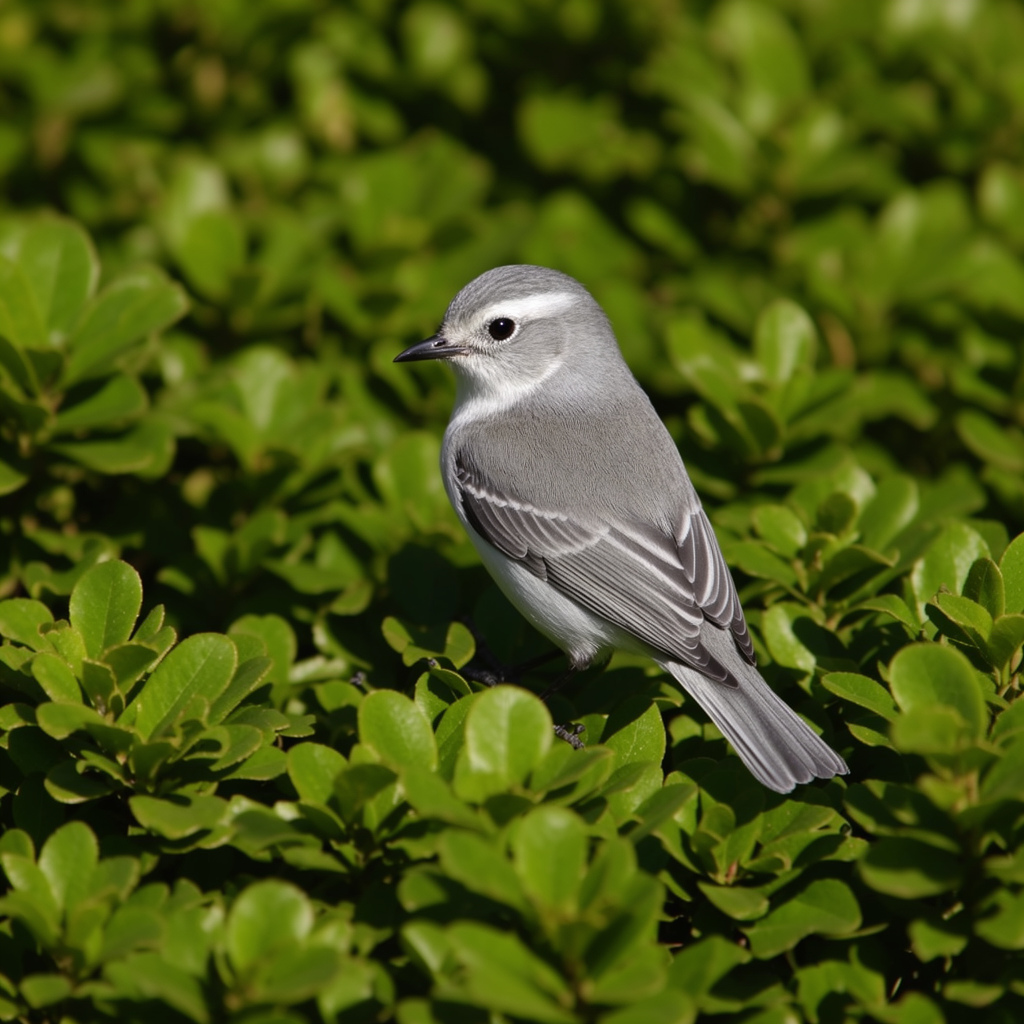}&\kpanel{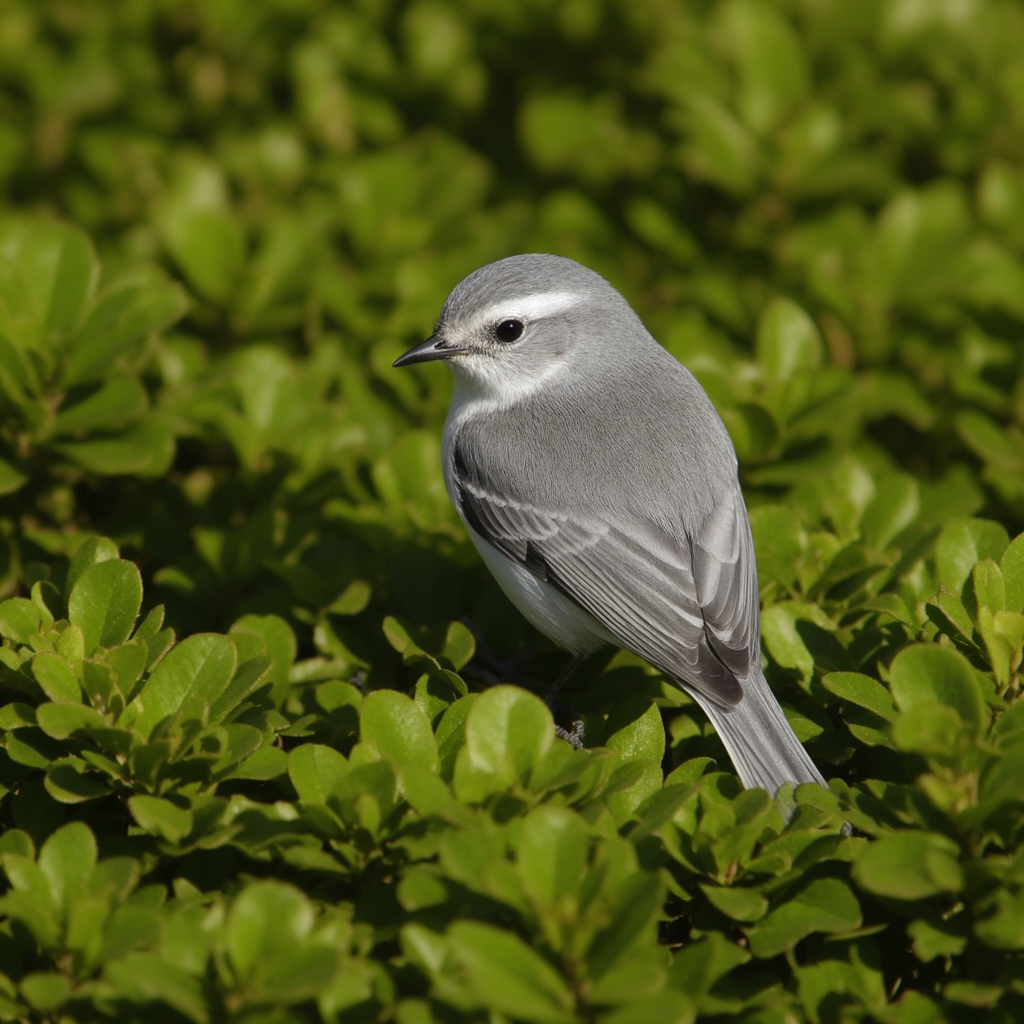}&\kpanel{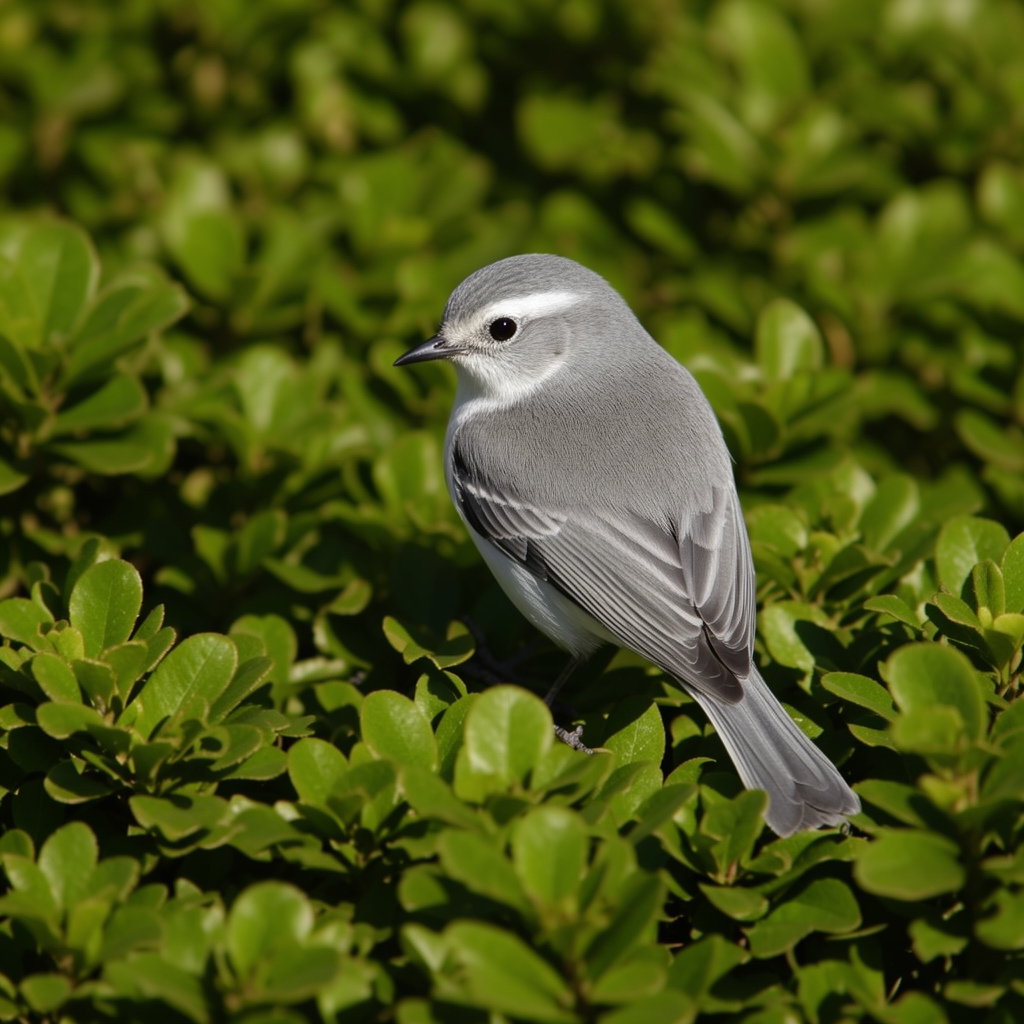}&\kpanel{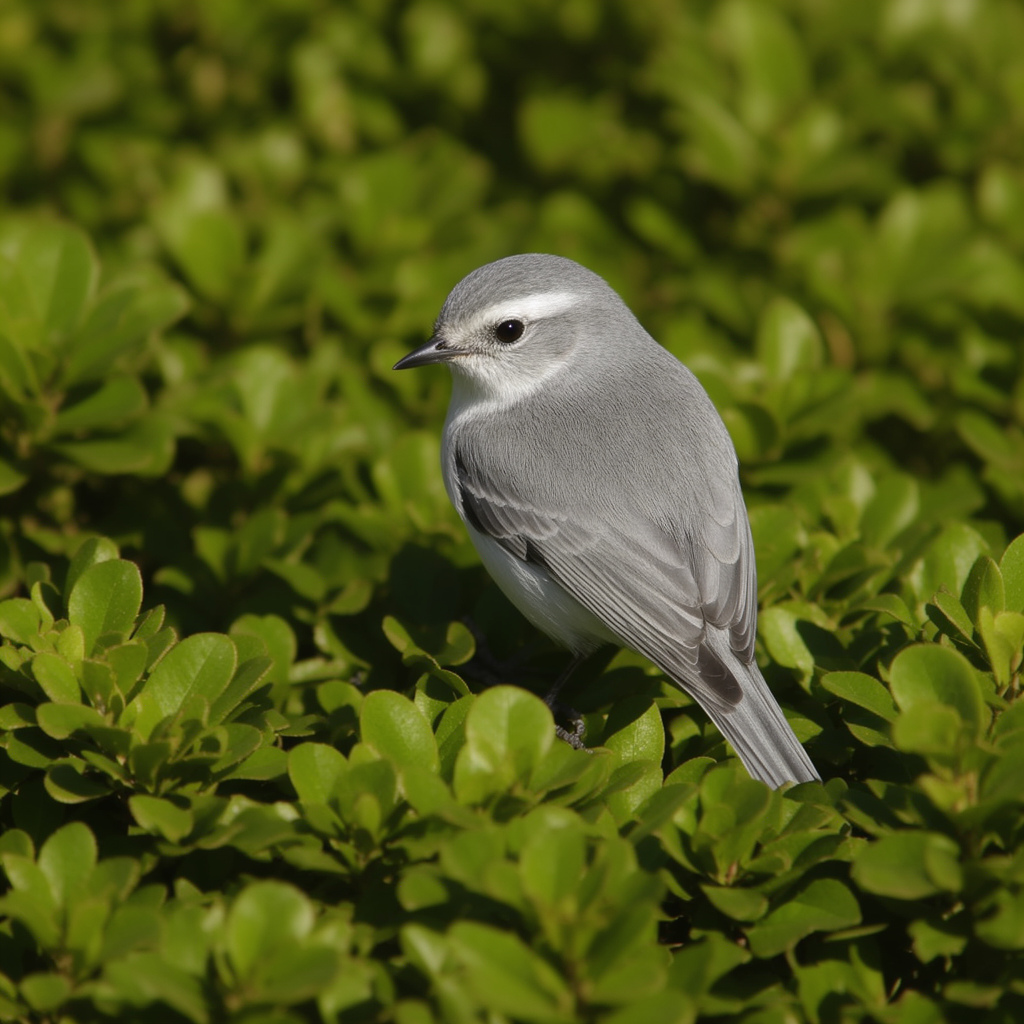}
\end{tabular}
\caption{\textbf{Matched generations on Klein.} (a) The rows highlight the man's dark shirt, the horse's lowered head, the woman's sleeveless top and the spacing of the clocks. (b) Matched crops show the stovetop controls. All three baselines add a container beside them. The final row shows the bird's folded wing and tail angle.}\label{fig:klein-detail}
\end{figure}

\clearpage
\begin{figure}[!ht]
\centering
\definecolor{joep}{HTML}{006D69}

\definecolor{sub}{HTML}{455A64}
\definecolor{boxcolor}{HTML}{FFE15B}
% Coordinates for each crop are in original 832 x 480 pixels from the top left.
% The box and its enlargement use the same pixel coordinates.
\newcommand{\full}[7]{%
 \node[anchor=north west] at (#1,#2){\includegraphics[width=120bp]{panels/#3.jpg}};
 \begin{scope}[shift={(#1,#2)},x=.144230769bp,y=-.144230769bp]
  \draw[black,line width=1.45bp] (#4,#5) rectangle ++(#6,#7);
  \draw[boxcolor,line width=.85bp] (#4,#5) rectangle ++(#6,#7);
 \end{scope}}
\newcommand{\cut}[8]{%
 \node[anchor=north west] at (#1,#2){\includegraphics[width=#4bp,
 trim=#5bp \the\numexpr480-#6-#8\relax bp \the\numexpr832-#5-#7\relax bp #6bp,clip]{panels/#3.jpg}};}
\newcommand{\labels}[1]{%
 \foreach \x/\name in {66/Full50,190/JOEP (ours),314/MagCache,438/DPCache}{
  \node[font=\sffamily\fontsize{8}{9}\selectfont] at (\x,#1)
   {\ifnum\x=190\textcolor{joep}{\bfseries\name}\else\name\fi};}}
\ifLivePlots
\resizebox{.73\linewidth}{!}{%
\begin{tikzpicture}[x=1bp,y=-1bp,inner sep=0pt,outer sep=0pt,text=ink]
\tikzset{topic/.style={anchor=west,font=\sffamily\bfseries\fontsize{9}{10}\selectfont},
 note/.style={anchor=east,font=\sffamily\fontsize{7.4}{8}\selectfont,text=sub},
 time/.style={font=\sffamily\fontsize{6.7}{7}\selectfont,text=sub}}
\node[topic] at (6,11){(a) Wall lamp above the shop};
\node[note] at (498,11){Frame 0};
\labels{26}
\foreach \i in {0,...,3}{
 \pgfmathtruncatemacro{\X}{6+124*\i}
 \IfFileExists{panels/129-0-\i.jpg}{%
 \full{\X}{34}{129-0-\i}{531}{9}{132}{88}
 \cut{\X}{106}{129-0-\i}{120}{531}{9}{132}{88}
 \foreach \t [count=\j from 0] in {0,4,8}{
  \pgfmathsetmacro{\xx}{\X+40.5*\j}
  \cut{\xx}{189}{129-\t-\i}{39}{555}{14}{84}{76}
  \node[time] at (\xx+19.5,230){Frame \t};
 }
}{\node[fill=mist!36,text=ink!78,font=\sffamily\footnotesize,minimum width=120bp,minimum height=190bp,anchor=north west] at (\X,34){Pending};}
}
\draw[black!22,thin] (6,240)--(498,240);
\node[topic] at (6,251){(b) Mark on the card};
\node[note] at (498,251){Frame 44};
\labels{266}
\foreach \i in {0,...,3}{
 \pgfmathtruncatemacro{\X}{6+124*\i}
 \IfFileExists{panels/098-44-\i.jpg}{%
 \full{\X}{274}{098-44-\i}{196}{319}{232}{156}
 \cut{\X}{346}{098-44-\i}{120}{196}{319}{232}{156}
 }{\node[fill=mist!36,text=ink!78,font=\sffamily\footnotesize,minimum width=120bp,minimum height=152bp,anchor=north west] at (\X,274){Pending};}
}
\end{tikzpicture}}
\else
\begingroup
\setlength{\unitlength}{1bp}\sffamily\color{ink}
\newcommand{\stamp}[3]{\put(#1,196){\makebox(0,0){\color{sub}\fontsize{6.7}{7}\selectfont Frame #2}}%
\put(#3,201.714){\includegraphics[width=39bp,trim=555bp 390bp 193bp 14bp,clip]{panels/129-#2-\colid.jpg}}}
\newcommand{\examplecolumn}[3]{%
\put(#1,0){\begin{picture}(120,426)
\def\colid{#2}%
\put(60,400){\makebox(0,0){\fontsize{8}{9}\selectfont #3}}
\put(60,160){\makebox(0,0){\fontsize{8}{9}\selectfont #3}}
\put(0,322.77){\panelroi{\includegraphics[width=120bp]{panels/129-0-#2.jpg}}{.638221}{.460337}{.158654}{.105769}{1.45}{.85}}
\put(0,240){\includegraphics[width=120bp,trim=531bp 383bp 169bp 9bp,clip]{panels/129-0-#2.jpg}}
\stamp{19.5}{0}{0}\stamp{60}{4}{40.5}\stamp{100.5}{8}{81}
\put(0,82.77){\panelroi{\includegraphics[width=120bp]{panels/098-44-#2.jpg}}{.235577}{.006010}{.278846}{.1875}{1.45}{.85}}
\put(0,-.69){\includegraphics[width=120bp,trim=196bp 5bp 404bp 319bp,clip]{panels/098-44-#2.jpg}}
\end{picture}}}
\resizebox*{356.11684pt}{303.68726pt}{%
\begin{picture}(495,422)
\put(0,415){\makebox(0,0)[l]{\bfseries\fontsize{9}{10}\selectfont (a) Wall lamp above the shop}}
\put(492,415){\makebox(0,0)[r]{\color{sub}\fontsize{7.4}{8}\selectfont Frame 0}}
\put(0,186){\color{black!22}\line(1,0){492}}
\put(0,175){\makebox(0,0)[l]{\bfseries\fontsize{9}{10}\selectfont (b) Mark on the card}}
\put(492,175){\makebox(0,0)[r]{\color{sub}\fontsize{7.4}{8}\selectfont Frame 44}}
\examplecolumn{0}{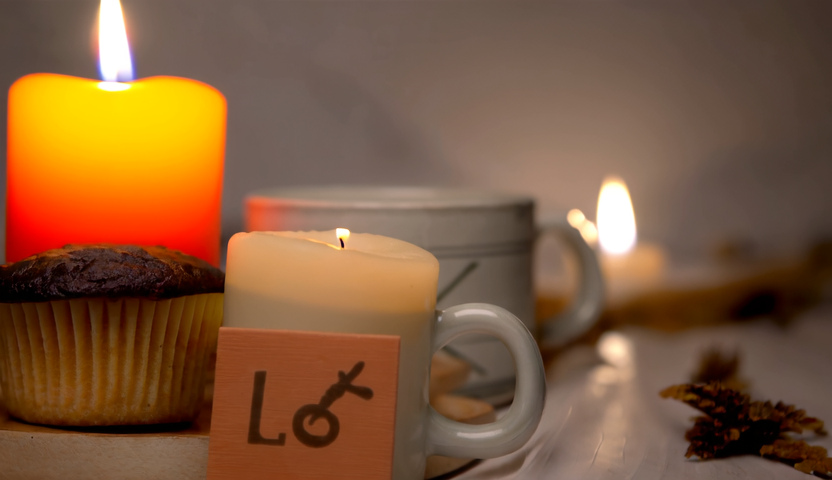}{Full50}
\examplecolumn{124}{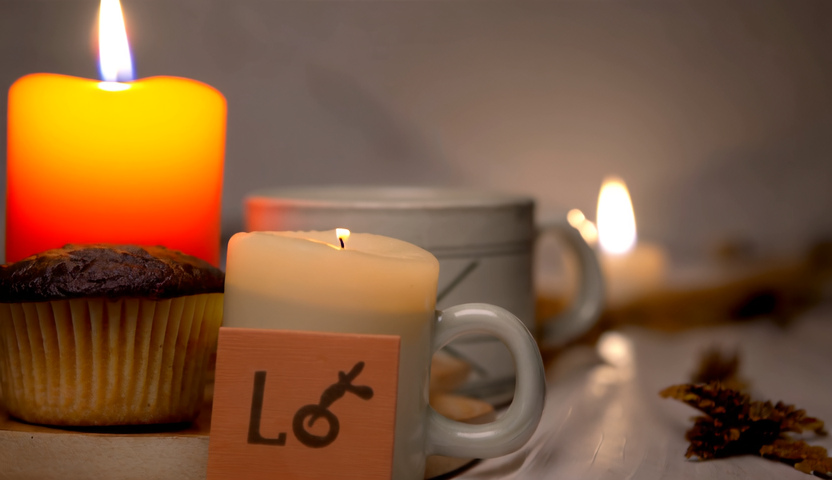}{\color{joep}\bfseries JOEP (ours)}
\examplecolumn{248}{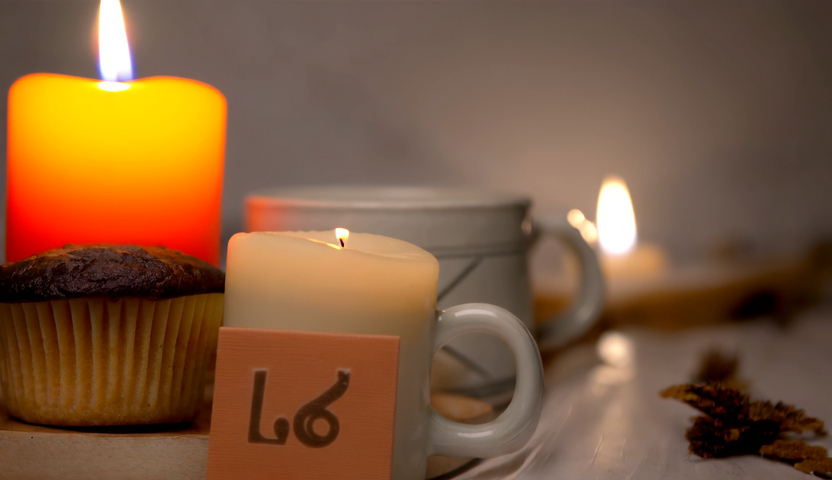}{MagCache}
\examplecolumn{372}{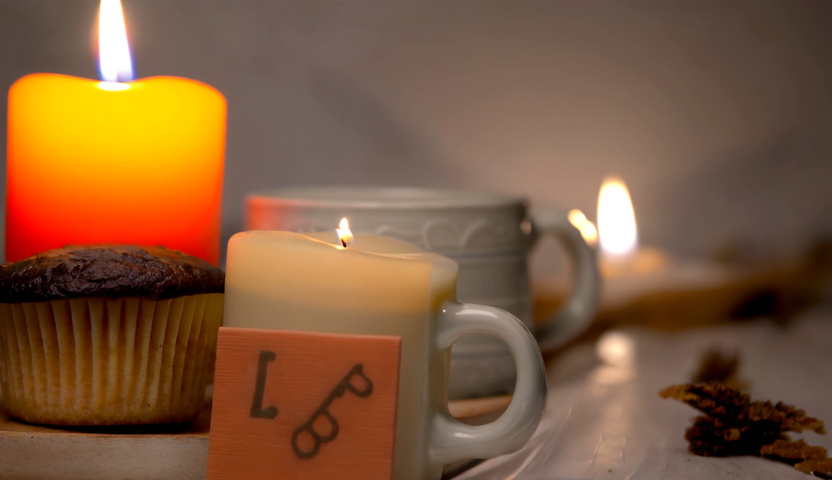}{DPCache}
\end{picture}}\endgroup%
\fi
\caption{\textbf{Local details in Wan videos at 50 calls.} Matched crops show (a) the lamp and bracket across three frames in a separate tram scene and (b) the loop and fork on the card in a benchmark video.}\label{fig:wan-detail}
\end{figure}
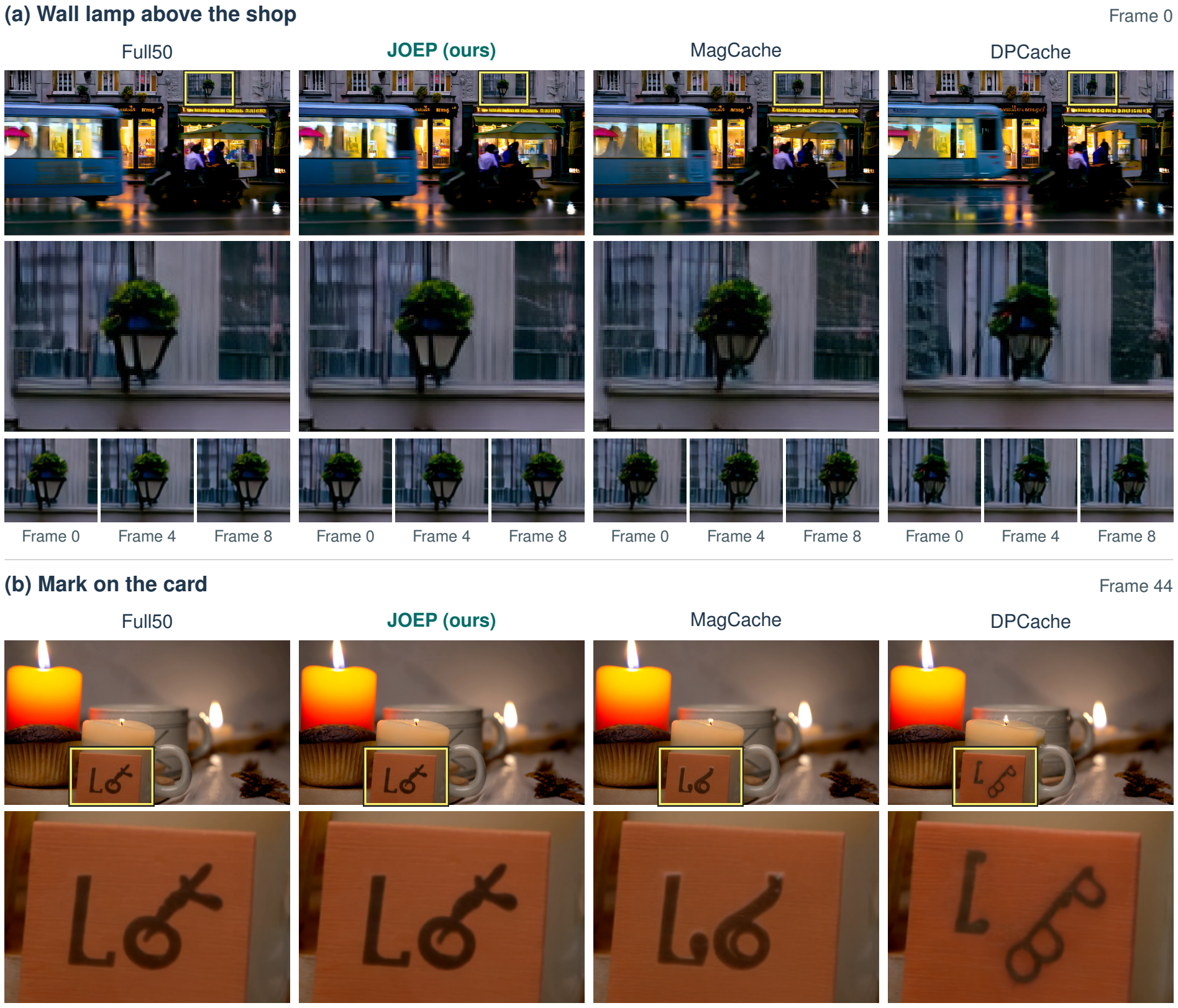

\begin{figure}[!ht]\centering\small\sffamily
\newcommand{\streetview}[1]{\includegraphics[width=.16\linewidth]{panels/traffic35-#1.jpg}}
\newcommand{\nearcar}[2]{\includegraphics[width=.16\linewidth,trim=0bp 0bp 0bp 301bp,clip]{panels/traffic#1-#2.jpg}}
\newcommand{\nearline}[1]{\nearcar{#1}{0}&\nearcar{#1}{1}&\nearcar{#1}{2}&\nearcar{#1}{3}&\nearcar{#1}{4}}
\begin{tabular}{@{}c@{\hskip.006\linewidth}c@{\hskip.006\linewidth}c@{\hskip.006\linewidth}c@{\hskip.006\linewidth}c@{}}
Full50 & \textcolor{sea}{\bfseries JOEP (Ours)} & MagCache & DPCache & TeaCache\\[2pt]
\streetview{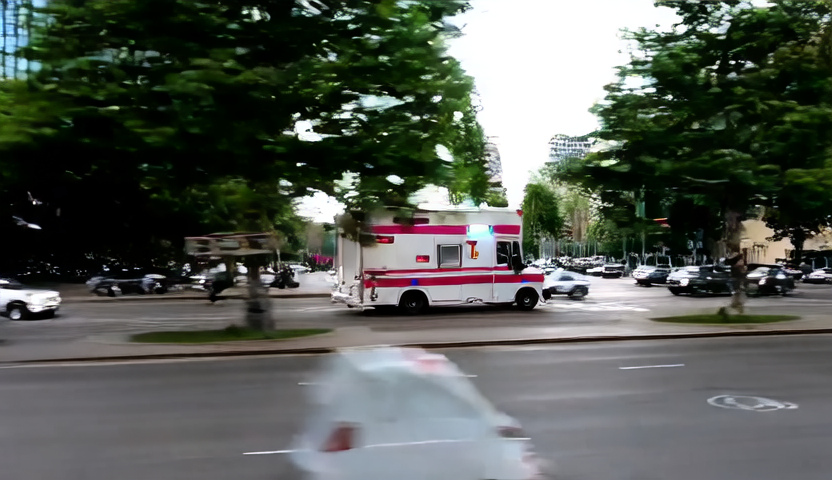}&\streetview{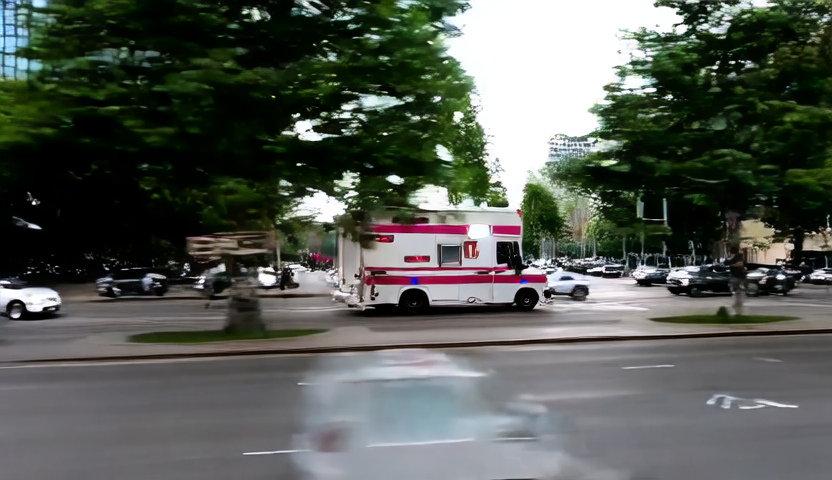}&\streetview{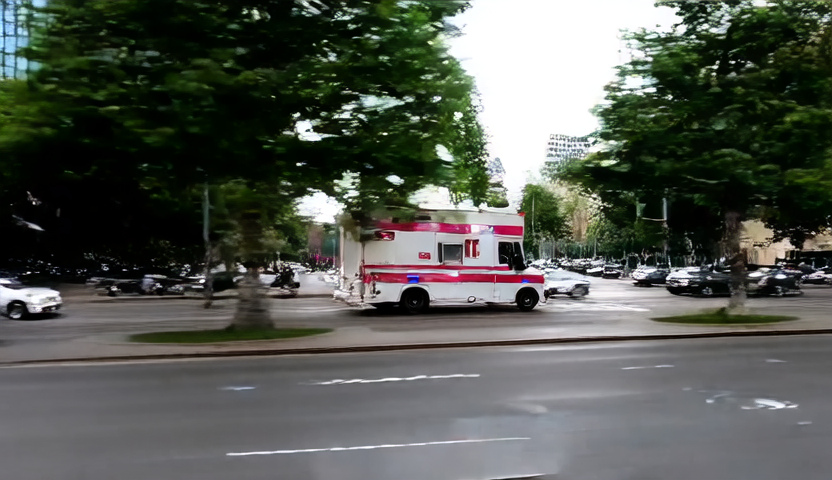}&\streetview{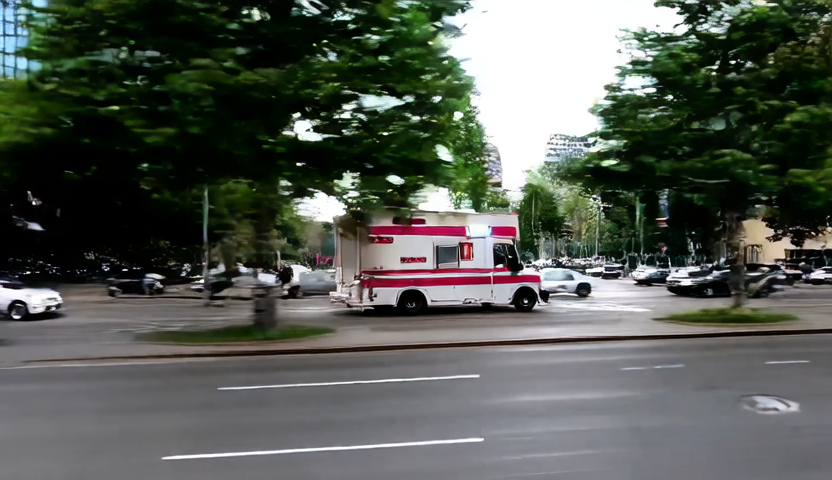}&\streetview{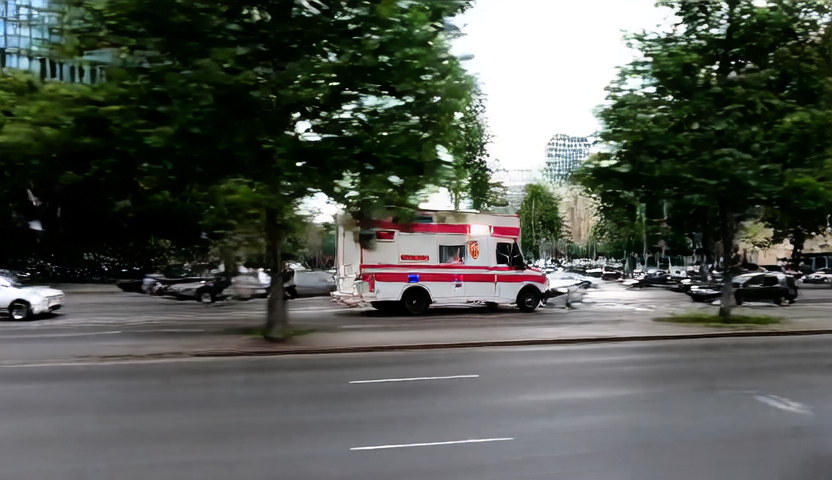}\\[3pt]
\nearline{33}\\[1pt]
\nearline{35}\\[1pt]
\nearline{37}
\end{tabular}
\caption{\textbf{Foreground motion on Wan.} A light vehicle crosses the near lane in Full50 and JOEP. Matched crops track the vehicle over a four-frame span. The comparison includes JOEP at 50 calls and a faster TeaCache setting.}\label{fig:traffic}
\end{figure}

\begin{figure}[!ht]\centering\small\sffamily
\newcommand{\sailcrop}[1]{\includegraphics[width=.127\linewidth,trim=550bp 245bp 112bp 100bp,clip]{panels/sail-#1.jpg}}
\begin{tabular}{@{}c@{\hskip.009\linewidth}c@{\hskip.006\linewidth}c@{\hskip.006\linewidth}c@{\hskip.006\linewidth}c@{\hskip.006\linewidth}c@{}}
Scene & Full50 & \textcolor{sea}{\bfseries JOEP (Ours)} & Age & Pure & Temporal\\[2pt]
\panelroi{\includegraphics[width=.17\linewidth]{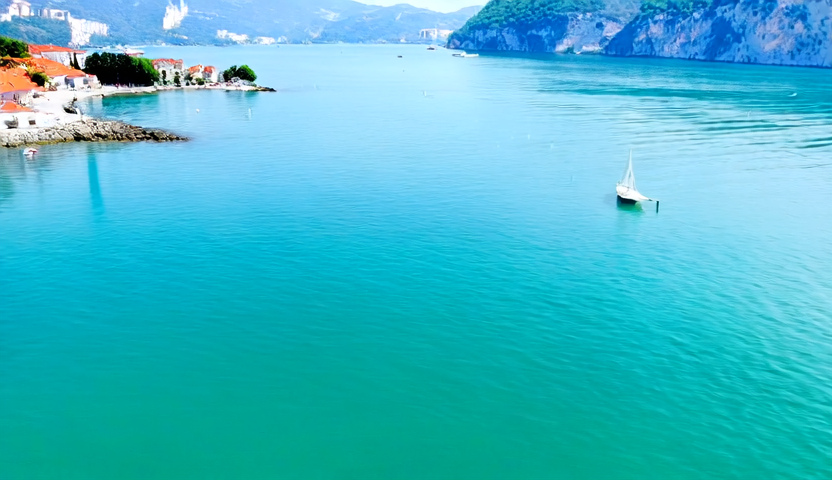}}{0.6610577}{0.2944712}{0.2043269}{0.1622596}{1}{0.55}&\sailcrop{0}&\sailcrop{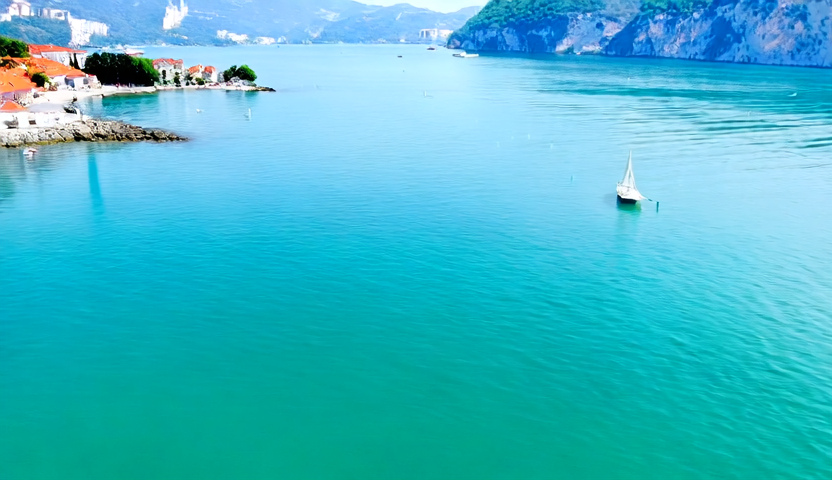}&\sailcrop{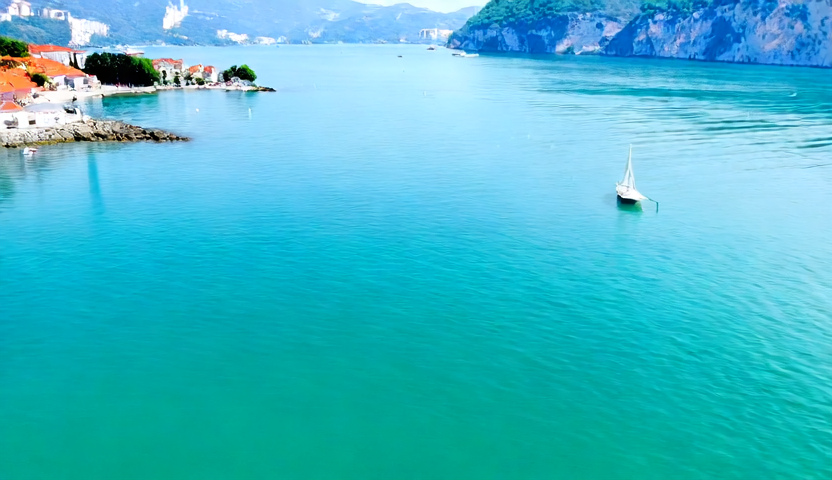}&\sailcrop{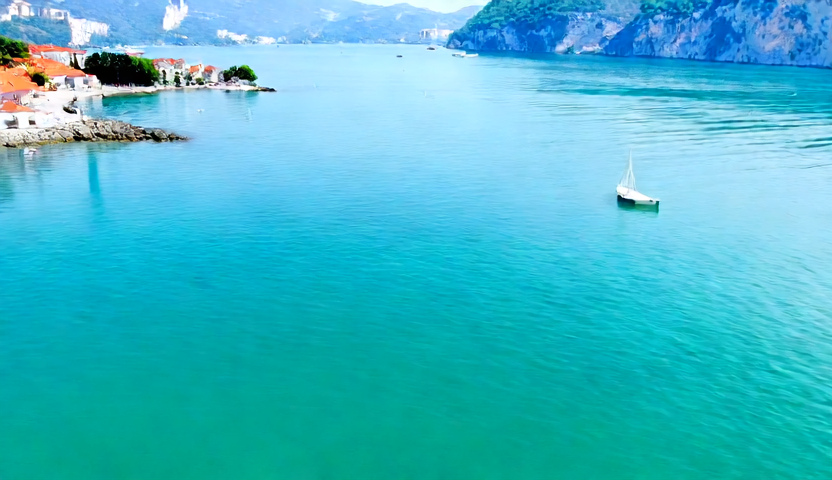}&\sailcrop{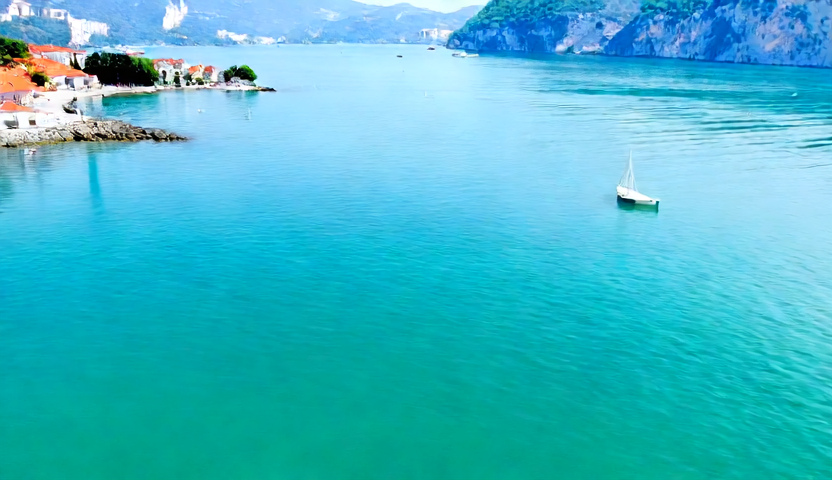}
\end{tabular}
\caption{\textbf{Allocating 40 calls on Wan.} Compare the hull and reflection midway through the video. JOEP and Age differ only in which of two steps refreshes guidance (Table~\ref{tab:fixed}).}\label{fig:sail}
\end{figure}

\clearpage\section{Five one-step shifts at fixed computation}\label{app:timing}
\begin{figure}[!ht]
\centering
\ifLivePlots
\begin{tikzpicture}[x=19pt,y=24pt,inner sep=0pt]
\node[anchor=east,font=\small\sffamily] at (-.7,0){Temporal};
\node[fill=rust,text=white,minimum width=16pt,minimum height=12pt,font=\footnotesize\bfseries\sffamily] at (0,0){C};
\node[font=\scriptsize\sffamily] at (0,.72){27};
\node[fill=mist!58,text=ink,minimum width=16pt,minimum height=12pt,font=\footnotesize\bfseries\sffamily] at (1,0){E};
\node[font=\scriptsize\sffamily] at (1,.72){28};
\node[fill=mist!58,text=ink,minimum width=16pt,minimum height=12pt,font=\footnotesize\bfseries\sffamily] at (2,0){E};
\node[font=\scriptsize\sffamily] at (2,.72){29};
\node[fill=mist!58,text=ink,minimum width=16pt,minimum height=12pt,font=\footnotesize\bfseries\sffamily] at (3,0){E};
\node[font=\scriptsize\sffamily] at (3,.72){30};
\node[fill=sea,text=white,minimum width=16pt,minimum height=12pt,font=\footnotesize\bfseries\sffamily] at (4,0){F};
\node[font=\scriptsize\sffamily] at (4,.72){31};
\node[fill=mist!58,text=ink,minimum width=16pt,minimum height=12pt,font=\footnotesize\bfseries\sffamily] at (5,0){E};
\node[font=\scriptsize\sffamily] at (5,.72){32};
\node[fill=mist!58,text=ink,minimum width=16pt,minimum height=12pt,font=\footnotesize\bfseries\sffamily] at (6,0){E};
\node[font=\scriptsize\sffamily] at (6,.72){33};
\node[fill=rust,text=white,minimum width=16pt,minimum height=12pt,font=\footnotesize\bfseries\sffamily] at (7,0){C};
\node[font=\scriptsize\sffamily] at (7,.72){34};
\node[fill=mist!58,text=ink,minimum width=16pt,minimum height=12pt,font=\footnotesize\bfseries\sffamily] at (8,0){E};
\node[font=\scriptsize\sffamily] at (8,.72){35};
\node[fill=mist!58,text=ink,minimum width=16pt,minimum height=12pt,font=\footnotesize\bfseries\sffamily] at (9,0){E};
\node[font=\scriptsize\sffamily] at (9,.72){36};
\node[fill=sea,text=white,minimum width=16pt,minimum height=12pt,font=\footnotesize\bfseries\sffamily] at (10,0){F};
\node[font=\scriptsize\sffamily] at (10,.72){37};
\node[fill=mist!58,text=ink,minimum width=16pt,minimum height=12pt,font=\footnotesize\bfseries\sffamily] at (11,0){E};
\node[font=\scriptsize\sffamily] at (11,.72){38};
\node[fill=mist!58,text=ink,minimum width=16pt,minimum height=12pt,font=\footnotesize\bfseries\sffamily] at (12,0){E};
\node[font=\scriptsize\sffamily] at (12,.72){39};
\node[fill=rust,text=white,minimum width=16pt,minimum height=12pt,font=\footnotesize\bfseries\sffamily] at (13,0){C};
\node[font=\scriptsize\sffamily] at (13,.72){40};
\node[fill=mist!58,text=ink,minimum width=16pt,minimum height=12pt,font=\footnotesize\bfseries\sffamily] at (14,0){E};
\node[font=\scriptsize\sffamily] at (14,.72){41};
\node[fill=mist!58,text=ink,minimum width=16pt,minimum height=12pt,font=\footnotesize\bfseries\sffamily] at (15,0){E};
\node[font=\scriptsize\sffamily] at (15,.72){42};
\node[fill=sea,text=white,minimum width=16pt,minimum height=12pt,font=\footnotesize\bfseries\sffamily] at (16,0){F};
\node[font=\scriptsize\sffamily] at (16,.72){43};
\node[fill=mist!58,text=ink,minimum width=16pt,minimum height=12pt,font=\footnotesize\bfseries\sffamily] at (17,0){E};
\node[font=\scriptsize\sffamily] at (17,.72){44};
\node[fill=rust,text=white,minimum width=16pt,minimum height=12pt,font=\footnotesize\bfseries\sffamily] at (18,0){C};
\node[font=\scriptsize\sffamily] at (18,.72){45};
\node[fill=mist!58,text=ink,minimum width=16pt,minimum height=12pt,font=\footnotesize\bfseries\sffamily] at (19,0){E};
\node[font=\scriptsize\sffamily] at (19,.72){46};
\node[anchor=east,font=\small\sffamily] at (-.7,-1){JOEP (Ours)};
\node[fill=rust,text=white,minimum width=16pt,minimum height=12pt,font=\footnotesize\bfseries\sffamily] at (0,-1){C};
\node[fill=mist!58,text=ink,minimum width=16pt,minimum height=12pt,font=\footnotesize\bfseries\sffamily] at (1,-1){E};
\node[fill=mist!58,text=ink,minimum width=16pt,minimum height=12pt,font=\footnotesize\bfseries\sffamily] at (2,-1){E};
\node[fill=sea,text=white,minimum width=16pt,minimum height=12pt,font=\footnotesize\bfseries\sffamily] at (3,-1){F};
\node[fill=mist!58,text=ink,minimum width=16pt,minimum height=12pt,font=\footnotesize\bfseries\sffamily] at (4,-1){E};
\node[fill=mist!58,text=ink,minimum width=16pt,minimum height=12pt,font=\footnotesize\bfseries\sffamily] at (5,-1){E};
\node[fill=rust,text=white,minimum width=16pt,minimum height=12pt,font=\footnotesize\bfseries\sffamily] at (6,-1){C};
\node[fill=mist!58,text=ink,minimum width=16pt,minimum height=12pt,font=\footnotesize\bfseries\sffamily] at (7,-1){E};
\node[fill=mist!58,text=ink,minimum width=16pt,minimum height=12pt,font=\footnotesize\bfseries\sffamily] at (8,-1){E};
\node[fill=sea,text=white,minimum width=16pt,minimum height=12pt,font=\footnotesize\bfseries\sffamily] at (9,-1){F};
\node[fill=mist!58,text=ink,minimum width=16pt,minimum height=12pt,font=\footnotesize\bfseries\sffamily] at (10,-1){E};
\node[fill=mist!58,text=ink,minimum width=16pt,minimum height=12pt,font=\footnotesize\bfseries\sffamily] at (11,-1){E};
\node[fill=rust,text=white,minimum width=16pt,minimum height=12pt,font=\footnotesize\bfseries\sffamily] at (12,-1){C};
\node[fill=mist!58,text=ink,minimum width=16pt,minimum height=12pt,font=\footnotesize\bfseries\sffamily] at (13,-1){E};
\node[fill=mist!58,text=ink,minimum width=16pt,minimum height=12pt,font=\footnotesize\bfseries\sffamily] at (14,-1){E};
\node[fill=sea,text=white,minimum width=16pt,minimum height=12pt,font=\footnotesize\bfseries\sffamily] at (15,-1){F};
\node[fill=mist!58,text=ink,minimum width=16pt,minimum height=12pt,font=\footnotesize\bfseries\sffamily] at (16,-1){E};
\node[fill=mist!58,text=ink,minimum width=16pt,minimum height=12pt,font=\footnotesize\bfseries\sffamily] at (17,-1){E};
\node[fill=rust,text=white,minimum width=16pt,minimum height=12pt,font=\footnotesize\bfseries\sffamily] at (18,-1){C};
\node[fill=mist!58,text=ink,minimum width=16pt,minimum height=12pt,font=\footnotesize\bfseries\sffamily] at (19,-1){E};
\draw[-{Latex[length=3pt]},ink,line width=.7pt] (4,-.29)--(3,-.71);
\draw[-{Latex[length=3pt]},ink,line width=.7pt] (7,-.29)--(6,-.71);
\draw[-{Latex[length=3pt]},ink,line width=.7pt] (10,-.29)--(9,-.71);
\draw[-{Latex[length=3pt]},ink,line width=.7pt] (13,-.29)--(12,-.71);
\draw[-{Latex[length=3pt]},ink,line width=.7pt] (16,-.29)--(15,-.71);
\end{tikzpicture}
\else
\begingroup
\setlength{\unitlength}{1pt}\sffamily
\newcommand{\slot}[5]{%
  \put(#1,#2){\makebox(0,0){\color{#3}\rule[-6pt]{16pt}{12pt}}}%
  \put(#1,#2){\makebox(0,0){\color{#4}\footnotesize\bfseries #5}}}
\begin{picture}(434.006,49.803)
\put(51.7,30){\makebox(0,0)[r]{\small Temporal}}
\put(51.7,6){\makebox(0,0)[r]{\small JOEP (Ours)}}
\put(65,47.28){\makebox(0,0){\scriptsize 27}}
\put(84,47.28){\makebox(0,0){\scriptsize 28}}
\put(103,47.28){\makebox(0,0){\scriptsize 29}}
\put(122,47.28){\makebox(0,0){\scriptsize 30}}
\put(141,47.28){\makebox(0,0){\scriptsize 31}}
\put(160,47.28){\makebox(0,0){\scriptsize 32}}
\put(179,47.28){\makebox(0,0){\scriptsize 33}}
\put(198,47.28){\makebox(0,0){\scriptsize 34}}
\put(217,47.28){\makebox(0,0){\scriptsize 35}}
\put(236,47.28){\makebox(0,0){\scriptsize 36}}
\put(255,47.28){\makebox(0,0){\scriptsize 37}}
\put(274,47.28){\makebox(0,0){\scriptsize 38}}
\put(293,47.28){\makebox(0,0){\scriptsize 39}}
\put(312,47.28){\makebox(0,0){\scriptsize 40}}
\put(331,47.28){\makebox(0,0){\scriptsize 41}}
\put(350,47.28){\makebox(0,0){\scriptsize 42}}
\put(369,47.28){\makebox(0,0){\scriptsize 43}}
\put(388,47.28){\makebox(0,0){\scriptsize 44}}
\put(407,47.28){\makebox(0,0){\scriptsize 45}}
\put(426,47.28){\makebox(0,0){\scriptsize 46}}
\slot{65}{30}{rust}{white}{C}
\slot{84}{30}{mist!58}{ink}{E}
\slot{103}{30}{mist!58}{ink}{E}
\slot{122}{30}{mist!58}{ink}{E}
\slot{141}{30}{sea}{white}{F}
\slot{160}{30}{mist!58}{ink}{E}
\slot{179}{30}{mist!58}{ink}{E}
\slot{198}{30}{rust}{white}{C}
\slot{217}{30}{mist!58}{ink}{E}
\slot{236}{30}{mist!58}{ink}{E}
\slot{255}{30}{sea}{white}{F}
\slot{274}{30}{mist!58}{ink}{E}
\slot{293}{30}{mist!58}{ink}{E}
\slot{312}{30}{rust}{white}{C}
\slot{331}{30}{mist!58}{ink}{E}
\slot{350}{30}{mist!58}{ink}{E}
\slot{369}{30}{sea}{white}{F}
\slot{388}{30}{mist!58}{ink}{E}
\slot{407}{30}{rust}{white}{C}
\slot{426}{30}{mist!58}{ink}{E}
\slot{65}{6}{rust}{white}{C}
\slot{84}{6}{mist!58}{ink}{E}
\slot{103}{6}{mist!58}{ink}{E}
\slot{122}{6}{sea}{white}{F}
\slot{141}{6}{mist!58}{ink}{E}
\slot{160}{6}{mist!58}{ink}{E}
\slot{179}{6}{rust}{white}{C}
\slot{198}{6}{mist!58}{ink}{E}
\slot{217}{6}{mist!58}{ink}{E}
\slot{236}{6}{sea}{white}{F}
\slot{255}{6}{mist!58}{ink}{E}
\slot{274}{6}{mist!58}{ink}{E}
\slot{293}{6}{rust}{white}{C}
\slot{312}{6}{mist!58}{ink}{E}
\slot{331}{6}{mist!58}{ink}{E}
\slot{350}{6}{sea}{white}{F}
\slot{369}{6}{mist!58}{ink}{E}
\slot{388}{6}{mist!58}{ink}{E}
\slot{407}{6}{rust}{white}{C}
\slot{426}{6}{mist!58}{ink}{E}
\color{ink}\linethickness{.7pt}
\multiput(141,23)(57,0){5}{\vector(-2,-1){19}}
\end{picture}\endgroup%
\fi
\caption{\textbf{Five adjacent exchanges on Wan.} Arrows trace the same observation from the temporal plan to JOEP. F refreshes guidance, C reuses it and E extrapolates. Steps outside the displayed range are identical. Both plans have 26 full observations, six conditional observations and 18 forecasts.}\label{fig:five}
\end{figure}
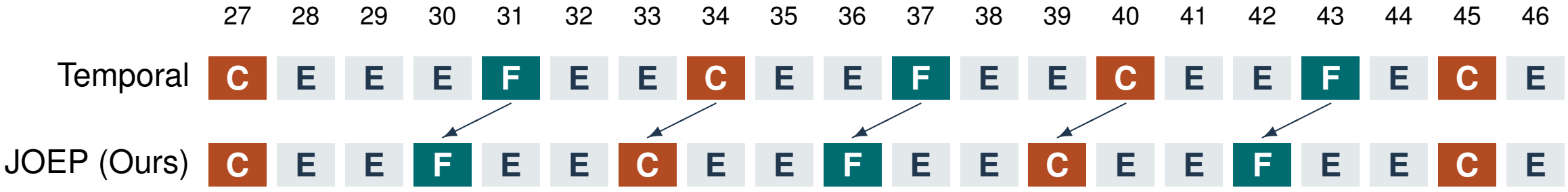

The two 58-call schedules differ only between steps 30 and 43. Each exchange swaps a forecast with the observation immediately following it (Figure~\ref{fig:five}). The five exchanges form one paired intervention that changes observation times and forecast weights while preserving the sequence of full and conditional observations.

\paragraph{Independent comparisons.}
We sample five prompts in each of eight VBench categories, excluding all prompts and seeds from the 100-video benchmark and the 40-video comparison in Table~\ref{tab:fixed}. Each of these 40 held-out requests uses the same initial noise and device across the full sampler, the four cells of Table~\ref{tab:exchange} and the six schedules in Table~\ref{tab:timing}. We average LPIPS over 81 frames per video. The full sampler takes 229.67 seconds on average.

\begin{table}[!ht]
\centering\small
\caption{\textbf{Timing and scale coverage on held-out videos.} Temporal changes the planning objective. Log grid retains the propagation objective and changes the search over scales. Times include decoding. Bold marks the best quality per budget.}\label{tab:timing}
\begin{tabular*}{\linewidth}{@{\extracolsep{\fill}}llrrrrrrrr@{}}
\toprule
Calls & Planner & F/C & Sec. & Speed & LPIPS $\downarrow$ & PSNR $\uparrow$ & SSIM $\uparrow$ & CLIP $\uparrow$ & Motion $\downarrow$\\
\midrule
50 & Temporal & 25/0 & 117.13 & 1.96$\times$ & 0.057865 & 31.85 & 0.94613 & \best{0.29956} & 0.59892\\
 & Log grid & 24/2 & 117.07 & 1.96$\times$ & 0.044041 & 32.64 & 0.95772 & 0.29912 & 0.52192\\
 & JOEP (Ours) & 22/6 & 117.12 & 1.96$\times$ & \best{0.042633} & \best{32.66} & \best{0.95986} & 0.29914 & \best{0.50122}\\
\midrule
58 & Temporal & 26/6 & 135.06 & 1.70$\times$ & 0.037258 & 33.54 & 0.96626 & \best{0.29894} & 0.46170\\
 & Log grid & 25/8 & 135.86 & 1.69$\times$ & 0.037002 & 33.85 & 0.96729 & 0.29886 & 0.44731\\
 & JOEP (Ours) & 26/6 & 135.10 & 1.70$\times$ & \best{0.034312} & \best{34.16} & \best{0.96927} & 0.29890 & \best{0.44243}\\
\bottomrule
\end{tabular*}

\end{table}

\begin{table}[!ht]
\centering\footnotesize
\caption{\textbf{Paired LPIPS reductions.} The early-refresh gain is the loss at refresh 49 minus that at 19. The interaction subtracts the second gain from the first before averaging. Planner comparisons subtract JOEP's loss from the comparator's.}\label{tab:interactions}
\begin{tabular*}{\linewidth}{@{\extracolsep{\fill}}lrrrr@{}}
\toprule
Contrast & Gain & Marginal 95\% CI & Simultaneous 95\% CI & Wins\\
\midrule
Early refresh, observe at 27 & 0.018841 & $[0.016432,0.021669]$ & $[0.015968,0.022366]$ & 40/40\\
Early refresh, observe at 28 & 0.017160 & $[0.015114,0.019472]$ & $[0.014725,0.020036]$ & 40/40\\
Interaction & 0.001682 & $[0.000949,0.002651]$ & $[0.000825,0.002907]$ & 32/40\\
\midrule
JOEP vs. Temporal, 50 calls & 0.015232 & $[0.012124,0.018228]$ & $[0.011243,0.019055]$ & 36/40\\
JOEP vs. Temporal, 58 calls & 0.002946 & $[0.002444,0.003481]$ & $[0.002325,0.003658]$ & 40/40\\
JOEP vs. log grid, 50 calls & 0.001407 & $[0.000448,0.002305]$ & $[0.000128,0.002510]$ & 31/40\\
JOEP vs. log grid, 58 calls & 0.002691 & $[0.001952,0.003548]$ & $[0.001764,0.003806]$ & 37/40\\
\bottomrule
\end{tabular*}

\end{table}

\paragraph{Uncertainty.}
We resample whole requests jointly across schedules (20,000 draws) and report percentile intervals. Bonferroni adjustment covers the two refresh effects and their interaction as one family and the four planner comparisons as another. Moving the later observation reduces the benefit of the early refresh on 32 of 40 videos. All 40 favor the early refresh on both grids.

\paragraph{Spacing of error scales.}
The selected plans minimize $U+\lambda D$ on $[0.1780,0.2650]$ and $[0.1147,0.2676]$ at 50 and 58 calls. We examine these two budgets because the searches select different schedules after calibration. The logarithmic grid misses both intervals. The 50-call gain is 0.00141 and remains 0.00130 after removing the largest gain. Both searches use 15 solves and evaluate different numbers of candidates (Table~\ref{tab:coverage}).
\clearpage
\section{From propagation to deployment}\label{app:ranking}
\subsection{Where the best candidate changes}
We follow all 13 Wan schedules at 40 calls on each of the four calibration inputs. Equation~\eqref{eq:decomp} separates the direct discrepancy $(BP-H)v+CPg$ from subsequent changes in denoiser returns. We rank by $U+D$, then by the direct discrepancy with full-trajectory returns held fixed, then by the observed closed-loop discrepancy, and finally by video LPIPS. Both latent scores sum the root mean square error at the 50 solver boundaries. For an independent calculation of the feedback term, let $Q$ be the submitted fields and $Y=Pv+(T-I)Pg$ the observations constructed on the full trajectory. Applying $B$ to $PQ-Y$ recovers the contribution of changes at paid observations. The remaining numerical terms arise from extrapolation and solver arithmetic.

\begin{table}[!ht]
\centering\small
\caption{\textbf{Candidate rankings on calibration inputs.} Each entry gives Kendall's $\tau_b$ and the number of inverted pairs out of 78. Labels p0--p4 identify plans within the 13 candidates. Candidate pairs share trajectories.}\label{tab:inversions}
\begin{tabular*}{\linewidth}{@{\extracolsep{\fill}}lrrrc@{}}
\toprule
Input & Bound $\to$ direct & Direct $\to$ live & Live $\to$ LPIPS & Top plan at each stage\\
\midrule
1 & 0.897 / 4 & 0.949 / 2 & 0.769 / 9 & p1$\to$p2$\to$p1$\to$p2\\
2 & 0.949 / 2 & 0.872 / 5 & 0.744 / 10 & p1$\to$p2$\to$p0$\to$p2\\
3 & 0.897 / 4 & 0.821 / 7 & 0.718 / 11 & p1$\to$p2$\to$p0$\to$p2\\
4 & 0.949 / 2 & 0.872 / 5 & 0.667 / 13 & p1$\to$p2$\to$p2$\to$p4\\
\bottomrule
\end{tabular*}

\end{table}

Strong agreement across the full ranking leaves room for changes at the top. The preferred plan changes on 4/4 inputs from bound to direct error, 3/4 from direct to live error and 4/4 from live error to LPIPS. Paired calibration captures these shifts by comparing the decoded videos. Reconstructing state differences from recorded denoiser outputs gives relative errors of 0.19--1.68\%.

\subsection{Calibration stability and amortization}
We evaluate each candidate on all four calibration inputs for Wan and Klein. For each nonempty subset of the four inputs, we select the plan with lowest mean LPIPS. Using all four inputs recovers the six deployed Wan and Klein schedules. A single fixed scale $\lambda=1$ recovers one. Agreement across overlapping subsets measures sensitivity to the choice of calibration inputs.

\begin{table}[!ht]
\centering\small
\caption{\textbf{Calibration stability and setup costs.} One and Two count agreeing subsets. First includes four full references. Shared reuses them across budgets. $N$ is the first integer number of generations that recovers setup time relative to full sampling.}\label{tab:stability}
\begin{tabular*}{\linewidth}{@{\extracolsep{\fill}}lrrrrrrrr@{}}
\toprule
Model & Calls & $\lambda=1$ & One & Two & First (s) & Shared (s) & First $N$ & Shared $N$\\
\midrule
Wan & 58 & No & 3/4 & 6/6 & 5669 & 4750 & 62 & 52\\
Wan & 50 & No & 4/4 & 6/6 & 4579 & 3659 & 42 & 33\\
Wan & 40 & No & 3/4 & 5/6 & 5099 & 4180 & 39 & 32\\
\midrule
Klein & 58 & Yes & 2/4 & 4/6 & 511 & 400 & 46 & 36\\
Klein & 50 & No & 3/4 & 5/6 & 548 & 437 & 41 & 33\\
Klein & 42 & No & 4/4 & 6/6 & 483 & 372 & 32 & 25\\
\bottomrule
\end{tabular*}

\end{table}

For setup cost $S$ and mean benchmark latencies $t_{\rm full},t_\pi$, the crossover is $\lceil S/(t_{\rm full}-t_\pi)\rceil$. This crossover compares deployment with full sampling and charges the original selection procedure, including the full references.

\paragraph{Controlling candidate count.}
To separate candidate quality from candidate count, we retrospectively match the size of the log grid. Among subsets containing both endpoints, we minimize the worst gap in Proposition~\ref{pr:gap}. At 50 and 58 calls this retains six and five schedules. The gaps fall from 0.00626 to 0.00527 and from 0.01546 to 0.00607. Ranking by mean LPIPS on the original calibration records recovers both deployed plans in 20 runs per budget. At 50 calls, four schedules have four runs and two stop after two. At 58 calls each has four runs.

\clearpage
\section{Video fidelity by motion and spatial detail}\label{app:motion}
At all three budgets, JOEP's mean LPIPS advantage over DPCache is larger on videos with greater frame-to-frame change. We divide the 100 videos at the median root mean square difference between consecutive Full50 frames (0.04731). This measure captures camera movement, scene changes, flicker and object motion. For each split, we independently resample 50 videos per group with replacement and subtract the group means in each of 20,000 draws.

\begin{table}[!ht]
\centering\small
\caption{\textbf{LPIPS reduction relative to DPCache on Wan.} Parentheses count videos with lower LPIPS under JOEP. Intervals describe the difference of group means at each budget.}\label{tab:motion}
\begin{tabular*}{\linewidth}{@{\extracolsep{\fill}}lrrrr@{}}
\toprule
Calls & Low change & High change & High minus low & 95\% CI\\
\midrule
40 & 0.00324 (25/50) & 0.01796 (39/50) & 0.01473 & $[0.00618,0.02358]$\\
50 & 0.02872 (39/50) & 0.05796 (43/50) & 0.02924 & $[0.01224,0.04665]$\\
58 & 0.00933 (29/50) & 0.02974 (36/50) & 0.02041 & $[0.00837,0.03231]$\\
\bottomrule
\end{tabular*}

\end{table}

JOEP improves on DPCache on 64, 82 and 65 videos at 40, 50 and 58 calls, with median paired gains of 0.00501, 0.03670 and 0.00933. At 40 calls the 64 wins split into 39 of 50 videos in the high-change group and 25 of 50 in the low-change group.

\begin{figure}[!ht]
\centering\includegraphics[width=.91\linewidth]{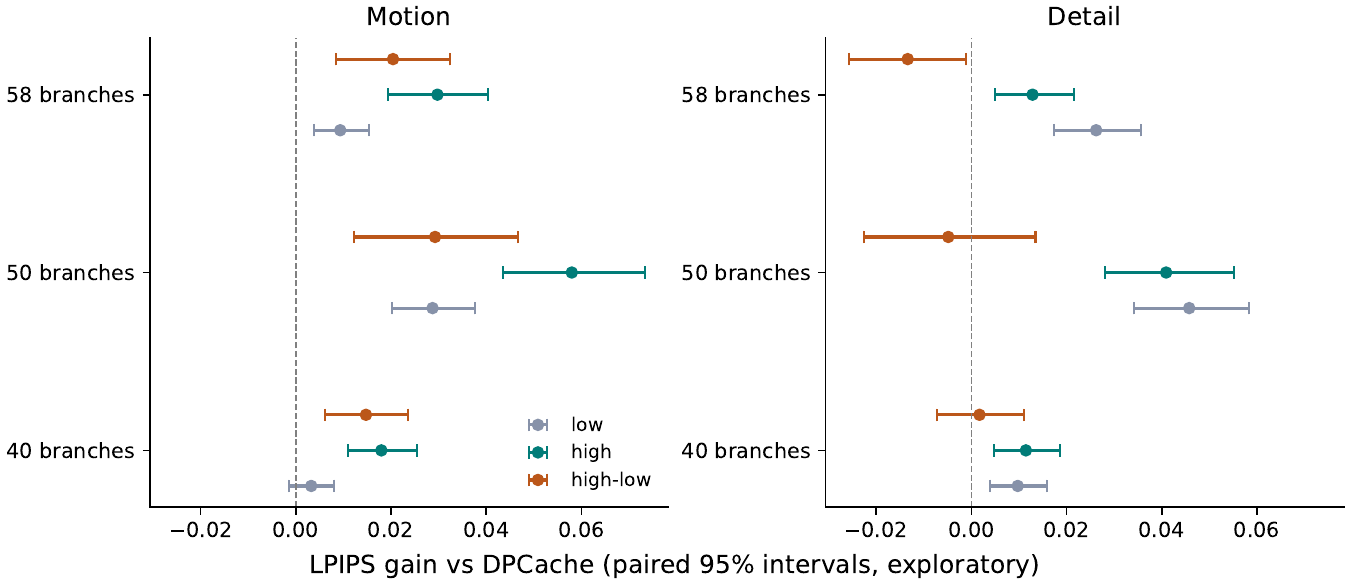}
\caption{\textbf{Reference properties and fidelity gains.} We split by temporal change and spatial gradient separately. Each point summarizes matched generations. Intervals are marginal across the exploratory comparisons.}\label{fig:variation}
\end{figure}

\paragraph{Spatial detail.}
The corresponding split by median spatial gradient (0.01928) gives a less consistent pattern. At 40 and 50 calls the intervals for the group differences include zero. At 58 calls the high-gradient group gains less.

\paragraph{Text fidelity.}
One of the 100 prompts explicitly requests rendered text. GuideCache shows that image-level scores can miss changes in lettering and recomputes tokens with high predicted guidance error \citep{guidecache}. For text-rich prompts, word accuracy would complement the spatial gradient analysis.

\clearpage
\section{Nearest measured configurations by method}\label{app:nearest}
\begin{table}[!ht]
\centering\footnotesize
\caption{\textbf{Common baseline coverage across budgets.} We select each series by the closest measured mean latency. Stars mark configurations outside the 5\% window. Bold marks the best quality within the window. The last column gives motion discrepancy on Wan ($\downarrow$) and ImageReward on Klein ($\uparrow$).}\label{tab:nearest}
\setlength{\tabcolsep}{1.9pt}
\begin{tabular*}{\linewidth}{@{\extracolsep{\fill}}lrlrrrrrrr@{}}
\toprule
Model & Calls & Method & Sec. & Speed & LPIPS $\downarrow$ & PSNR $\uparrow$ & SSIM $\uparrow$ & CLIP $\uparrow$ & Motion/IR\\
\midrule
Wan & 58 & Short 29 & 138.32 & 1.66$\times$ & 0.40689 & 15.69 & 0.5718 & 0.2928 & 1.2813\\
 &  & DPCache 58 & 135.44 & 1.70$\times$ & 0.05321 & 31.30 & 0.9467 & 0.2951 & 0.5360\\
 &  & MagCache .06/k2 & 130.92 & 1.76$\times$ & 0.07353 & 29.29 & 0.9279 & 0.2948 & 0.6158\\
 &  & TeaCache 0.075 & 130.51 & 1.76$\times$ & 0.14885 & 24.49 & 0.8427 & 0.2943 & 0.8382\\
 &  & BudCache 29 & 135.15 & 1.70$\times$ & 0.09849 & 27.49 & 0.9019 & 0.2942 & 0.7087\\
 &  & AlignCache 0.02$^{*}$ & 145.86 & 1.58$\times$ & 0.03002 & 36.77 & 0.9718 & 0.2952 & 0.4373\\
 &  & RA-CFGCache 0.20 & 140.20 & 1.64$\times$ & 0.04271 & \best{34.47} & 0.9680 & \best{0.2955} & \best{0.4517}\\
 &  & JOEP (Ours) & 137.04 & 1.68$\times$ & \best{0.03368} & 34.27 & \best{0.9681} & 0.2950 & 0.4576\\
\midrule
Wan & 50 & Short 25 & 116.82 & 1.97$\times$ & 0.43501 & 15.19 & 0.5483 & 0.2934 & 1.2941\\
 &  & DPCache 50 & 117.48 & 1.96$\times$ & 0.08620 & 28.33 & 0.9083 & 0.2948 & 0.6703\\
 &  & MagCache .10/k2 & 117.57 & 1.95$\times$ & 0.07834 & 29.09 & 0.9252 & 0.2948 & 0.6305\\
 &  & TeaCache 0.075$^{*}$ & 130.51 & 1.76$\times$ & 0.14885 & 24.49 & 0.8427 & 0.2943 & 0.8382\\
 &  & BudCache 24$^{*}$ & 112.62 & 2.04$\times$ & 0.10832 & 27.15 & 0.8945 & 0.2950 & 0.7527\\
 &  & AlignCache 0.0325 & 112.94 & 2.03$\times$ & 0.07159 & 29.03 & 0.9252 & 0.2951 & 0.6231\\
 &  & RA-CFGCache 0.25 & 117.33 & 1.96$\times$ & 0.06452 & 31.83 & 0.9470 & \best{0.2951} & 0.5727\\
 &  & JOEP (Ours) & 118.55 & 1.94$\times$ & \best{0.04287} & \best{32.64} & \best{0.9581} & 0.2950 & \best{0.5106}\\
\midrule
Wan & 40 & Short 20 & 95.60 & 2.40$\times$ & 0.47252 & 14.52 & 0.5149 & 0.2919 & 1.3242\\
 &  & DPCache 40 & 95.01 & 2.42$\times$ & 0.09865 & 27.44 & 0.8950 & \best{0.2950} & 0.7313\\
 &  & MagCache .30/k3 & 95.25 & 2.41$\times$ & 0.10728 & 27.37 & 0.8982 & 0.2946 & 0.7457\\
 &  & TeaCache 0.12 & 96.79 & 2.37$\times$ & 0.17192 & 23.63 & 0.8223 & 0.2941 & 0.8862\\
 &  & BudCache 20 & 94.67 & 2.43$\times$ & 0.19153 & 23.14 & 0.8067 & 0.2940 & 0.9283\\
 &  & AlignCache 0.065$^{*}$ & 82.44 & 2.79$\times$ & 0.14244 & 24.41 & 0.8497 & 0.2941 & 0.8368\\
 &  & RA-CFGCache 0.35$^{*}$ & 90.15 & 2.55$\times$ & 0.10773 & 28.31 & 0.9060 & 0.2955 & 0.7258\\
 &  & JOEP (Ours) & 95.94 & 2.39$\times$ & \best{0.08805} & \best{27.91} & \best{0.9065} & 0.2946 & \best{0.7296}\\
\midrule
Klein & 58 & Short 29 & 15.73 & 1.71$\times$ & 0.20050 & 19.83 & 0.8150 & 0.3135 & \best{0.9902}\\
 &  & DPCache 58 & 15.76 & 1.71$\times$ & 0.08253 & 25.95 & 0.9202 & 0.3139 & 0.9689\\
 &  & MagCache .06/k2$^{*}$ & 16.88 & 1.60$\times$ & 0.05622 & 28.10 & 0.9464 & 0.3132 & 0.9550\\
 &  & TeaCache 0.25$^{*}$ & 14.22 & 1.90$\times$ & 0.14162 & 22.19 & 0.8660 & 0.3129 & 0.9396\\
 &  & DBCache 0.05$^{*}$ & 17.18 & 1.57$\times$ & 0.08538 & 25.79 & 0.9207 & 0.3136 & 0.9556\\
 &  & DBCache + TS 0.05$^{*}$ & 17.35 & 1.55$\times$ & 0.06004 & 27.57 & 0.9419 & 0.3135 & 0.9696\\
 &  & TS Lite 2$^{*}$ & 14.16 & 1.90$\times$ & 0.10505 & 24.28 & 0.8995 & 0.3140 & 0.9678\\
 &  & JOEP (Ours) & 15.74 & 1.71$\times$ & \best{0.03412} & \best{31.11} & \best{0.9673} & \best{0.3141} & 0.9594\\
\midrule
Klein & 50 & Short 25 & 13.61 & 1.98$\times$ & 0.21367 & 19.39 & 0.8047 & 0.3132 & \best{0.9748}\\
 &  & DPCache 50 & 13.64 & 1.98$\times$ & 0.07948 & 26.07 & 0.9236 & 0.3140 & 0.9655\\
 &  & MagCache .12/k2 & 13.67 & 1.97$\times$ & 0.08339 & 25.44 & 0.9197 & 0.3133 & 0.9545\\
 &  & TeaCache .30 & 13.74 & 1.96$\times$ & 0.16872 & 20.88 & 0.8410 & 0.3136 & 0.9431\\
 &  & DBCache 0.08 & 13.54 & 1.99$\times$ & 0.16187 & 21.83 & 0.8515 & 0.3136 & 0.9261\\
 &  & DBCache + TS 0.08 & 13.84 & 1.95$\times$ & 0.10419 & 24.00 & 0.9001 & 0.3133 & 0.9718\\
 &  & TS Lite 2 & 14.16 & 1.90$\times$ & 0.10505 & 24.28 & 0.8995 & 0.3140 & 0.9678\\
 &  & JOEP (Ours) & 13.60 & 1.98$\times$ & \best{0.03740} & \best{30.62} & \best{0.9635} & \best{0.3141} & 0.9666\\
\midrule
Klein & 42 & Short 21 & 11.47 & 2.35$\times$ & 0.22292 & 19.26 & 0.7980 & 0.3133 & \best{0.9758}\\
 &  & DPCache 42 & 11.50 & 2.34$\times$ & 0.09427 & 25.25 & 0.9089 & 0.3139 & 0.9680\\
 &  & MagCache .24/k3 & 11.54 & 2.34$\times$ & 0.11106 & 23.88 & 0.8931 & 0.3135 & 0.9504\\
 &  & TeaCache 0.40$^{*}$ & 10.00 & 2.70$\times$ & 0.20796 & 19.52 & 0.8098 & 0.3125 & 0.9018\\
 &  & DBCache 0.24 & 11.48 & 2.35$\times$ & 0.15419 & 21.99 & 0.8551 & 0.3134 & 0.9144\\
 &  & DBCache + TS 0.24 & 11.48 & 2.35$\times$ & 0.12390 & 22.81 & 0.8826 & 0.3137 & 0.9553\\
 &  & TS Lite 3$^{*}$ & 10.43 & 2.59$\times$ & 0.14664 & 21.85 & 0.8606 & 0.3131 & 0.9677\\
 &  & JOEP (Ours) & 11.46 & 2.35$\times$ & \best{0.06027} & \best{27.42} & \best{0.9398} & \best{0.3145} & 0.9708\\
\bottomrule
\end{tabular*}

\end{table}
A configuration can be nearest at multiple budgets. DBCache and DBCache with TaylorSeer calibration share an implementation. Of the 36 nearest comparisons, 24 meet the latency criterion in Table~\ref{tab:deployment}. Appendix~\ref{app:public} lists the individual operating points.

\clearpage
\section{Solver choice and guidance execution on Wan}\label{app:execution}
The planning response determines which schedules reach calibration. The sampler determines how those schedules affect the generated video. We vary the two separately at 40 calls. Within each sampler, planners share the grid, extrapolator, four calibration inputs, 40 held-out inputs of Table~\ref{tab:exchange} and a fully guided 50-step reference.

\paragraph{Fixed UniPC sampler.}
With UniPC sampling, both planning responses lead to the same schedule after calibration, with 19 full and two conditional observations (mean LPIPS 0.08526). The two envelopes share five schedules (Table~\ref{tab:solver}).

\begin{table}[h]
\centering\footnotesize
\caption{\textbf{Wan with an Euler sampler at 40 calls.} We rescore all schedules with Euler, holding the sampler fixed. $U$ sums direct bounds per unit $L$ over all arrivals and $a_n$ is the terminal term. Full sampling takes 229.81 seconds.}\label{tab:euler-generation}
\setlength{\tabcolsep}{2pt}
\begin{tabular*}{\linewidth}{@{\extracolsep{\fill}}lrrrrrrrrr@{}}
\toprule
Planner & $U$ & $a_n$ & Seconds & Speedup & LPIPS $\downarrow$ & PSNR $\uparrow$ & SSIM $\uparrow$ & Motion $\downarrow$ & CLIP $\uparrow$\\
\midrule
Temporal & 0.32567 & 0.03090 & 95.09 & $2.42\times$ & 0.08372 & 28.992 & 0.90999 & 0.74386 & 0.29894\\
UniPC response & 0.32420 & 0.03194 & 94.78 & $2.42\times$ & \best{0.08344} & \best{29.004} & \best{0.91033} & \best{0.74131} & 0.29882\\
JOEP (Ours) & 0.32131 & 0.04144 & 95.42 & $2.41\times$ & 0.09755 & 28.478 & 0.89655 & 0.80053 & \best{0.29919}\\
\bottomrule
\end{tabular*}
\end{table}

\paragraph{Fixed Euler sampler.}
All three schedules allocate 40 calls to 20 fully guided observations at different times. Both alternatives yield lower LPIPS than the Euler-response schedule on all 40 videos. The mean excess is 0.01383 over Temporal and 0.01411 over the UniPC response, with simultaneous 95\% paired bootstrap intervals $[0.01181,0.01595]$ and $[0.01197,0.01638]$ (20,000 resamples, Bonferroni correction).

\paragraph{Candidate selection under Euler.}
With Euler's $H_{qt}=-\Delta_t\one\{q>t\}$, we reconstruct $A_\pi=HW_\pi P_\pi-H$ for each schedule, using its own observation times and forecast weights. All three schedules have $D=0$, so their order depends entirely on $U$. The Temporal and UniPC proposals lie strictly above the Euler envelope at every scale (Table~\ref{tab:euler-generation}). Both improve on the Euler proposal on all four calibration inputs when evaluated separately. The ordering difference thus arises during candidate generation.

\paragraph{Cumulative and terminal bounds.}
Write $\delta a_q=a_q(A_{\rm JOEP})-a_q(A_{\rm Temporal})$. Comparing the two schedules gives
\[
 U_{\rm JOEP}-U_{\rm Temporal}
 =\underbrace{\sum_{q<n}\delta a_q}_{-0.01490}
 +\underbrace{\delta a_n}_{+0.01054}
 \simeq -0.00436 .
\]
The reduction over earlier states outweighs the increase at the final state. Relative to Temporal, JOEP lowers the cumulative bound by 1.34\% and raises the terminal term by 34.09\%. The two criteria therefore favor different observation times even with later denoiser returns held fixed.

\paragraph{Batched guidance on Wan.}
On one GPU a conditional call costs 50.2\% of a batched pair after subtracting extrapolation cost. Calibration selects the same schedule as serial CFG. Batched Full50 averages 230.62 seconds on the same 40 inputs. JOEP lowers LPIPS by 0.01475 versus Temporal (paired 95\% interval $[0.01145,0.01782]$, 36 wins) and beats Pure on all 40.

\begin{table}[!ht]
\centering\small
\caption{\textbf{Batched CFG on Wan with UniPC at 50 branch calls.} Temporal and Pure each make 25 full observations. JOEP observes 28 times, reusing the guidance correction six times.}\label{tab:batched}
\setlength{\tabcolsep}{4pt}
\begin{tabular*}{\linewidth}{@{\extracolsep{\fill}}lrrrrrrr@{}}
\toprule
Planner & Seconds & Speedup & LPIPS $\downarrow$ & PSNR $\uparrow$ & SSIM $\uparrow$ & Motion $\downarrow$ & CLIP $\uparrow$\\
\midrule
\readrows{wan-batch.tex}
\bottomrule
\end{tabular*}
\end{table}

\clearpage
\section{Observation timing and guidance reuse on SANA}\label{app:sana}
SANA 1.5 uses a 20-step second-order DPM-Solver++ sampler with batched guidance at scale 4.5. We match each prediction to its own fully guided reference at the same prompt and noise. The reference averages 1.236 seconds over 200 COCO validation captions. We form the response matrix on the native grid and use the same three-observation predictor as on Wan and Klein. The planners share four calibration inputs disjoint from the benchmark.

\begin{table}[!ht]
\centering\small
\caption{\textbf{Allocation at fixed branch budgets on SANA.} Pure restricts JOEP to fully guided observations. Temporal optimizes noise gaps. Gain is the mean LPIPS reduction relative to each control. Intervals are paired 95\% bootstrap intervals for the absolute reduction. Wins count images with lower LPIPS under JOEP out of 200.}\label{tab:sana}
\setlength{\tabcolsep}{3pt}
\begin{tabular*}{\linewidth}{@{\extracolsep{\fill}}rllrrrrr@{}}
\toprule
Calls & Planner & F/C/E & Seconds & LPIPS $\downarrow$ & Gain & 95\% interval & Wins\\
\midrule
\readrows{sana-abl.tex}
\bottomrule
\end{tabular*}
\end{table}

\paragraph{Moving a single refresh.}
We score both planners' schedules with the same $H$ and $W$ construction. At 24 calls they share all 13 observation times. Switching steps 17 and 19 from $\cc,\f$ to $\f,\cc$ keeps $U=0.23731$ and reduces $D$ from 0.22718 to 0.21093. Both reuses are isolated in each plan (Proposition~\ref{pr:isolated}). The advantage persists on the 116 reserved images, with 104 paired wins.

\paragraph{Changing the anchors.}
At 18 calls Temporal reuses step 5 at steps 6 and 8. JOEP reuses step 5 at 7 and step 10 at 13. The two schedules illustrate the shared and isolated cases of Theorem~\ref{th:run}. The two $(U,D)$ pairs are $(0.48173,0.13778)$ and $(0.31210,0.20781)$, respectively. At 20 calls JOEP moves a full observation from 16 to 17 and exchanges the actions at 14 and 19.

\paragraph{Fidelity and semantic scores.}
At 20 calls JOEP reduces LPIPS by 32.2\% relative to ten native steps. At 18 calls JOEP lowers mean LPIPS to Full20 by 5.3\% relative to DPCache (108 of 200 paired wins). DPCache ranks higher on prompt alignment and predicted preference.

\section{Scaling to Qwen-Image 20B}\label{app:qwen}
We evaluate Qwen-Image \citep{qwenimage} at $1024^2$ on 40 of the COCO prompts used for SANA with 50 Euler steps and guidance scale 4. JOEP uses linear guidance to propose schedules and Qwen-Image's native normalization for calibration and deployment. The full reference takes 56.98 seconds per image.

\begin{table}[!ht]
\centering\small
\caption{\textbf{Qwen-Image at 50 branch calls.} JOEP uses 24 full and two conditional observations. Stars mark configurations outside the 5\% latency window. Bold marks the best quality within the window.}\label{tab:qwen}
\setlength{\tabcolsep}{3pt}
\begin{tabular*}{\linewidth}{@{\extracolsep{\fill}}lrrrrrrr@{}}
\toprule
Method & Seconds & Speedup & LPIPS $\downarrow$ & PSNR $\uparrow$ & SSIM $\uparrow$ & CLIP $\uparrow$ & ImageReward $\uparrow$\\
\midrule
\readrows{qwen-public.tex}
\bottomrule
\end{tabular*}
\end{table}

Under normalized guidance, the extra observation again improves fidelity. At 28.62 seconds per image ($1.99\times$), exchanging one full observation for two conditional observations lowers mean LPIPS by 14.5\% relative to the equally fast pure endpoint, improving 35 of 40 images.

\end{document}